\documentclass{article}

\usepackage[main, final]{neurips_2026}

\usepackage[utf8]{inputenc}
\usepackage[T1]{fontenc}
\usepackage{hyperref}
\usepackage{url}
\usepackage{booktabs}
\usepackage{amsfonts}
\usepackage{nicefrac}
\usepackage{microtype}
\usepackage{xcolor}
\usepackage{multirow}
\usepackage{graphicx}
\usepackage{subcaption}
\usepackage{booktabs}
\usepackage{enumitem}

\usepackage{hyperref}

\usepackage{tablefootnote}
\usepackage{amsmath}
\usepackage{amssymb}
\usepackage{mathtools}
\usepackage{amsthm}
\usepackage{pifont}
\usepackage{xcolor}
\usepackage[normalem]{ulem}

\usepackage[capitalize,noabbrev]{cleveref}
\usepackage{algorithm}
\usepackage{algpseudocode}
\usepackage{caption}
\usepackage{amsmath}
\usepackage{amssymb}
\usepackage{mathtools}
\usepackage{amsthm}
\usepackage{xspace}
\usepackage{algorithm}
\usepackage{algpseudocode}

\usepackage[capitalize,noabbrev]{cleveref}
\usepackage{wrapfig}

\usepackage[textsize=tiny]{todonotes}

\theoremstyle{plain}
\newtheorem{theorem}{Theorem}[section]
\newtheorem{proposition}[theorem]{Proposition}
\newtheorem{lemma}[theorem]{Lemma}
\newtheorem{corollary}[theorem]{Corollary}
\theoremstyle{definition}

\newtheorem{assumption}[theorem]{Assumption}
\theoremstyle{remark}
\newtheorem{remark}[theorem]{Remark}

\newtheorem{innercustomgeneric}{\customgenericname}
\providecommand{\customgenericname}{}
\newcommand{\newcustomtheorem}[2]{%
  \newenvironment{#1}[1]
  {%
   \renewcommand\customgenericname{#2}%
   \renewcommand\theinnercustomgeneric{##1}%
   \innercustomgeneric
  }
  {\endinnercustomgeneric}
}

\newcustomtheorem{customprop}{Proposition}
\newcustomtheorem{customlemma}{Lemma}

\newcommand*\R{\mathbb{R}}

\newcommand*\C{\mathbb{C}}

\newcommand* \GL{\operatorname{GL}}

\DeclareMathOperator{\Ad}{Ad}
\DeclareMathOperator{\ad}{ad}

\newcommand{\G}{G}
\newcommand{\g}{\mathfrak{g}}

\newcommand{\dd}{\mathrm{d}}
\newcommand{\norm}[1]{\left\lVert #1\right\rVert}

\title{Trivialized Generative Models on Lie Groups}

\author{%
  Neil He$^{1*}$\\
  \And
  Meenal Jhajharia$^{1*}$\\
  \And
  Qianxi Wu$^{2}$\\
  \And
  Chaoran Cheng$^{1}$\\
  \And 
   Arindam Banerjee$^{1}$\\
   \And Ge Liu$^{1}$\\
  $^{1}$University of Illinois Urbana-Champaign,
  $^{2}$Peking University\;\\
}

\begin{document}

\maketitle
{\renewcommand{\thefootnote}{*}\footnotetext{Indicates equal contribution.}}

\begin{abstract}
  Many problems in diverse fields involve data that naturally live on Lie groups. However, existing Riemannian and Lie group generative models still face several limitations. Riemannian flow and consistency models often require position-dependent vector fields, and expensive geometric terms such as covariant derivatives or Euler-Arnold simulation on Lie groups without a bi-invariant metric. Existing Lie group flow models are usually tied to collinear exponential paths, while momentum-based Lie group diffusion relies on compactness assumptions and does not naturally extend to non-compact groups. To address these limitations, we propose Trivialized Generative Models (TGM), a family of generative models that learns endpoint-constrained paths in the fixed Lie algebra and lifts them to the Lie group. In particular, we propose Trivialized Flow Matching (TFM), Trivialized Consistency Models (TCM), and momentum-based extensions with endpoint correction, enabling flexible path design, simpler few-step objectives, and generation on non-compact Lie groups. We evaluate TGM on compact SO(3) benchmarks, non-compact $\mathrm{Sp}(4,\mathbb{R})$ datasets motivated by continuous quantum systems and paraxial optics, and real-world protein backbone and robot grasp generation. Across these settings, TGM improves sample quality over existing Riemannian and Lie group baselines, and is more efficient on Lie groups without a bi-invariant metric.\footnote{GitHub link \href{https://github.com/heneil/Trivialized-Generative-Models-TGM}{\textcolor{orange}{\underline{here}}}.}

\end{abstract}

\section{Introduction}
Generative models such as diffusion models~\cite{ho2020denoising, song2021scorebased} and flow matching~\cite{lipman2022flow} have achieved incredible success in many fields, such as visual domains~\cite{croitoru2023diffusion}, texts~\cite{nie2025large}, and the natural sciences~\cite{yim2023frameflow, yim2023framediff, watson2023novo}. Few-step generative models such as consistency models~\cite{song2023consistency, lu2024simplifying} further enable efficient sampling by removing the need for hundreds or thousands of generation steps. However, in many fields the data lie on a manifold rather than in Euclidean space. A particular set of manifolds of interest are Lie groups, which appear in robotics~\cite{feiten2013rigid, urain2023se, shi2023multi, selig2013geometrical}, protein design~\cite{yim2023framediff, yim2023frameflow, watson2023novo}, quantum physics~\cite{cranmer2023advances}, and optics~\cite{arvind1995real}. Applying Euclidean generative models in these fields violates the geometric constraints and leads to suboptimal performance~\cite{de2022riemannian}. To address this, prior works have proposed generative models on Riemannian manifolds and Lie groups. RSGM~\cite{de2022riemannian} and RDM~\cite{huang2022riemannian} are early efforts that adapted diffusion models to Riemannian manifolds, but suffered from issues such as needing simulation and exponential time complexity~\cite{mangoubi2025efficient}. Later works improved efficiency~\cite{lou2023scaling, mangoubi2025efficient}, but are limited to symmetric spaces and require different considerations for different manifolds.

Recent works address some of these issues, but each has its own limitations. RFM~\cite{chen2024flow} is the first to adapt flow matching to Riemannian manifolds as a scalable simulation free method on simple geometry, but it still requires simulating Euler-Arnold dynamics on Lie groups without bi-invariant metrics. RCM~\cite{cheng2025riemannian} extends consistency models to Riemannian manifolds, but learns on vector spaces that change with position and thus requires closed-form solutions for differentiating through the covariant derivative, which adds computational complexity and limits its applicability to general manifolds. On Lie groups, TDM~\cite{zhu2025trivialized} proposes diffusion by evolving second order dynamics on the Lie algebra, but its reference distribution relies on a normalizable Haar measure, which restricts it to compact Lie groups. LFM~\cite{sherry2025flow} defines flow matching by the exponential curve of Lie groups, but has limited flexibility in path design. \cite{bertolini2025diffusion} proposes diffusion in the Lie group representation space, but is limited to a chosen Lie group action in Euclidean ambient coordinates.

In light of the above limitations of prior methods, we propose a family of generative models on Lie groups by learning a left-trivialized generative path on the Lie algebra and lifting that path to the Lie group. Trivialization expresses velocities at different group elements in one fixed coordinate system, rather than in different tangent spaces. Using our general framework, we propose trivialized flow matching and consistency models on Lie groups, and extend them to incorporate momentum through second order dynamics. Our contributions are as follows:
\begin{enumerate}
    \item[(i)] We propose a family of trivialized generative models (TGM) on Lie groups, encompassing trivialized flow matching (TFM) and consistency models (TCM). TFM achieves simulation free training on more general Lie groups, without global assumptions such as compactness or a bi-invariant metric, and enables flexible path design. In particular, we propose a preconditioned path (P-TFM) that leads to consistent improvements. TCM fixes a vector space and thereby derives a simpler loss than RCM that avoids geometric terms such as the covariant derivative, which we show leads to better performance and faster convergence.
    \item[(ii)] We extend TGM to models with second order dynamics and propose TFM with momentum (MoTFM) and TCM with momentum (MoTCM). We propose an endpoint correction mechanism that enables MoTFM to provably connect two distributions when the endpoint correction lies in a logarithm chart. This holds on more general Lie groups, without global assumptions such as compactness or a normalizable Haar measure, addressing prior work's failure on non-compact Lie groups. We further prove stability bounds for MoTFM and show that it achieves better performance than prior momentum-based methods on both compact and non-compact Lie groups.
    \item[(iii)] We conduct extensive experiments to show that TGM achieves superior performance in four settings: (1) on standard benchmarks for compact Lie groups; (2) on non-compact Lie groups with distributions derived from continuous quantum systems and optics; (3) on protein backbone generation; and (4) on robot grasp generation, where the latter two are real-world tasks.
\end{enumerate}

\section{Related Works} 

\textbf{Generative Modeling.} Diffusion models~\cite{croitoru2023diffusion, song2021scorebased, ho2020denoising, anderson1982reverse} and flow matching~\cite{lipman2022flow, tong2023improving} are many-step generative models that connect a source distribution to a target distribution. To reduce the number of generation steps, recent works have proposed few-step generative models, including consistency models~\cite{lu2024simplifying, song2023consistency} that are consistent across time and other few-step or one-step models~\cite{xu2025one, deng2026generative, yin2024one, luo2023diff} that often distill a student model from a pre-trained teacher model.

\textbf{Riemannian and Lie Group Generative Models.}
Early methods studied normalizing flows on manifolds~\cite{gemici2016normalizing,rezende2020normalizing,mathieu2020riemannian}. Riemannian score-based generative models~\cite{de2022riemannian} and Riemannian diffusion models~\cite{huang2022riemannian} adapt diffusion processes to curved spaces using manifold Brownian motion and Riemannian score estimation, and later works improve their scalability on structured spaces~\cite{lou2023scaling,mangoubi2025efficient}. Riemannian Flow Matching~\cite{chen2024flow} defines probability paths through Riemannian geometry and has been used in downstream geometric generation tasks~\cite{yim2023frameflow,kapusniak2024metric}. For few-step generation, Riemannian Consistency Models~\cite{cheng2025riemannian} learn endpoint maps along manifold probability-flow dynamics, which requires tracking how tangent vector fields change along curved paths through quantities such as covariant derivatives. Free-form flow models~\cite{sorrenson2024learning} directly learn manifold-valued maps with projection-based parameterizations.

Lie groups provide additional algebraic structure and arise in rotations, robotics, protein structures, quantum systems, and optics. Lie group flow matching~\cite{sherry2025flow} defines flow matching through exponential curves. TDM~\cite{zhu2025trivialized} introduces momentum-based diffusion by evolving group elements together with left-trivialized momenta in the Lie algebra. Other works model distributions through Lie group representation spaces~\cite{bertolini2025diffusion}. Our work also uses the Lie algebra as the space where dynamics are learned, but constructs endpoint-constrained algebraic bridges that lift to valid group paths and naturally support flow matching, consistency models, and momentum-based extensions. \cref{tab:comparison} summarizes the differences.

\begin{table}[t]
\centering
\caption{Comparison of TGM with prior works.}
\label{tab:comparison}
\small
\begin{tabular}{@{}llp{0.65\textwidth}@{}}
\toprule
\textbf{Method type} & \textbf{Baseline} & \textbf{Advantage of TGM} \\
\midrule
Flow matching & RFM~\cite{chen2024flow} & RFM requires Euler-Arnold simulation on Lie groups w/o a bi-invariant metric. TFM (ours) uses endpoint-constrained algebra bridges, making training simulation free and efficient (over 15X speedup on $Sp(4,\R)$). \\
\midrule
Flow matching & LFM~\cite{sherry2025flow} & LFM is restricted to collinear exponential paths. TFM (ours) also supports non-collinear paths, and P-TFM (ours) improves performance by improving the conditioning of endpoint prediction. \\
\midrule
Consistency model & RCM~\cite{cheng2025riemannian} & RCM differentiates through position-dependent tangent fields and has covariant derivative terms. TCM (ours) works in the fixed Lie algebra and avoids these terms. RCM also requires Euler-Arnold simulation on Lie groups without a bi-invariant metric, which TCM (ours) avoids. \\
\midrule
Momentum model & TDM~\cite{zhu2025trivialized} & TDM's invariant prior distribution relies on a normalizable Haar-based measure, which is unavailable on non-compact Lie groups. MoTFM (ours) and MoTCM (ours) enable momentum generative models on non-compact Lie groups. \\
\bottomrule
\end{tabular}
\end{table}

\section{Preliminaries}
\label{sec:preliminaries}

\textbf{Lie Groups and Lie Algebra. } Let $\G$ denote a finite-dimensional Lie group, namely a group equipped with a smooth manifold structure for which multiplication and inversion are smooth maps. Its Lie algebra is $\g=T_e\G$, the tangent space at the identity, equipped with the bracket $[\cdot,\cdot]$. The exponential map $\exp:\g\to\G$ is the Lie group exponential. On a logarithm chart where $\exp$ is a diffeomorphism onto its image, we write $\log$ for the inverse map. The purpose of trivialization is to write velocities of curves on $\G$ in the fixed vector space $\g$. For $x\in\G$, let $L_x:\G\to\G$ be left translation, $L_x(h)=xh$. If $x_t$ is a $C^1$ curve in $\G$, then $\dot x_t\in T_{x_t}\G$. Pulling this velocity back to the identity by the differential of left translation gives the left-trivialized velocity $\xi_t=(L_{x_t^{-1}})_*\dot x_t\in\g$, equivalently $\dot x_t=(L_{x_t})_*\xi_t$. In this form, states remain on the group, while velocities and learned vector fields are represented in $\g$.

\textbf{Adjoint Actions. } We use the adjoint action to compare algebra elements written in different group frames. For $x\in\G$, let $C_x(h)=xhx^{-1}$ be conjugation and define $\operatorname{Ad}_x=(dC_x)_e:\g\to\g$. Its infinitesimal form is $\operatorname{ad}_\xi\eta=[\xi,\eta]$. The adjoint action appears when a velocity or endpoint correction written in one left-trivialized frame is transported to another. An inner product $\langle\cdot,\cdot\rangle_m$ on $\g$ induces the norm $\|\cdot\|_m$ and, by left translation, the corresponding left-invariant distance $d_m$ on $\G$.

\section{Method}
In this section we introduce Trivialized Generative Models (TGM), a framework for
generative modeling on Lie groups through their Lie algebras. Let $\rho_0,\rho_1$ be source and target distributions on a Lie group $G$ with Lie algebra $\mathfrak g$. TGM transports samples from $\rho_0$ to $\rho_1$ by learning a generative path on $\mathfrak g$ and lifting that path to $G$. We first explain why directly applying Euclidean generative models in a fixed log chart is insufficient. We then introduce endpoint-constrained trivialized bridges and use them to define Trivialized Flow Matching (TFM) for many-step generation and Trivialized Consistency Models (TCM) for few-step generation. Finally, we extend the framework to momentum-based models on $G \times \mathfrak g$. See Appendix~\ref{app: theory} for full theoretical results and proofs, as well as the exact training and sampling algorithms for each model.

\textbf{Naive Model and its Failure.}
A naive approach would train a Euclidean model between $\log(\rho_0)$ and $\log(\rho_1)$, but these are absolute coordinates that depend on a choice of branch and need not align with the intrinsic displacement between endpoints. TGM avoids this issue by using relative endpoint bridges (see Appendix~\ref{app: experiments}).

\begin{algorithm}[t]
\caption{Training Algorithms for TGM Variants}
\label{alg:tgm_training}
\footnotesize
\begin{algorithmic}[1]
\Require Source/target distributions $\rho_0,\rho_1$ or $\mu_0,\mu_1$; bridge $A_t$; networks $v_\theta,h_\theta,a_\theta$.

\Statex \textbf{TFM Training}
\State $b_t(y)\gets J_\ell(A_t(y))[\partial_tA_t(y)]$.
\While{not converged}
    \State Sample $x_0\sim\rho_0$, $x_1\sim\rho_1$, $t\sim\mathcal{U}[0,1]$.
    \State $y\gets\log(x_0^{-1}x_1)$, $x_t\gets x_0\exp(A_t(y))$.
    \State Update $\theta$ by minimizing $\|v_\theta(x_t,t)-b_t(y)\|_m^2$.
\EndWhile

\Statex \textbf{TCM Training}
\State $R_t(y)\gets\exp(-A_t(y))\exp(y)$, $f_\theta(x,t)\gets xR_t(h_\theta(x,t))$.
\While{not converged}
    \State Sample $x_0\sim\rho_0$, $x_1\sim\rho_1$, $t\sim\mathcal{U}[0,1]$.
    \State $y\gets\log(x_0^{-1}x_1)$, $x_t\gets x_0\exp(A_t(y))$.
    \State $u_t\gets b_t(y)$ for TCT, $u_t\gets \bar b_t(x_t)$ for TCD.
    \State $\dot{\hat y}_t\gets\partial_t h_\theta(x_t,t)+D_x^\ell h_\theta(x_t,t)[u_t]$.
    \State Update $\theta$ by minimizing residual $\|\omega_t\|_m^2$.
\EndWhile

\Statex \textbf{MoTFM Training}
\While{not converged}
    \State Sample $(x_0,\xi_0)\sim\mu_0$, $(x_1,\xi_1)\sim\mu_1$, $t\sim\mathcal{U}[0,1]$.
    \State Set $\xi_t^*\gets a(t)\xi_0+b(t)\xi_1$ and integrate $x_t^*$ from $x_0$ using $\xi_t^*$.
    \State $u\gets\log(x_1(x_1^*)^{-1})$, $q_t\gets\exp(\eta(t)u)x_t^*$.
    \State $\xi_t\gets\xi_t^*+\dot{\eta}(t)\mathrm{Ad}(x_t^*)^{-1}u$.
    \State Compute $v_t=\dot{\xi}_t$ from the corrected bridge.
    \State Update $\theta$ by minimizing $\|a_\theta(q_t,\xi_t,t)-v_t\|_m^2$.
\EndWhile
\end{algorithmic}
\end{algorithm}

\subsection{Endpoint-Constrained Trivialized Flow Matching}

Fix an open set $U\subset \mathfrak g$ on which $\exp$ is a diffeomorphism onto its image. For endpoints satisfying $x_0^{-1}x_1\in \exp(U)$, define the relative endpoint label $y=\log(x_0^{-1}x_1)\in U$. Throughout, we assume that $G$ is connected and that this relative displacement lies in $\exp(U)$. This is typically much less restrictive than requiring the endpoints to lie in one chart, since $\rho_0$ and $\rho_1$ can have support that no single chart covers while their relative displacements remain small. The fundamental object in TFM is an \textbf{\textit{algebraic bridge map}} $A:[0,1]\times U\to \mathfrak g$, written $A_t(y)$, satisfying $A_0(y)=0$ and $A_1(y)=y$. It induces the group-valued bridge
\[
    x_t = x_0\exp(A_t(y)).
\]
By construction, this path satisfies $x_t|_{t=0}=x_0$ and $x_t|_{t=1}=x_1$. Its left-trivialized velocity is
\[
    b_t(y)=(L_{x_t^{-1}})_*\dot x_t=J_\ell(A_t(y))[\partial_t A_t(y)],
\]
where $J_\ell(u)[v]=(L_{\exp(u)^{-1}})_*d\exp_u[v]
=\frac{1-\exp(-\operatorname{ad}_u)}{\operatorname{ad}_u}[v]$ is the left
Jacobian of the exponential map. Thus any choice of $A_t$ determines
an endpoint-constrained conditional vector field $b_t(y)\in\mathfrak g$, as shown in the following proposition. The proof is given in Appendix~\ref{app:algebra-paths}.
\begin{proposition}\label{prop: endpoint_match}
Let $A:[0,1]\times U\to\mathfrak g$, $(t,y)\mapsto A_t(y)$, be $C^1$ in $t$,
and suppose $ A_0(y)=0, A_1(y)=y, y\in U.$ Then, for $y=\log(x_0^{-1}x_1)$, the curve $ x_t=x_0\exp(A_t(y))$
connects $x_0$ to $x_1$. Its left-trivialized velocity is $b_t(y):=(L_{x_t^{-1}})_*\dot x_t=J_\ell(A_t(y))[\partial_tA_t(y)].$
\end{proposition}

\textbf{Trivialized Flow Matching.} Proposition~\ref{prop: endpoint_match} gives the pathwise object used in TFM. Let
$\pi$ be a coupling of $\rho_0$ and $\rho_1$, and sample
$(x_0,x_1)\sim\pi$. Define
\[
    y=\log(x_0^{-1}x_1),\qquad x_t=x_0\exp(A_t(y)).
\]
Let $\rho_t$ denote the law of
$x_t$. The corresponding marginal trivialized velocity field is $\bar b_t(x)=\mathbb E[b_t(y)\mid x_t=x].$
Thus the marginal probability flow is the left-trivialized ODE $\dot x_t=(L_{x_t})_*\bar b_t(x_t).$ TFM learns $\bar b_t$ by regressing an algebra-valued neural vector field
$v_\theta:G\times[0,1]\to\mathfrak g$ onto the conditional bridge field. With
respect to a chosen inner product on $\mathfrak g$, the \textbf{\textit{TFM objective}} is
\[
    \mathcal L_{\mathrm{TFM}}(\theta)=\mathbb E_{t,(x_0,x_1)}\left[\|v_\theta(x_t,t)-b_t(y)\|_m^2\right].
\]
For each fixed $t$ the minimizer satisfies $v_\theta^\star(x,t)=\mathbb E[b_t(y)\mid x_t=x]=\bar b_t(x).$ Therefore, the learned left-trivialized dynamics agree with the marginal bridge dynamics. The model only parameterizes a vector field in the fixed linear space $\mathfrak g$, and the tangent vector in $T_{x_t}G$ is obtained by left translation. Sampling integrates the learned field with exponential updates on the group and never evaluates $\log(x_t)$, so intermediate states do not need to stay in the chart used for the endpoint labels. The training and sampling algorithms are in \cref{alg:tgm_training,alg:tgm_sampling}. Next, we discuss concrete choices of $A_t$.

\textbf{Collinear Bridges.} A simple choice of the bridge is choosing a scalar schedule
$s\in C^1([0,1])$ with $s(0)=0$ and $s(1)=1$, and setting
$A_t(y)=s(t)y$. Then $x_t=x_0\exp(s(t)y),$ and $b_t(y)=\dot s(t)y$.
We refer to this path as the collinear path and the corresponding model as Col-TFM, as the path remains in the one-parameter subgroup generated by $y$ and the bridges lie in the span of $y$. In this case, the generative path is equivalent up to implementation to general Lie group flow matching (LFM) defined with the exponential curve~\cite{sherry2025flow} and, when $G$ has a bi-invariant metric, to Riemannian flow matching~\cite{chen2024flow}. Thus, Col-TFM can be seen as a generalization of LFM and RFM on Lie groups. Under a bi-invariant metric, collinear paths are geodesics and locally minimize energy, which makes them a natural choice. However, they confine the group trajectory to a one-parameter subgroup.

\textbf{Non-Collinear Bridges. } Note that in general $A_t(y)$ need not lie in the span of $y$. In fact, Proposition~\ref{prop: endpoint_match} shows that any $C^1$ map $A_t(y)$ satisfying $A_0(y)=0$ and $A_1(y)=y$ gives an exact
endpoint-constrained bridge. As a result, TFM enables more flexible generative path design than prior Lie group or Riemannian flow matching methods. Paths can be tailored to specific Lie groups or downstream tasks, for example with non-commuting dynamics or by avoiding poorly conditioned regions near branch cuts. In particular, we discuss below P-TFM, a construction of non-collinear paths for general tasks. The exact details are in Appendix~\ref{app:non_collinear}, along with other potential non-collinear bridges such as torsion-guided generative paths.

\textbf{Preconditioned Paths.} We introduce \textbf{preconditioned TFM (P-TFM)}, a non-collinear variant that makes it easier to reconstruct the endpoint from a predicted bridge label. Let $s\in C^1([0,1])$ satisfy $s(0)=0,s(1)=1$, and let $a\in C^1([0,1])$ satisfy $a(0)=a(1)=0$ and $a(t)>0$ for $t\in(0,1)$. Let $H:\mathfrak g\to\mathfrak g$ be self-adjoint. For $\rho\ge0$, define $P_t^\rho=I+\rho a(t)H$ and
\[
A_t^\rho(y)=y-(1-s(t))P_t^\rho y.
\]
Equivalently, $A_t^\rho(y)=s(t)y-\rho(1-s(t))a(t)Hy$. Then $A_0^\rho(y)=0$ and $A_1^\rho(y)=y$, so $x_t^\rho=x_0\exp(A_t^\rho(y))$ is an exact endpoint-constrained bridge. Its conditional bridge field is
\[
b_t^\rho(y)=J_\ell(A_t^\rho(y))[\partial_tA_t^\rho(y)],\qquad \partial_tA_t^\rho(y)=\dot s(t)P_t^\rho y-(1-s(t))\partial_tP_t^\rho y.
\]
When $\rho>0$, $A_t^\rho(y)$ does not lie in the one-dimensional subspace spanned by $y$ and is therefore non-collinear. This bridge is chosen to better map $y$ to the remaining endpoint displacement, so that different bridge labels $y$ map to more distinct endpoints. Define $R_t^\rho(y)=\exp(-A_t^\rho(y))\exp(y)$ to be the residual map, so that along the bridge $(x_t^\rho)^{-1}x_1=R_t^\rho(y)$. Let $D_t^\rho(y)=(L_{R_t^\rho(y)^{-1}})_*D_yR_t^\rho(y)$ be the left-trivialized differential of the residual map. We only consider times $t\le1-\epsilon$, since $R_1^\rho(y)=e$ is constant and cannot be inverted. Define $\mathcal H_\epsilon(\rho)=\int_0^{1-\epsilon}\mathbb E\left[\|(D_t^\rho(y))^{-1}\|_{F,m}^2\right]dt,$
where $y=\log(x_0^{-1}x_1)$. Since $(D_t^\rho(y))^{-1}$ measures the sensitivity of recovering the bridge label from the residual displacement, $\mathcal H_\epsilon(\rho)$ measures the average conditioning of the endpoint residual map, and we have the following proposition:

\begin{proposition}\label{prop: preconditioned_paths}
Suppose $Y$ lies in a compact subset of the logarithm chart, and assume that for sufficiently small $\rho$, the corresponding $A_t^\rho(Y)$ and $R_t^\rho(Y)$ remain in compact sets on which the relevant Jacobians are well-defined. If $H=H^{\dagger_m}\succeq0$ and $\operatorname{tr}_m(H)>0$, then, on a sufficiently small chart, $\left.\frac{d}{d\rho}\mathcal H_\epsilon(\rho)\right|_{\rho=0}<0$. Consequently, for all sufficiently small $\rho>0$, $\mathcal H_\epsilon(\rho)<\mathcal H_\epsilon(0)$.
\end{proposition}

The proof is given with Proposition~\ref{prop: preconditioned_paths_appendix} in the appendix. Proposition~\ref{prop: preconditioned_paths} shows that P-TFM locally improves the residual endpoint-learning problem. In a small logarithm chart, $D_t^\rho(y)=(1-s(t))(I+\rho a(t)H)+O(\|y\|_m)$. Thus increasing $\rho$ in a positive direction decreases the norm of $(D_t^\rho(y))^{-1}$ to first order. Equivalently, nearby labels become more separated through the residual map $R_t^\rho$, so different labels produce more distinguishable remaining motions toward their endpoints.

\subsection{Trivialized Consistency Models} 
We next define \textbf{\textit{Trivialized Consistency Models (TCM)}}, the few-step generative model on $G$. For a bridge map $A_t$ as above, define the endpoint-residual map $R_t(y):=\exp(-A_t(y))\exp(y).$
Along an exact bridge $x_t=x_0\exp(A_t(y))$, we have $x_t^{-1}x_1=R_t(y)$. Let $h_\theta:G\times[0,1]\to U$ be a bridge-label predictor. We define the TCM endpoint map by
\[
    f_\theta(x,t):=xR_t(h_\theta(x,t))=x\exp(-A_t(h_\theta(x,t)))\exp(h_\theta(x,t)).
\]
The boundary condition $A_1(y)=y$ implies $R_1(y)=e$, so $f_\theta(x,1)=x$, which satisfies the consistency boundary condition at $t=1$. For $t<t+\Delta$, the \textbf{\textit{discrete TCM objective}} is
\[
    \mathcal L_{\mathrm{TCM},\Delta}(\theta)=\mathbb E\left[d_m(f_\theta(x_t,t),\operatorname{sg}(f_\theta(x_{t+\Delta},t+\Delta)))^2\right],
\]
where $x_t=x_0\exp(A_t(y))$, $x_{t+\Delta}=x_0\exp(A_{t+\Delta}(y))$, and $\operatorname{sg}$ denotes the stop-gradient operator. 

\textbf{Continuous Consistency Distillation and Training.} As the discrete consistency objective typically incurs significant error that is amplified in curved geometry~\cite{cheng2025riemannian}, we propose to instead use its continuous-time limit. Let $\bar b_t(x)=\mathbb E[b_t(y)\mid x_t=x]$ be the marginal trivialized velocity field from TFM, and write $\hat y_t=h_\theta(x_t,t)$ and $R_t^\theta=R_t(\hat y_t)$. The following proposition gives the \textbf{\textit{continuous TCM distillation objective}}:

\begin{proposition}\label{thm:tcm_continuous}
Assume the preceding objects are $C^1$ and that the local metric expansion is uniformly integrable along the sampled paths. Then $ \lim_{\Delta\to 0}\Delta^{-2}\mathcal L_{\mathrm{TCM},\Delta}=\mathbb E\left[\|\omega_t\|_m^2\right],$
where
\[
\omega_t=\operatorname{Ad}_{(R_t^\theta)^{-1}}\bar b_t(x_t)+\operatorname{Ad}_{\exp(-\hat y_t)}J_\ell(-A_t(\hat y_t))[-\partial_tA_t(\hat y_t)-D_yA_t(\hat y_t)[\dot{\hat y}_t]]+J_\ell(\hat y_t)[\dot{\hat y}_t].
\]
\[
\dot{\hat y}_t=\partial_t h_\theta(x_t,t)+D_x^\ell h_\theta(x_t,t)[\bar b_t(x_t)].
\]
\end{proposition}
The proof is given in Appendix~\ref{app:continuous-consistency}. Thus the \textbf{\textit{continuous distillation TCM objective}} is $\mathcal L_{\mathrm{TCD}}^{\mathrm{cont}}(\theta)=\mathbb E[\|\omega_t\|_m^2]$. For consistency training, let $D_t(y):=(L_{R_t(y)^{-1}})_*D_yR_t(y):\mathfrak g\to\mathfrak g$. The following justifies replacing the marginal bridge with the conditional bridge $y$ sampled during training:

\begin{proposition}\label{prop:tcm_training}
Fix $t<1$, and suppose $D_t(y)$ is invertible on the labels under consideration. Consider the unscaled stop-gradient consistency update in a fixed local chart on $G$. Let $\mathcal L_{\Delta}^{\mathrm{marg}}$ denote the loss obtained by evolving the detached branch with the marginal velocity $\bar b_t(x_t)$, and let $\mathcal L_{\Delta}^{\mathrm{cond}}$ denote the loss obtained by evolving it with the sampled conditional velocity $b_t(y)$. Then, under the usual local $C^2$-bounds on $f_\theta$,
\[
    \nabla_\theta^{\operatorname{sg}}\mathcal L_{\Delta}^{\mathrm{cond}}=\nabla_\theta^{\operatorname{sg}}\mathcal L_{\Delta}^{\mathrm{marg}}+O(\Delta^2),\qquad \Delta\downarrow 0.
\]
Thus, the two constructions have the same first-order population training vector field.
\end{proposition}
Consequently, the \textbf{\textit{continuous consistency training objective}} is
\[
    \mathcal L_{\mathrm{TCT}}^{\mathrm{cont}}(\theta)=\mathbb E_{t,(x_0,x_1)}\left[\|\omega_t^{\mathrm{cond}}\|_m^2\right],
\]
where $\dot{\hat y}_t^{\mathrm{cond}}=\partial_t h_\theta(x_t,t)+D_x^\ell h_\theta(x_t,t)[b_t(y)]$ and
\[
    \omega_t^{\mathrm{cond}}=\operatorname{Ad}_{(R_t^\theta)^{-1}}b_t(y)+\operatorname{Ad}_{\exp(-\hat y_t)}J_\ell(-A_t(\hat y_t))[-\partial_tA_t(\hat y_t)-D_yA_t(\hat y_t)[\dot{\hat y}_t^{\mathrm{cond}}]]+J_\ell(\hat y_t)[\dot{\hat y}_t^{\mathrm{cond}}].
\]

The proof is in Appendix~\ref{app:conditional-replacement}. The training and sampling algorithms are in \cref{alg:tgm_training,alg:tgm_sampling}.

\begin{wrapfigure}{r}{0.5\textwidth}
    \centering
    \vspace{-1em}
    \includegraphics[width=\linewidth]{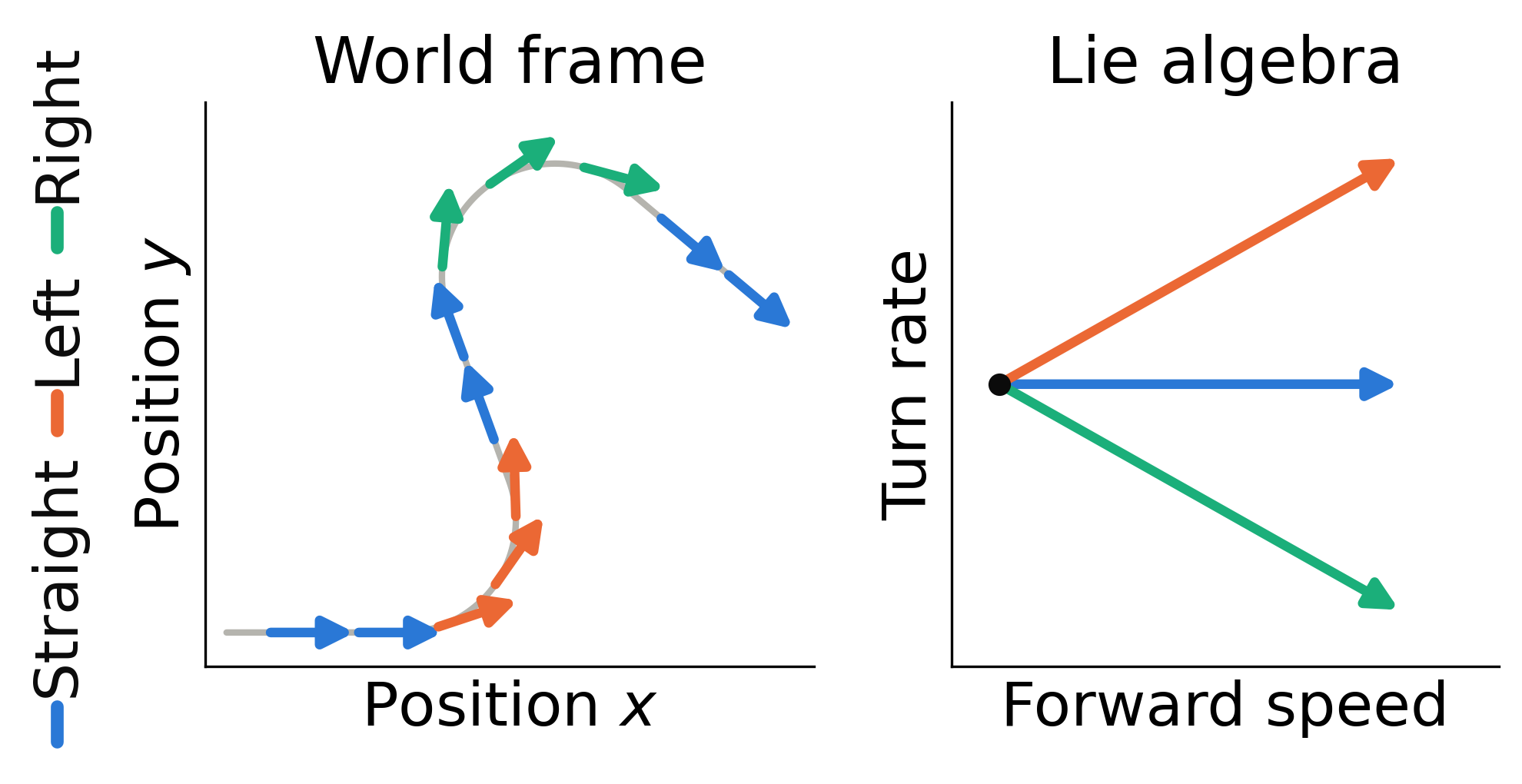}
    \caption{Planar robot on $SE(2)$. The same body-frame control gives different world-frame tangent vectors as the robot rotates (left), but has fixed coordinates in the Lie algebra (right).}
    \label{fig:se2_example}
    \vspace{-1.0em}
\end{wrapfigure}
\textbf{Comparison to RCM.} TCM fixes a single vector space $\mathfrak{g}$ instead of modeling a vector field that changes with respect to position. Thus, the TCM loss is simpler in that it does not compute geometric terms that account for differentiating and transporting vectors across position-dependent tangent spaces, such as the covariant derivative and Christoffel symbols. RCM requires these terms, whereas TCM represents the corresponding quantities in the fixed Lie algebra. On Lie groups without a bi-invariant metric, RCM also requires simulation of Euler-Arnold dynamics, which TCM avoids. As an example, consider a planar robot with three body-frame controls in \cref{fig:se2_example}: moving straight, turning left, and turning right. Applying each control generates a trajectory of poses in $SE(2)$. In RCM, the velocity at each pose lies in a different tangent space, so the same body-frame control corresponds to different world-frame tangent vectors as the robot rotates. TCM instead left-trivializes these velocities into the Lie algebra, where each body-frame control has a consistent coordinate representation at every pose. We show that this leads to better performance and faster convergence in \cref{sec: experiments}.

\subsection{Momentum Extensions of TFM and TCM}
TDM~\cite{zhu2025trivialized} established left-trivialized momentum dynamics for diffusion on Lie groups. However, its invariant reference distribution relies on a normalizable Haar measure, which restricts it to compact Lie groups. Here we propose MoTFM and MoTCM, which extend TFM and TCM to allow the Lie algebra path to have true dynamics of its own. To our knowledge, these are the first momentum-based flow matching and consistency models on Lie groups. Instead of an invariant reference distribution, they use an explicit endpoint correction that pulls the generative path toward a reference path, giving a bridge that reaches the target endpoint exactly and preserves the prescribed endpoint momenta, including on non-compact Lie groups.

\textbf{Momentum Trivialized Flow Matching.} Let $\mu_0,\mu_1$ be source and target distributions on $G\times\mathfrak g$. Given endpoint data $(x_0,\xi_0),(x_1,\xi_1)\in G\times\mathfrak g$, choose $a,b\in C^1([0,1])$ with $a(0)=1,a(1)=0,b(0)=0,b(1)=1$, and let $\xi_t^*=a(t)\xi_0+b(t)\xi_1$. However, this naive interpolation does not in general connect $x_0$ to $x_1$. To overcome this difficulty, let $x_t^*$ solve $\dot x_t^*=(L_{x_t^*})_*\xi_t^*$ with $x_0^*=x_0$. Assuming $E=x_1(x_1^*)^{-1}$ lies in the logarithm chart, set $u=\log(E)$. For $\eta\in C^2([0,1])$ satisfying $\eta(0)=0,\eta(1)=1,\dot\eta(0)=\dot\eta(1)=0$, define $z_t=\exp(\eta(t)u)$ and $q_t=z_tx_t^*$. The final generative path on $G$ is then $x_t = q_t$. The following proposition justifies the validity of this choice:

\begin{proposition}\label{prop:momentum_endpoint}
The path $q_t=z_tx_t^*$ satisfies $q_0=x_0$ and $q_1=x_1$. Its left-trivialized velocity is
\[
\xi_t=\xi_t^*+\dot\eta(t)\operatorname{Ad}_{(x_t^*)^{-1}}u;\qquad
\dot\xi_t=\dot\xi_t^*+\ddot\eta(t)\operatorname{Ad}_{(x_t^*)^{-1}}u-\dot\eta(t)[\xi_t^*,\operatorname{Ad}_{(x_t^*)^{-1}}u].
\]
In particular, $\xi(0)=\xi_0$ and $\xi(1)=\xi_1$.
\end{proposition}
Thus the corrected bridge gives endpoint-matching dynamics on $G\times\mathfrak g$. Since the pose velocity is already given by the state variable $\xi_t$, MoTFM only needs to learn the acceleration field. Let $a_\theta:G\times\mathfrak g\times[0,1]\to\mathfrak g$. The \textbf{\textit{momentum trivialized flow matching loss}} is then
\[
    \mathcal L_{\mathrm{MoTFM}}(\theta)=\mathbb E_{t,((x_0,\xi_0),(x_1,\xi_1))}\left[\|a_\theta(q_t,\xi_t,t)-\dot{\xi_t}\|_m^2\right].
\]
The proof and further theoretical guarantees for MoTFM, such as path stability bounds, are given in Appendix~\ref{app:momentum-correction}. The training and sampling algorithms are in \cref{alg:tgm_training,alg:tgm_sampling}.

\textbf{Momentum Trivialized Consistency Models.}
For few-step generation, let $f_\theta=(f_\theta^x,f_\theta^\xi):G\times\mathfrak g\times[0,1]\to G\times\mathfrak g$. We use the endpoint maps
\[
f_\theta^x(x,\xi,t)=x\exp(u_\theta(x,\xi,t)),\qquad u_\theta(x,\xi,t)=r(t)h_\theta^x(x,\xi,t),
\]
and $f_\theta^\xi(x,\xi,t)=\xi+r(t)h_\theta^\xi(x,\xi,t)$, where $r(1)=0$. The derivation for the consistency loss follows the same structure as TCM, and thus we defer the details to Appendix~\ref{app: theory}. The loss can be written as 
\[
\begin{split}
    \mathcal L_{\mathrm{MoTCM}}^{\mathrm{cont}}(\theta)
    =\mathbb E\Big[&
    \|\operatorname{Ad}_{\exp(-u_t)}\xi_t+J_\ell(u_t)[\dot r(t)h_\theta^x+r(t)(\partial_t h_\theta^x+D_x^\ell h_\theta^x[\xi_t]+D_\xi h_\theta^x[\dot\xi_t])]\|_m^2 \\
    &+\|\dot\xi_t+\dot r(t)h_\theta^\xi+r(t)(\partial_t h_\theta^\xi+D_x^\ell h_\theta^\xi[\xi_t]+D_\xi h_\theta^\xi[\dot\xi_t])\|_m^2\Big]
\end{split}
\]
The derivation is given in Appendix~\ref{app:momentum-consistency}. As training consistency models with second order dynamics is largely unexplored and consistency models are known to exhibit training instabilities~\cite{lu2024simplifying}, we show a proof of concept for MoTCM in Appendix~\ref{app:motcm}. Exploring the training dynamics of consistency models with momentum in general is outside the scope of this paper.

\section{Experiments}\label{sec: experiments}
 We evaluate TGM in 4 settings: (1) on compact Lie groups, which is standard for benchmarking in prior works, where we adopt the $SO(3)$ benchmarks from RCM~\cite{cheng2025riemannian} to test both many-step and few-step generation; (2) on non-compact Lie groups, which is more difficult and rarely tested in prior works; and (3) on protein backbone generation and (4) on robot grasp generation, which test TGM on real-world tasks. We let TCT and TCD denote continuous consistency training and distillation.

\begin{table}[t]
\centering
\caption{MMD ($10^{-2}$) comparison of TGM variants against their respective baselines on $SO(3)$ datasets, averaged over 5 runs, where lower is better. Asterisks mark our proposed models, and the suffix on a flow matching model gives its number of sampling steps. The best result in each category is bolded. TGM variants all significantly outperform their respective baseline models.}
\label{tab:mmd_results_so3}
\setlength{\tabcolsep}{3pt}
\resizebox{\textwidth}{!}{
\begin{tabular}{lcccccccccc}
\toprule 
\multirow{2}{*}{$\mathrm{MMD}\downarrow/10^{-2}$}
& \multicolumn{4}{c}{\textit{Flow matching}}
& \multicolumn{2}{c}{\textit{Consistency training}}
& \multicolumn{2}{c}{\textit{Consistency distillation}}
& \multicolumn{2}{c}{\textit{With momentum}} \\
\cmidrule(lr){2-5}
\cmidrule(lr){6-7}
\cmidrule(lr){8-9}
\cmidrule(lr){10-11}
& RFM-100 & RFM-2 & P-TFM-100$^{*}$ & P-TFM-2$^{*}$
& RCT & TCT$^{*}$
& RCD & TCD$^{*}$
& TDM & MoTFM$^{*}$ \\
\midrule
Cone
& 1.63{\scriptsize$\pm$0.17} & 13.87{\scriptsize$\pm$0.64} & \textbf{0.72}{\scriptsize$\pm$0.11} & 12.07{\scriptsize$\pm$0.57}
& 8.06{\scriptsize$\pm$0.76} & \textbf{3.34}{\scriptsize$\pm$0.31}
& 7.21{\scriptsize$\pm$0.40} & \textbf{4.17}{\scriptsize$\pm$0.18}
& 1.32{\scriptsize$\pm$0.15} & \textbf{0.69}{\scriptsize$\pm$0.07} \\
Fisher
& 2.08{\scriptsize$\pm$0.07} & 12.79{\scriptsize$\pm$0.40} & \textbf{1.25}{\scriptsize$\pm$0.09} & 10.17{\scriptsize$\pm$0.55}
& 10.74{\scriptsize$\pm$0.36} & \textbf{2.32}{\scriptsize$\pm$0.17}
& 9.30{\scriptsize$\pm$0.12} & \textbf{2.04}{\scriptsize$\pm$0.30}
& 4.52{\scriptsize$\pm$0.26} & \textbf{1.64}{\scriptsize$\pm$0.05} \\
Line
& 2.22{\scriptsize$\pm$0.12} & 9.56{\scriptsize$\pm$0.64} & \textbf{1.31}{\scriptsize$\pm$0.07} & 6.72{\scriptsize$\pm$0.13}
& 6.29{\scriptsize$\pm$0.68} & \textbf{1.72}{\scriptsize$\pm$0.06}
& 5.14{\scriptsize$\pm$0.42} & \textbf{1.31}{\scriptsize$\pm$0.15}
& 2.46{\scriptsize$\pm$0.18} & \textbf{0.70}{\scriptsize$\pm$0.06} \\
\bottomrule
\end{tabular}
}
\end{table}

\begin{wrapfigure}{r}{0.45\textwidth}
    \centering
    \vspace{-1em}
    \includegraphics[width=\linewidth]{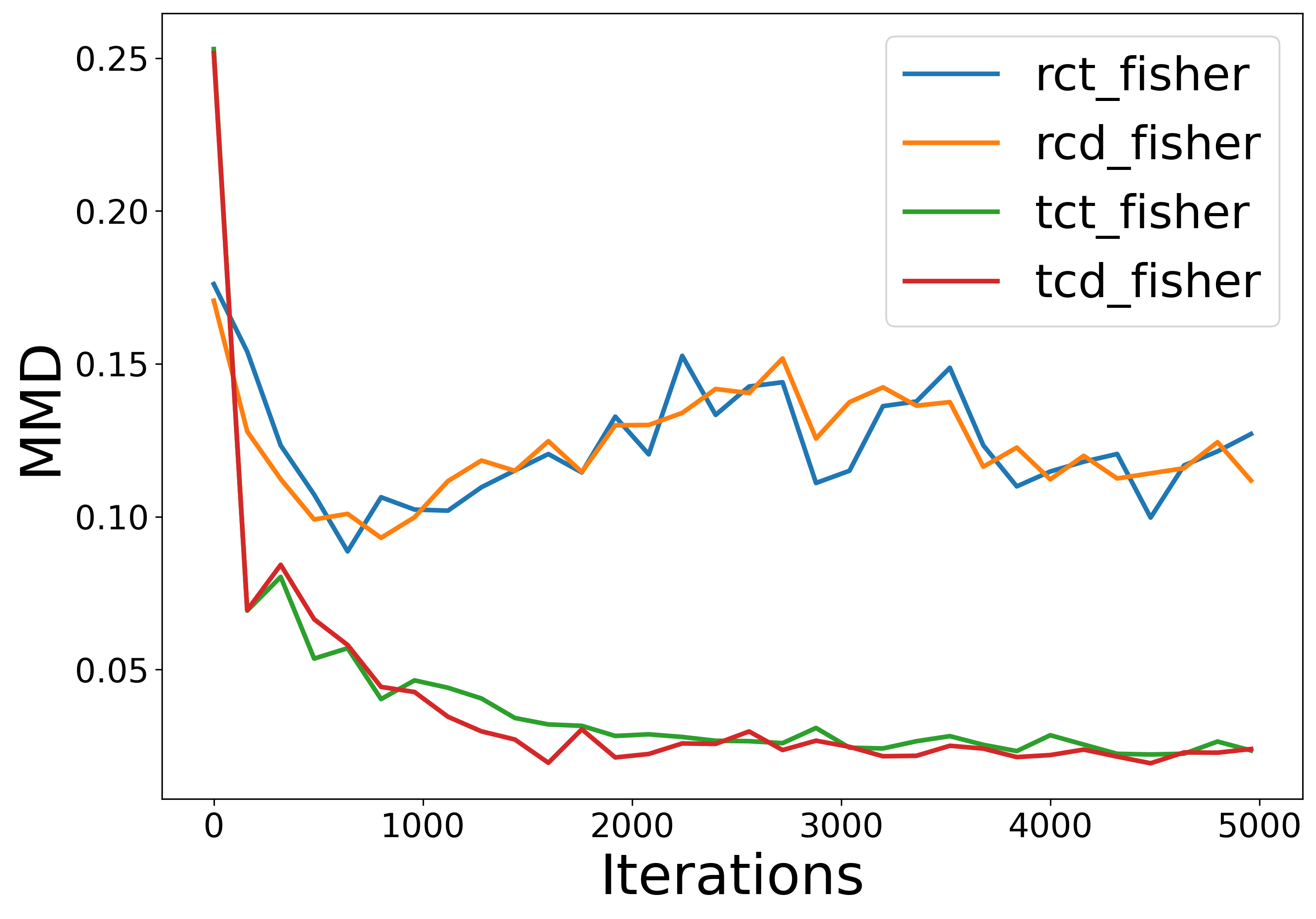}
    \caption{MMD of the Fisher dataset for TCM and RCM models as training progresses. TCM models have much faster convergence.}
    \label{fig:so3_mmd_curves}
    \vspace{-1.0em}
\end{wrapfigure}

\subsection{Experiments on \texorpdfstring{$SO(3)$}{SO(3)}}
\label{subsec:experiments-on-so3}

For experiments on $SO(3)$, we follow the setup in~\cite{cheng2025riemannian, liu2023delving}, where we use synthetic
datasets with three different modes (Cone, Fisher, Line). For each dataset, $100$K data points are sampled for training and $10$K separate data points are used for MMD evaluation. We test each TGM variant against the current state-of-the-art baseline in its category: (1) P-TFM against RFM~\cite{chen2024flow} for flow matching, which tests the advantages of non-collinear paths since on $SO(3)$, RFM, LFM~\cite{sherry2025flow}, and Col-TFM are equivalent up to implementation differences; (2) TCM against RCM~\cite{cheng2025riemannian} for consistency models; and (3) MoTFM against TDM~\cite{zhu2025trivialized} for models with momentum. The consistency models are evaluated with $2$ sampling steps, the flow matching models with $100$ and $2$ steps, and the momentum models with $100$ steps. The results, averaged over 5 runs, are in \cref{tab:mmd_results_so3}. We find that each TGM variant significantly outperforms the baselines in its category. P-TFM's improvement over RFM demonstrates the benefit of non-collinear paths. Moreover, TCM achieves significantly better few-step generation quality than P-TFM at the same $2$ steps, demonstrating the advantage of our trivialized consistency models. Momentum can also help, as MoTFM outperforms P-TFM on the Line dataset, while MoTFM is about 33\% faster per training iteration than TDM.

\begin{wraptable}{r}{0.35\textwidth}
\centering
\vspace{-1.0em}
\caption{Runtime comparison between Riemannian baselines and TGM for one training iteration. Asterisks mark our proposed models.}
\label{tab:runtime_comparison}
\resizebox{\linewidth}{!}{
\begin{tabular}{llcc}
\toprule
\textbf{Family} & \textbf{Model} & \textbf{Runtime (s) $\downarrow$} & \textbf{Speedup} \\
\midrule
\multirow{2}{*}{FM}
& RFM & 7.12 & - \\
& TFM$^{*}$ & \textbf{0.39} & $\mathbf{18.26\times}$ \\
\midrule
\multirow{2}{*}{CT}
& RCT & 11.26 & - \\
& TCT$^{*}$ & \textbf{0.73} & $\mathbf{15.42\times}$ \\
\bottomrule
\end{tabular}
}
\vspace{-1.0em}
\end{wraptable}

\textbf{Consistency Model Convergence.} TCM variants not only achieve significantly better performance than RCM variants, but also exhibit much faster convergence. \cref{fig:so3_mmd_curves} shows that across training stages, TCM models converge in far fewer iterations than RCM and have smoother convergence behavior, suggesting that the simpler loss term for TCM, which results from fixing the vector space $\mathfrak{g}$, is easier to optimize. One training iteration of TCM takes at most about 3\% longer than RCM, so the faster convergence carries over to training time.

\begin{table}[t]
\centering
\caption{MMD ($10^{-1}$) and generation time comparison of TGM variants against baselines on $Sp(4,\R)$ datasets, where lower is better. MMD is averaged over 5 runs. Asterisks mark our proposed models. The best result in each category is bolded. The last row gives the time in seconds to generate 10K samples, averaged over 10 iterations, using $100$ steps for flow matching and momentum models and $2$ steps for consistency models. TGM variants alleviate the limitations of prior works and achieve significantly better results.}
\label{tab:mmd_results_symplectic}
\setlength{\tabcolsep}{3pt}
\resizebox{1\textwidth}{!}{
\begin{tabular}{lcccccccccc}
\toprule 
\multirow{2}{*}{$\mathrm{MMD}\downarrow/10^{-1}$}
& \multicolumn{3}{c}{\textit{Flow matching}}
& \multicolumn{2}{c}{\textit{Consistency training}}
& \multicolumn{2}{c}{\textit{Consistency distillation}}
& \multicolumn{2}{c}{\textit{With momentum}} \\
\cmidrule(lr){2-4}
\cmidrule(lr){5-6}
\cmidrule(lr){7-8}
\cmidrule(lr){9-10}
& RFM & Col-TFM$^{*}$ & P-TFM$^{*}$
& RCT & TCT$^{*}$
& RCD & TCD$^{*}$
& TDM & MoTFM$^{*}$ \\
\midrule
Braid
& 5.74{\scriptsize$\pm$0.21} & 0.57{\scriptsize$\pm$0.08} & \textbf{0.41}{\scriptsize$\pm$0.04}
& 7.25{\scriptsize$\pm$0.53} & \textbf{2.03}{\scriptsize$\pm$0.23}
& 7.13{\scriptsize$\pm$0.19} & \textbf{2.14}{\scriptsize$\pm$0.34}
& 2.01{\scriptsize$\pm$0.20} & \textbf{1.70}{\scriptsize$\pm$0.20} \\
Quantum
& 4.84{\scriptsize$\pm$0.57} & 0.58{\scriptsize$\pm$0.23} & \textbf{0.48}{\scriptsize$\pm$0.16}
& 5.70{\scriptsize$\pm$0.33} & \textbf{1.29}{\scriptsize$\pm$0.32}
& 5.77{\scriptsize$\pm$0.56} & \textbf{1.45}{\scriptsize$\pm$0.46}
& 1.93{\scriptsize$\pm$0.38} & \textbf{1.06}{\scriptsize$\pm$0.23} \\
Optics
& 6.89{\scriptsize$\pm$0.56} & 0.77{\scriptsize$\pm$0.17} & \textbf{0.47}{\scriptsize$\pm$0.09}
& 7.42{\scriptsize$\pm$0.55} & \textbf{1.58}{\scriptsize$\pm$0.14}
& 8.27{\scriptsize$\pm$0.79} & \textbf{2.19}{\scriptsize$\pm$1.33}
& 5.88{\scriptsize$\pm$0.44} & \textbf{0.78}{\scriptsize$\pm$0.28} \\
\midrule
Generation Time (s)
& 131.21{\scriptsize$\pm$0.14} & \textbf{1.31}{\scriptsize$\pm$0.03} & \textbf{1.30}{\scriptsize$\pm$0.03}
& 1.39{\scriptsize$\pm$0.04} & \textbf{0.10}{\scriptsize$\pm$0.01}
& 1.39{\scriptsize$\pm$0.06} & \textbf{0.10}{\scriptsize$\pm$0.01}
& 6.24{\scriptsize$\pm$0.06} & \textbf{2.33}{\scriptsize$\pm$0.07} \\
\bottomrule
\end{tabular}
}
\end{table}

\subsection{Experiments on Non-Compact Lie Groups}
We test TGM on more difficult non-compact Lie groups, which pose many challenges to prior works. Since they are non-compact, momentum-based models such as TDM face difficulty connecting their source distribution to the target distribution. Additionally, since many of them do not admit a bi-invariant metric, RFM and RCM require simulating Euler-Arnold dynamics~\cite{chen2024flow}, which reduces efficiency and accuracy. Many are also \textit{simple Lie groups}, which do not decompose as the direct or semi-direct product of smaller non-trivial Lie groups, and thus prior methods cannot generate separately on the factors, a common workaround on $SE(3)$~\cite{yim2023frameflow, yim2023framediff}. We build 3 datasets on the real symplectic group $Sp(4,\R)$: a squeeze-braid dataset, a two-mode Gaussian quantum circuit dataset, and a paraxial optics ray-transfer dataset. The latter two are motivated by symplectic structures in continuous quantum systems and classical optics theory~\cite{arvind1995real, simon2000structure}.

\textbf{Results.} The results are shown in~\cref{tab:mmd_results_symplectic}. Across all three datasets, TGM variants significantly outperform their corresponding baselines. For flow matching, Col-TFM already improves over RFM by avoiding Euler-Arnold simulation, while P-TFM further improves performance. For consistency models, TCT and TCD reduce MMD substantially compared with RCT and RCD, showing the benefit of fixing the learning problem in the Lie algebra rather than differentiating position-dependent vector fields. The continuous models also improve on their discrete counterparts, as shown in Appendix~\ref{app:tcm_discrete_continuous}. For momentum models, MoTFM improves over TDM, demonstrating that TGM alleviates TDM's limitations on non-compact Lie groups. TGM variants also generate samples faster. TFM and TCM avoid Euler-Arnold simulation, giving about 100X and 14X speedups over RFM and RCM, and MoTFM is about 2.7X faster than TDM.

\textbf{Runtime. } We compare the runtime for one optimizer step of TGM variants against RFM and RCM, as the latter two require simulating Euler-Arnold dynamics on $Sp(4,\R)$ due to the lack of a bi-invariant metric. As shown in \cref{tab:runtime_comparison}, TFM and TCT avoid this simulation and achieve over 15X speedup compared to the Riemannian models. The speedup is specific to the setting where the group lacks a bi-invariant metric, where RFM and RCM require Euler-Arnold simulation.

\begin{wraptable}{r}{0.6\textwidth}
\centering
\vspace{-1em}
\caption{Unconditional protein backbone generation results. Higher designability and diversity are better, while lower novelty is better. Asterisks mark our proposed model, and the best result in each column is bolded. P-TFM improves significantly over FrameFlow in designability.}
\label{tab:protein_backbone_generation}
\resizebox{\linewidth}{!}{
\begin{tabular}{llcccc}
\toprule
\textbf{Model} & & \textbf{Timesteps} & \textbf{Designability ($\uparrow$)} & \textbf{Diversity ($\uparrow$)} & \textbf{Novelty ($\downarrow$)} \\
\midrule
\multirow{3}{*}{GENIE} 
& \multirow{3}{*}{SDE} 
& 1000 & 0.22 & 0.76 & 0.54 \\
& & 750 & 0.11 & \textbf{0.79} & \textbf{0.51} \\
& & 500 & 0.0 & - & - \\
\midrule
\multirow{2}{*}{FrameDiff} 
& \multirow{2}{*}{SDE} 
& 500 & 0.42 & 0.36 & 0.66 \\
& & 100 & 0.39 & 0.32 & 0.66 \\
\multirow{2}{*}{FrameDiff} 
& \multirow{2}{*}{ODE} 
& 100 & 0.26 & 0.43 & 0.65 \\
& & 10 & 0.16 & 0.53 & 0.66 \\
\midrule
\multirow{3}{*}{FrameFlow} 
& \multirow{3}{*}{ODE} 
& 500 & 0.81 & 0.22 & 0.69 \\
& & 100 & 0.77 & 0.28 & 0.67 \\
& & 10 & 0.33 & 0.54 & 0.63 \\
\midrule
\multirow{3}{*}{P-TFM$^{*}$}
& \multirow{3}{*}{ODE}
& 500 & \textbf{0.88} & 0.18 & 0.72 \\
& & 100 & 0.85 & 0.32 & 0.67 \\
& & 10 & 0.55 & 0.55 & 0.66 \\
\bottomrule
\end{tabular}
}
\vspace{-1.0em}
\end{wraptable}

\begin{figure}[t]
    \centering
    \includegraphics[width=\textwidth]{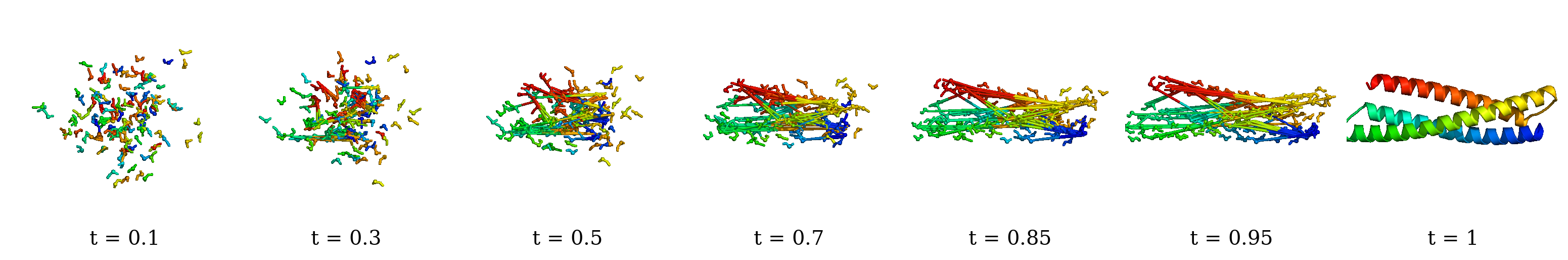}
    \caption{Visualization of the generative trajectory of a protein backbone by P-TFM.}
    \label{fig:protein_generation_trajectory}
    \vspace{-0.5em}
\end{figure}
\subsection{Experiments on Protein Backbone Generation}
\textbf{Experimental Setup.} For protein backbone generation, we follow the experimental setup of FrameFlow~\cite{yim2023frameflow}, training on the SCOPe dataset with proteins of length at most 128 and evaluating on unconditional protein monomer generation. Each protein backbone is represented as a sequence of residue frames $T=(x,R)\in SE(3)^N$, with residue translation $x\in \mathbb{R}^3$ and residue orientation $R\in SO(3)$. As in FrameFlow, we use the product metric on $SE(3)^N$, which allows the translation and rotation components to be trained and sampled independently. The translation path is the same as FrameFlow, namely the linear interpolation $x_t=(1-t)x_0+tx_1$. For the rotation component, we replace FrameFlow's geodesic interpolation, which uses RFM, with the preconditioned algebraic bridge of P-TFM.

\textbf{Evaluation.} We follow the setup of FrameFlow and sample backbones for each length between 60 and 128. For each generated backbone, ProteinMPNN designs sequences and ESMFold folds the designed sequences. We report designability, diversity, and novelty. A backbone is considered designable if the minimum self-consistency RMSD between it and the ESMFold-predicted structures is below $2.0$ \AA. Diversity is computed by clustering designable samples with MaxCluster, and novelty is measured by searching designable samples against PDB structures with FoldSeek and reporting the average maximum TM-score.

\textbf{Results.} The results are shown in Table~\ref{tab:protein_backbone_generation}. P-TFM consistently improves designability over FrameFlow across all sampling budgets, by 0.07 to 0.22, at the same sampling cost since only the learning target changes. Notably, the improvement is the largest for generation with fewer steps, where P-TFM achieves 0.55 designability at 10 steps compared with 0.33 for FrameFlow. We treat designability as the main metric following FrameFlow~\cite{yim2023frameflow}, since it measures whether a generated backbone is biologically feasible, while diversity is only meaningful when designability is reasonably strong. FrameFlow is therefore the most relevant comparison, as the baselines with higher diversity have far lower designability. Additionally, compared with FrameFlow, P-TFM increases diversity at 100 and 10 steps and decreases it by 0.04 at 500 steps, while novelty worsens by at most 0.03, indicating that the improvement does not simply come from collapsing to a narrow set of structures. We visualize the generative path of a backbone generated by P-TFM in \cref{fig:protein_generation_trajectory}, showing a smooth convergence.

\subsection{Experiments on Robot Grasp Generation}
\begin{wraptable}{r}{0.5\textwidth}
\centering
\vspace{-1em}
\caption{Robot grasp generation results without rotation augmentation. Higher success rate and lower EMD are better. Asterisks mark our proposed model, and the best result in each column is bolded. Baseline results are from EquiGraspFlow.}
\label{tab:grasp_generation}
\resizebox{\linewidth}{!}{
\begin{tabular}{lcccc}
\toprule
\multirow{2}{*}{\textbf{Model}} & \multicolumn{2}{c}{\textbf{Mug}} & \multicolumn{2}{c}{\textbf{Laptop}} \\
\cmidrule(lr){2-3}
\cmidrule(lr){4-5}
& Success (\%) ($\uparrow$) & EMD ($\downarrow$) & Success (\%) ($\uparrow$) & EMD ($\downarrow$) \\
\midrule
6-DOF GraspNet~\cite{mousavian2019graspnet} & 32.58 & 0.8285 & 32.96 & 0.7990 \\
PoiNt-SE(3)-Dif~\cite{urain2023se} & 19.14 & 0.7648 & 13.03 & 0.7184 \\
EquiGraspFlow~\cite{lim2024equigraspflow} & 90.56 & 0.4804 & 99.72 & 0.3579 \\
P-TFM$^{*}$ & \textbf{91.76} & \textbf{0.4096} & \textbf{99.76} & \textbf{0.3271} \\
\bottomrule
\end{tabular}
}
\vspace{-1.0em}
\end{wraptable}
\textbf{Experimental Setup.} For robot grasp generation, we follow the experimental setup of EquiGraspFlow~\cite{lim2024equigraspflow}. Given the point cloud of an object, the model generates a distribution of valid 6-DoF grasp poses in $SE(3)$ for a parallel-jaw gripper. We use objects from the ACRONYM dataset~\cite{eppner2021acronym}, whose grasps are labeled by physics simulation, and train without rotation augmentation. EquiGraspFlow models rotation and translation separately, so we keep its translation path and replace its rotation path with P-TFM. We evaluate the Earth Mover's Distance (EMD) between generated and ground-truth grasp poses, and the grasp success rate in simulation.

\textbf{Results.} The results are shown in Table~\ref{tab:grasp_generation}. P-TFM achieves the best success rate and EMD on both object categories. The improvement is largest on the harder Mug category, where P-TFM reduces EMD from 0.4804 to 0.4096 compared with EquiGraspFlow and raises the success rate from 90.56\% to 91.76\%. On Laptop, where EquiGraspFlow already reaches a 99.72\% success rate, P-TFM still lowers EMD from 0.3579 to 0.3271. Since P-TFM only changes the rotation path, these results suggest that non-collinear paths also benefit conditional generation on $SE(3)$.

\section{Conclusion}
We introduced TGM, a framework for generative modeling on Lie groups by learning endpoint-constrained paths in the Lie algebra. This gives rise to TFM, TCM, and momentum-based extensions that avoid position-dependent vector fields, support flexible path design, and address prior challenges on non-compact Lie groups. Experiments on $SO(3)$, ${Sp}(4,\mathbb{R})$, protein backbone and robot grasp generation show that TGM improves sample quality over existing Riemannian and Lie group baselines, and is more efficient on Lie groups without a bi-invariant metric.

\newpage
\ack
Research was supported in part by the DOE Center for Advanced Bioenergy and Bioproducts Innovation (U.S.
Department of Energy, Office of Science, Biological and Environmental Research Program under Award Number DESC0018420). Any opinions, findings, and conclusions or
recommendations expressed in this publication are those of the author(s) and do not necessarily reflect the views of the U.S. Department of Energy.
\bibliographystyle{plain}
\bibliography{main}
\newpage
\appendix

\begin{algorithm}[t]
\caption{Sampling Algorithms for TGM Variants}
\label{alg:tgm_sampling}
\footnotesize
\begin{algorithmic}[1]
\Require Trained networks $v_\theta,h_\theta,a_\theta$; grid $0=t_0<\cdots<t_K=1$.

\Statex \textbf{TFM Sampling}
\State Sample $x_{t_0}\sim\rho_0$.
\For{$k=0,\ldots,K-1$}
    \State $\Delta t\gets t_{k+1}-t_k$.
    \State $x_{t_{k+1}}\gets x_{t_k}\exp(\Delta t\,v_\theta(x_{t_k},t_k))$.
\EndFor
\State \Return $x_{t_K}$.

\Statex \textbf{TCM Sampling with Renoising}
\State Sample $x_{t_0}\sim\rho_0$.
\For{$k=0,\ldots,K-1$}
    \State $\hat{x}_1\gets f_\theta(x_{t_k},t_k)$.
    \State Sample noise $\tilde{x}_0\sim\rho_0$.
    \State $\tilde{y}_k\gets\log(\tilde{x}_0^{-1}\hat{x}_1)$.
    \State $x_{t_{k+1}}\gets\tilde{x}_0\exp(A_{t_{k+1}}(\tilde{y}_k))$.
\EndFor
\State \Return $x_{t_K}$.

\Statex \textbf{MoTFM Sampling}
\State Sample $(x_{t_0},\xi_{t_0})\sim\mu_0$.
\For{$k=0,\ldots,K-1$}
    \State $\Delta t\gets t_{k+1}-t_k$.
    \State $\xi_{k+\frac12}\gets\xi_{t_k}+\frac{\Delta t}{2}a_\theta(x_{t_k},\xi_{t_k},t_k)$.
    \State $x_{t_{k+1}}\gets x_{t_k}\exp(\Delta t\,\xi_{k+\frac12})$.
    \State $\xi_{t_{k+1}}\gets\xi_{k+\frac12}+\frac{\Delta t}{2}a_\theta(x_{t_{k+1}},\xi_{k+\frac12},t_{k+1})$.
\EndFor
\State \Return $x_{t_K}$.
\end{algorithmic}
\end{algorithm}

\section{Background on Lie Groups}\label{app: lie_background}
This section reviews the Lie group concepts used in the paper. See~\cite{Far08} for futher details.

\textbf{Lie Groups and Lie Algebras.} A Lie group $G$ is a group that is also a smooth manifold, such that multiplication and inversion are smooth maps. Many groups in applications are matrix Lie groups, namely closed subgroups of $\GL(n,\R)$. Examples include the rotation group $SO(3)=\{R\in\R^{3\times3}:R^\top R=I,\ \det R=1\}$, the rigid motion group $SE(3)=\R^3\rtimes SO(3)$, and the real symplectic group $Sp(2n,\R)=\{S\in \GL(2n,\R):S^\top JS=J\}$, where $J=\begin{pmatrix}0&I_n\\-I_n&0\end{pmatrix}$. The Lie algebra $\mathfrak g=T_eG$ is the tangent space at the identity $e$. It is a finite-dimensional vector space equipped with a bracket $[\cdot,\cdot]$. For matrix groups, $\mathfrak g$ is a space of matrices and the Lie bracaket is given as $[A,B]=AB-BA$. For example, $\mathfrak{so}(3)$ is the space of skew-symmetric $3\times3$ matrices.

\textbf{Exponential and Logarithm Maps.} The exponential map $\exp:\mathfrak g\to G$ sends $\xi\in\mathfrak g$ to $\gamma(1)$, where $\gamma$ is the one-parameter subgroup with $\dot\gamma(0)=\xi$. For matrix groups, this is the matrix exponential. Since $\exp$ is a local diffeomorphism near $0$, it has a local inverse $\log$ on a chart around the identity. Globally, $\exp$ need not be injective or surjective, and its image lies in the identity component of $G$. On connected compact Lie groups such as $SO(3)$, $\exp$ is surjective but not injective, since rotating by angles $\theta$ and $\theta+2\pi$ about an axis gives the same element. On $Sp(4,\R)$, $\exp$ is neither surjective nor injective. As discussed in the main text, TGM only applies $\log$ to the relative displacement between endpoints.

\textbf{Left Translation and Trivialization.} For $x\in G$, left translation is $L_x(h)=xh$, and its differential $(L_x)_*$ maps $T_hG$ to $T_{xh}G$. The tangent spaces at different group elements are different vector spaces, and thus velocities at different elements cannot be compared without additional structure. Left translation provides this structure by identifying each $T_xG$ with $\mathfrak g$. For a $C^1$ curve $x_t$, the left-trivialized velocity is $\xi_t=(L_{x_t^{-1}})_*\dot x_t\in\mathfrak g$, which for matrix groups is $\xi_t=x_t^{-1}\dot x_t$. In robotics, this is the body-frame velocity, as in \cref{fig:se2_example}.

\textbf{Adjoint Action and Left Jacobian.} The adjoint action $\Ad_x:\mathfrak g\to\mathfrak g$ is the differential at $e$ of the conjugation $h\mapsto xhx^{-1}$, which for matrix groups is $\Ad_x\xi=x\xi x^{-1}$. It converts between left-trivialized frames at different group elements. Its infinitesimal form is $\ad_\xi\eta=[\xi,\eta]$. The left Jacobian $J_\ell(u)[v]=(L_{\exp(u)^{-1}})_*d\exp_u[v]=\frac{1-\exp(-\ad_u)}{\ad_u}[v]$ gives the left-trivialized velocity of a curve $\exp(u_t)$, with $u=u_t$ and $v=\dot u_t$. If $u$ and $v$ commute, then $J_\ell(u)[v]=v$.

\textbf{Metrics and Geodesics.} An inner product on $\mathfrak g$ extends by left translation to a left-invariant Riemannian metric on $G$. The metric is bi-invariant if it is also invariant under right translation, which holds when the inner product is invariant under $\Ad_x$. Under a bi-invariant metric, geodesics through $x$ have the closed form $x\exp(t\xi)$. Compact Lie groups admit bi-invariant metrics, but groups such as $SE(3)$ and $Sp(2n,\R)$ do not. Under a general left-invariant metric, geodesics satisfy the Euler-Arnold equation $\dot\xi_t=\ad_{\xi_t}^{\dagger}\xi_t$, where $\ad^\dagger$ is the adjoint of $\ad$ with respect to the inner product. This equation generally has no closed-form solution and must be simulated numerically, which is the cost that RFM and RCM incur on such groups.

\textbf{Haar Measure and Compactness.} Every Lie group has a left Haar measure, a left-invariant measure that is unique up to scaling. This measure is finite if and only if the group is compact. Thus, only compact Lie groups have a normalizable Haar measure that defines an invariant probability distribution, which is why methods with an invariant reference distribution, such as TDM, are restricted to compact groups.

\section{Theoretical Results and Proofs}\label{app: theory}

This appendix collects the algebraic identities and endpoint constructions used
in the trivialized flow and consistency models. Appendix~\ref{app:endpoint-bridges} treats
non-momentum bridges of the form $x_t=x_0\exp(A_t(y))$, derives the residual
endpoint map, and proves the continuous TCM limit.
Appendix~\ref{app:momentum-correction} treats momentum bridges, where the group
endpoint constraint is not automatic after interpolating velocities.
Appendix~\ref{app:torsion-guided-bridges} then gives a protein-specific path design
on $SE(3)^N$ and its rotation-only specialization.

\subsection{Endpoint-constrained trivialized bridges}
\label{app:endpoint-bridges}

{\color{black}
Let $y=\log(x_0^{-1}x_1)$ in a fixed logarithm chart. We use endpoint-constrained algebra paths $A_t(y)$ satisfying $A_0(y)=0$ and $A_1(y)=y$, and set $x_t=x_0\exp(A_t(y))$. This gives an exact bridge from $x_0$ to $x_1$. Its left-trivialized velocity is
$
b_t(y)=J_\ell(A_t(y))[\partial_tA_t(y)].
$
The collinear choice $A_t(y)=s(t)y$ recovers the usual exponential interpolation, while non-collinear choices of $A_t$ bend the path in $\mathfrak{g}$ without changing the endpoint constraint. The appendix gives the corresponding product-exponential identities and the continuous TCM limit.
}

\subsubsection{Notation and left-trivialized differentials}

For $g\in G$, let $L_g:G\to G$ denote left multiplication. For a $C^1$ curve $x_t\in G$, its left logarithmic derivative is
$$
    \xi_t:=T_{x_t}L_{x_t^{-1}}\dot x_t\in\mathfrak{g},
    \qquad
    \dot x_t=T_eL_{x_t}\xi_t .
$$
For matrix groups this is $\xi_t=x_t^{-1}\dot x_t$. The left Jacobian of the exponential map is
$$
    J_\ell(u)[v]
    :=
    T_{\exp(u)}L_{\exp(u)^{-1}}\,d\exp_u[v]
    =
    \frac{1-\exp(-\operatorname{ad}_u)}{\operatorname{ad}_u}[v],
$$
where the quotient is understood by its convergent power-series expansion on the chosen logarithm chart. Fix an open set $U\subset\mathfrak{g}$ on which $\exp$ is a diffeomorphism onto its image, restrict to endpoint pairs satisfying $x_0^{-1}x_1\in\exp(U)$, and write $y=\log(x_0^{-1}x_1)\in U$. For a smooth map $F:G\to V$, where $V$ is a vector space, derivatives in the group variable are left-trivialized by
$$
    D_x^\ell F(x)[\zeta]
    :=
    \left.\frac{d}{d\varepsilon}\right|_{\varepsilon=0}
    F(x\exp(\varepsilon\zeta)),
    \qquad
    \zeta\in\mathfrak{g}.
$$

\begin{lemma}[Product-exponential derivative]
\label{lem:app-product-exp-derivative}
Let $x_t\in G$ have left-trivialized velocity $\xi_t$, and let $u_t\in\mathfrak{g}$ be $C^1$. If $z_t=x_t\exp(u_t)$, then
$$
    T_{z_t}L_{z_t^{-1}}\dot z_t
    =
    \Ad_{\exp(-u_t)}\xi_t
    +
    J_\ell(u_t)[\dot u_t].
$$
\end{lemma}

\begin{proof}
Differentiate $z_t=x_t\exp(u_t)$ and left-trivialize by $z_t^{-1}=\exp(-u_t)x_t^{-1}$. The contribution from $\dot x_t$ is
$$
    \Ad_{\exp(-u_t)}
    T_{x_t}L_{x_t^{-1}}\dot x_t
    =
    \Ad_{\exp(-u_t)}\xi_t.
$$
The contribution from $\dot u_t$ is
$$
    T_{\exp(u_t)}L_{\exp(u_t)^{-1}}\,d\exp_{u_t}[\dot u_t]
    =
    J_\ell(u_t)[\dot u_t].
$$
Summing the two terms proves the claim.
\end{proof}

\subsubsection{Endpoint-constrained algebra paths}\label{app:algebra-paths}

Let $A:[0,1]\times U\to\mathfrak{g}$, $(t,y)\mapsto A_t(y)$, be $C^1$ in $t$ and satisfy $A_0(y)=0$ and $A_1(y)=y$. Then $x_t=x_0\exp(A_t(y))$ satisfies $x_{t=0}=x_0$ and $x_{t=1}=x_1$. Lemma~\ref{lem:app-product-exp-derivative}, applied with constant base curve $x_0$, gives the conditional bridge field
$$
    b_t(y)
    :=
    T_{x_t}L_{x_t^{-1}}\dot x_t
    =
    J_\ell(A_t(y))[\partial_tA_t(y)].
$$

\paragraph{Collinear bridges.}
The collinear bridge is the special case $A_t(y)=s(t)y$, with $s(0)=0$ and $s(1)=1$. The schedule used in the main construction is
$
s(t)=\gamma t+(1-\gamma)t^2
$
for $\gamma\in\mathbb R$, so that $\dot s(t)=\gamma+2(1-\gamma)t$. Since $A_t(y)$ and $\partial_tA_t(y)$ lie in the same one-dimensional subspace of $\mathfrak{g}$,
$$
    [A_t(y),\partial_tA_t(y)]=0,
    \qquad
    J_\ell(A_t(y))[\partial_tA_t(y)]
    =
    \partial_tA_t(y)
    =
    \dot s(t)y.
$$
Equivalently, the associated Magnus commutators vanish, since the velocity remains in the one-dimensional subalgebra $\mathbb R y$. In the collinear case the Jacobian correction is trivial. For non-collinear paths the factor $J_\ell(A_t(y))$ is part of the left logarithmic derivative.

\paragraph{Non-collinear families.}
The endpoint condition allows several finite-dimensional path families. If $s(0)=0$, $s(1)=1$, $w:U\to\mathfrak{g}$ is smooth, and $\psi(0)=\psi(1)=0$, then
$
A_t(y)=\Ad_{\exp(\psi(t)w(y))}(s(t)y)
$
has the prescribed endpoints. Likewise, for smooth $w_i:U\to\mathfrak{g}$ and scalar schedules $\psi_i$ vanishing at $0$ and $1$,
$
A_t(y)=s(t)y+\sum_{i=1}^k\psi_i(t)[w_i(y),y]
$
also satisfies $A_0(y)=0$ and $A_1(y)=y$. Both families preserve the endpoint identities by construction.

\subsubsection{Residual endpoint map and bridge updates}

Define
$$
    \mathcal R_t(y):=\exp(-A_t(y))\exp(y).
$$
Along the exact bridge,
$$
    x_t^{-1}x_1
    =
    \exp(-A_t(y))\exp(y)
    =
    \mathcal R_t(y).
$$
A bridge-label predictor $h_\theta:G\times[0,1]\to U$ therefore defines the endpoint map
$$
    f_\theta(x,t)
    :=
    x\mathcal R_t(h_\theta(x,t))
    =
    x\exp(-A_t(h_\theta(x,t)))\exp(h_\theta(x,t)).
$$
If $x_t=x_0\exp(A_t(y))$ and $h_\theta(x_t,t)=y$, then
$$
    f_\theta(x_t,t)
    =
    x_0\exp(A_t(y))\exp(-A_t(y))\exp(y)
    =
    x_1.
$$
The bridge representation also gives the deterministic update between two times. For $0\le t<s\le1$,
$$
    x_s=x_t\exp(-A_t(y))\exp(A_s(y)).
$$
Now, $x_t=x_0\exp(A_t(y))$ gives $x_0=x_t\exp(-A_t(y))$, 
and substitution into $x_s=x_0\exp(A_s(y))$ gives the formula. Hence, if $\widehat x_1$ is a predicted endpoint and 
$\widehat y=\log(x_0^{-1}\widehat x_1)$, 
then $\widehat x_s=x_0\exp(A_s(\widehat y))$. 

Equivalently, when the current state lies on the predicted bridge, 
$\widehat x_t=x_0\exp(A_t(\widehat y))$, then
$$
    \widehat x_s
    =
    \widehat x_t\exp(-A_t(\widehat y))\exp(A_s(\widehat y)).
$$

\subsubsection{Continuous non-collinear consistency objective}\label{app:continuous-consistency}

Let $Y=\log(X_0^{-1}X_1)$. The conditional bridge field and its marginal field are
$$
    b_t(y)=J_\ell(A_t(y))[\partial_tA_t(y)],
    \qquad
    \bar b_t(x)=\mathbb E[b_t(Y)\mid X_t=x].
$$
The marginal dynamics are $\dot x_t=T_eL_{x_t}\bar b_t(x_t)$. Along this flow, set
$$
    \widehat y_t=h_\theta(x_t,t),
    \quad
    \mathcal R_t^\theta=\mathcal R_t(\widehat y_t)
    =
    \exp(-A_t(\widehat y_t))\exp(\widehat y_t),
    \quad
    \dot{\widehat y}_t
    =
    \partial_t h_\theta(x_t,t)
    +
    D_x^\ell h_\theta(x_t,t)[\bar b_t(x_t)].
$$
{\color{black}
The discrete non-collinear consistency loss is
$
    L_\Delta^{\mathrm{nc}}
    =
    \mathbb E\left[
        d_m\left(
            f_\theta(X_t,t),
            \operatorname{sg}(f_\theta(X_{t+\Delta},t+\Delta))
        \right)^2
    \right].
$
Proposition~\ref{prop:app-continuous-noncollinear} shows that $\Delta^{-2}L_\Delta^{\mathrm{nc}}\to \mathbb E\|\omega_t\|_m^2$ and identifies the left logarithmic derivative $\omega_t$. The sampled conditional bridge field gives the same first-order population update in the stop-gradient branch. This justifies the conditional continuous training expression used in the main text. The marginal and conditional squared objectives differ by the conditional variance of the bridge field.
}

\begin{proposition}[Continuous non-collinear consistency objective]
\label{prop:app-continuous-noncollinear}
Assume the preceding maps are $C^1$ and that the rescaled local metric expansion is uniformly integrable along the sampled paths. Define
$$
    L_\Delta^{\mathrm{nc}}
    =
    \mathbb E\left[
        d_m\left(
            f_\theta(x_t,t),
            \operatorname{sg}(f_\theta(x_{t+\Delta},t+\Delta))
        \right)^2
    \right].
$$
Then
$$
    \lim_{\Delta\to0}\Delta^{-2}L_\Delta^{\mathrm{nc}}
    =
    \mathbb E\|\omega_t\|_m^2,
$$
where
$$
\begin{aligned}
    \omega_t
    &=
    \Ad_{(\mathcal R_t^\theta)^{-1}}\bar b_t(x_t) \\
    &\quad+
    \Ad_{\exp(-\widehat y_t)}
    J_\ell(-A_t(\widehat y_t))
    \left[
        -\partial_tA_t(\widehat y_t)
        -
        D_yA_t(\widehat y_t)[\dot{\widehat y}_t]
    \right] \\
    &\quad+
    J_\ell(\widehat y_t)[\dot{\widehat y}_t].
\end{aligned}
$$
\end{proposition}

\begin{proof}
Set $z_t=f_\theta(x_t,t)=x_t\mathcal R_t^\theta$ and $\omega_t:=T_{z_t}L_{z_t^{-1}}\dot z_t$. The stop-gradient operator affects differentiation in $\theta$, not the value of the loss. Hence the asymptotics of $L_\Delta^{\mathrm{nc}}$ are obtained from the expansion of $d_m(z_t,z_{t+\Delta})^2$. For a product $z_t=x_t r_t$, the differential of multiplication gives
$
T_{z_t}L_{z_t^{-1}}\dot z_t
=
\Ad_{r_t^{-1}}T_{x_t}L_{x_t^{-1}}\dot x_t
+
T_{r_t}L_{r_t^{-1}}\dot r_t.
$
Taking $r_t=\mathcal R_t^\theta$ and using $T_{x_t}L_{x_t^{-1}}\dot x_t=\bar b_t(x_t)$ gives
$$
    \omega_t
    =
    \Ad_{(\mathcal R_t^\theta)^{-1}}\bar b_t(x_t)
    +
    T_{\mathcal R_t^\theta}L_{(\mathcal R_t^\theta)^{-1}}
    \dot{\mathcal R}_t^\theta .
$$
Write $B_t=-A_t(\widehat y_t)$ and $C_t=\widehat y_t$, so that $\mathcal R_t^\theta=\exp(B_t)\exp(C_t)$. The chain rule gives $\dot B_t=-\partial_tA_t(\widehat y_t)-D_yA_t(\widehat y_t)[\dot{\widehat y}_t]$ and $\dot C_t=\dot{\widehat y}_t$. Lemma~\ref{lem:app-product-exp-derivative} yields
$$
\begin{aligned}
    T_{\mathcal R_t^\theta}L_{(\mathcal R_t^\theta)^{-1}}
    \dot{\mathcal R}_t^\theta
    &=
    \Ad_{\exp(-\widehat y_t)}
    J_\ell(-A_t(\widehat y_t))
    \left[
        -\partial_tA_t(\widehat y_t)
        -
        D_yA_t(\widehat y_t)[\dot{\widehat y}_t]
    \right]  \\
    &\quad+
    J_\ell(\widehat y_t)[\dot{\widehat y}_t].
\end{aligned}
$$
Substitution gives the expression for $\omega_t$. Since $d_m$ is induced by a smooth left-invariant Riemannian metric, the diagonal expansion of the squared distance gives $d_m(z_t,z_{t+\Delta})^2=\Delta^2\|\dot z_t\|_{z_t,m}^2+o(\Delta^2)$. By left invariance, $\|\dot z_t\|_{z_t,m}=\|T_{z_t}L_{z_t^{-1}}\dot z_t\|_m=\|\omega_t\|_m$, hence $\Delta^{-2}d_m(z_t,z_{t+\Delta})^2\to\|\omega_t\|_m^2$ pointwise along the sampled paths. The assumed uniform integrability of the rescaled local metric expansion gives convergence in $L^1$ by Vitali's theorem, and therefore
$$
    \lim_{\Delta\to0}\Delta^{-2}L_\Delta^{\mathrm{nc}}
    =
    \lim_{\Delta\to0}
    \mathbb E\left[
        \Delta^{-2}d_m(z_t,z_{t+\Delta})^2
    \right]
    =
    \mathbb E\|\omega_t\|_m^2 .
$$
\end{proof}

\subsubsection{Conditional replacement in the detached branch}\label{app:conditional-replacement}

The marginal bridge field $\bar b_t(X_t)$ is the velocity appearing in the population marginal dynamics. In paired training, the endpoint $X_1$ is observed together with $X_t$, so the sampled bridge label $Y=\log(X_0^{-1}X_1)$ is available. The statement below shows that replacing $\bar b_t(X_t)$ by $b_t(Y)$ inside the detached branch preserves the first-order population training vector field. Define the left-trivialized label differential of the residual map by
$$
    \mathcal D_t(y)
    :=
    T_{\mathcal R_t(y)}L_{\mathcal R_t(y)^{-1}}D_y\mathcal R_t(y)
    :
    \mathfrak{g}\to\mathfrak{g}.
$$
The notation $\mathcal R_t^{-1}$ is used only on open sets where $\mathcal D_t(y)$ is invertible; in particular, $t=1$ is excluded because $\mathcal R_1(y)=e$ is constant.

\begin{proposition}[Conditional field in the detached branch]
\label{prop:app-conditional-replacement}
Fix $t<1$ and suppose $\mathcal D_t(y)$ is invertible on the labels under consideration. Let $L_\Delta^{\mathrm{marg}}$ be the unscaled stop-gradient consistency loss whose detached branch is advanced with velocity $\bar b_t(X_t)$, and let $L_\Delta^{\mathrm{cond}}$ be the corresponding loss with velocity $b_t(Y)$. Assume $f_\theta$ has uniform local $C^2$ bounds on the compact chart under consideration and that the $O(\Delta^2)$ remainders below are uniformly integrable. Then
$$
    \nabla_\theta^{\operatorname{sg}}L_\Delta^{\mathrm{cond}}
    =
    \nabla_\theta^{\operatorname{sg}}L_\Delta^{\mathrm{marg}}
    +
    O(\Delta^2),
    \qquad
    \Delta\downarrow0.
$$
\end{proposition}

\begin{proof}
Along an exact bridge, $x_t^{-1}x_1=\mathcal R_t(y)$. By the inverse function theorem, the rank assumption gives the local identity $y=\mathcal R_t^{-1}(x_t^{-1}x_1)$. Thus the sampled conditional field can be expressed from the observed pair as
$$
    b_t(y)
    =
    J_\ell\left(A_t\left(\mathcal R_t^{-1}(x_t^{-1}x_1)\right)\right)
    \left[
        \partial_tA_t\left(\mathcal R_t^{-1}(x_t^{-1}x_1)\right)
    \right].
$$
We work in a fixed local chart centered at $p_\theta:=f_\theta(X_t,t)$, and let $q_\theta^v(\Delta):=f_\theta(X_{t+\Delta}^v,t+\Delta)$ denote the detached target obtained by advancing the second branch from $X_t$ with velocity $v\in\mathfrak{g}$. The local $C^2$ bounds give $ q_\theta^v(\Delta)=p_\theta+\Delta\,\mathcal A_\theta(X_t,t;v)+O(\Delta^2), $ where $\mathcal A_\theta(X_t,t;v)$ is affine in $v$. Expanding the squared Riemannian distance near the diagonal, with the second argument detached, gives
$$
    \nabla_\theta^{\operatorname{sg}}
    d_m\!\left(p_\theta,\operatorname{sg}q_\theta^v(\Delta)\right)^2
    =
    -2\Delta\,
    (D_\theta p_\theta)^*
    G_{p_\theta}\mathcal A_\theta(X_t,t;v)
    +
    O(\Delta^2),
$$
where $G_{p_\theta}$ is the metric matrix in the chosen chart. Write $\mathcal A_\theta(X_t,t;v)=a_\theta(X_t,t)+\mathcal B_\theta(X_t,t)v$ and set $M_\theta(X_t,t):=(D_\theta p_\theta)^*G_{p_\theta}$. The first-order expansion gives
$$
\begin{aligned}
    \nabla_\theta^{\operatorname{sg}}L_\Delta^{\mathrm{cond}}
    &=
    -2\Delta\,
    \mathbb E\!\left[
        M_\theta(X_t,t)
        \bigl(a_\theta(X_t,t)+\mathcal B_\theta(X_t,t)b_t(Y)\bigr)
    \right]
    +
    O(\Delta^2), \\
    \nabla_\theta^{\operatorname{sg}}L_\Delta^{\mathrm{marg}}
    &=
    -2\Delta\,
    \mathbb E\!\left[
        M_\theta(X_t,t)
        \bigl(a_\theta(X_t,t)+\mathcal B_\theta(X_t,t)\bar b_t(X_t)\bigr)
    \right]
    +
    O(\Delta^2).
\end{aligned}
$$
Subtracting cancels the affine offset and gives
$$
\begin{aligned}
    &\nabla_\theta^{\operatorname{sg}}L_\Delta^{\mathrm{cond}}
    -
    \nabla_\theta^{\operatorname{sg}}L_\Delta^{\mathrm{marg}} \\
    &\qquad =
    -2\Delta\,
    \mathbb E\!\left[
        M_\theta(X_t,t)\mathcal B_\theta(X_t,t)
        \bigl(b_t(Y)-\bar b_t(X_t)\bigr)
    \right]
    +
    O(\Delta^2).
\end{aligned}
$$
Since $M_\theta(X_t,t)$ and $\mathcal B_\theta(X_t,t)$ are $\sigma(X_t)$-measurable and $\bar b_t(X_t)=\mathbb E[b_t(Y)\mid X_t]$, the leading expectation vanishes:
$$
\begin{aligned}
    &\mathbb E\!\left[
        M_\theta\mathcal B_\theta
        \bigl(b_t(Y)-\bar b_t(X_t)\bigr)
    \right] \\
    &\qquad =
    \mathbb E\!\left[
        M_\theta\mathcal B_\theta\,
        \mathbb E\!\left[
            b_t(Y)-\bar b_t(X_t)\mid X_t
        \right]
    \right]
    =
    0 .
\end{aligned}
$$
Therefore
$$
    \nabla_\theta^{\operatorname{sg}}L_\Delta^{\mathrm{cond}}
    =
    \nabla_\theta^{\operatorname{sg}}L_\Delta^{\mathrm{marg}}
    +
    O(\Delta^2).
$$
\end{proof}
\noindent This is a statement about the first-order stop-gradient update. In general,
$
    \mathbb E\|\omega_\theta(X_t,\bar b_t(X_t))\|_m^2
    \neq
    \mathbb E\|\omega_\theta(X_t,b_t(Y))\|_m^2,
$
because the latter contains the conditional variance of the bridge field. Thus the sampled conditional field gives the same first-order population update in the detached branch, while the continuous squared objectives remain distinct.

\subsection{Momentum endpoint correction and stability}
\label{app:momentum-correction}

{\color{black}
For momentum models, an affine interpolation
$
\xi_t^*=a(t)\xi_0+b(t)\xi_1
$
need not integrate to a group path ending at $x_1$. We correct the simulated
reference path by its endpoint defect and then give an intrinsic path-space
formulation of the same endpoint constraint.
}
In the momentum setting the group path is obtained by integrating a
time-dependent left-trivialized velocity, so interpolating endpoint momenta does
not by itself enforce the terminal group element. We first correct the simulated reference path at the group level, then impose
the same endpoint condition directly on the momentum path. Throughout this subsection $G$ is a finite-dimensional Lie group with Lie
algebra $\mathfrak{g}$. The metric is left-invariant,
$\norm{\cdot}_m$ denotes the induced norm on $\mathfrak{g}$, and $d_m$ denotes
the associated local Riemannian distance on $G$.

\begin{lemma}[Corrected momentum bridge]
\label{lem:corrected-momentum}
Let endpoint data $(x_0,\xi_0),(x_1,\xi_1)\in G\times\mathfrak{g}$ be given.
Let $a,b\in C^1([0,1])$ satisfy $a(0)=1$, $a(1)=0$, $b(0)=0$, and
$b(1)=1$, and set $\xi_t^*=a(t)\xi_0+b(t)\xi_1$. Let $x_t^*$ solve
$
\dot x_t^*=T_eL_{x_t^*}\xi_t^*
$
with $x_0^*=x_0$. Assume that $E=x_1(x_1^*)^{-1}$ lies in a logarithm chart,
and put $u=\log(E)$. If $\eta\in C^2([0,1])$ satisfies
$\eta(0)=0$, $\eta(1)=1$, and $\dot\eta(0)=\dot\eta(1)=0$, then the path
$q_t=\exp(\eta(t)u)x_t^*$ satisfies $q_0=x_0$ and $q_1=x_1$. Its
left-trivialized velocity is
$$
    \xi_t
    =
    \xi_t^*
    +
    \dot\eta(t)\Ad_{(x_t^*)^{-1}}u,
$$
and its derivative is
$$
    \dot\xi_t
    =
    \dot\xi_t^*
    +
    \ddot\eta(t)\Ad_{(x_t^*)^{-1}}u
    -
    \dot\eta(t)
    [\xi_t^*,\Ad_{(x_t^*)^{-1}}u].
$$
Moreover, $\xi_{t=0}=\xi_0$ and $\xi_{t=1}=\xi_1$.
\end{lemma}

\begin{proof}
The group endpoints follow from the definitions: $q_0=\exp(0)x_0^*=x_0$ and
$q_1=\exp(u)x_1^*=Ex_1^*=x_1$. Differentiating $q_t=z_tx_t^*$, with
$z_t=\exp(\eta(t)u)$, and left-trivializing gives
$$
    T_{q_t}L_{q_t^{-1}}\dot q_t
    =
    \xi_t^*
    +
    \Ad_{(x_t^*)^{-1}}
    \left(T_{z_t}L_{z_t^{-1}}\dot z_t\right).
$$
Since $z_t$ remains in the one-parameter subgroup generated by $u$, one has
$T_{z_t}L_{z_t^{-1}}\dot z_t=\dot\eta(t)u$, which proves the velocity formula.
Writing $c_t=\Ad_{(x_t^*)^{-1}}u$, differentiation of the adjoint action along $\dot x_t^*=T_eL_{x_t^*}\xi_t^*$ gives $\dot c_t=-[\xi_t^*,c_t]$. Differentiating $\xi_t=\xi_t^*+\dot\eta(t)c_t$ gives the expression for $\dot\xi_t$. The endpoint momentum identities follow from $\dot\eta(0)=\dot\eta(1)=0$ and the boundary conditions on $a,b$.
\end{proof}

\begin{remark}[Pathwise nature of the correction]
The correction depends on the endpoint defect
$u=\log(x_1(x_1^*)^{-1})$, and hence on the endpoint data and on the
reference path used to compute $x_1^*$. The lemma constructs endpoint-exact supervised bridges. The resulting velocity
depends on the endpoint data through $u$, rather than only on the current state $(x_t,\xi_t)$.
\end{remark}

Zero-endpoint perturbations of the reference interpolation preserve the endpoint momenta. If $w_1,\ldots,w_r\in\mathfrak{g}$ are fixed, or fixed after conditioning on the endpoint data, and if $\psi_j\in C^1([0,1])$ satisfy $\psi_j(0)=\psi_j(1)=0$, then
$$
    \xi_t^*
    =
    a(t)\xi_0+b(t)\xi_1+
    \sum_{j=1}^r\psi_j(t)w_j
$$
still has $\xi_0^*=\xi_0$ and $\xi_1^*=\xi_1$. Applying
Lemma~\ref{lem:corrected-momentum} to this reference path gives the same group
endpoint correction and preserves the endpoint momenta. Natural finite-dimensional directions include commutators
$
[\xi_0,\xi_1]
$,
$
[\xi_0,[\xi_0,\xi_1]]
$,
$
[\xi_1,[\xi_0,\xi_1]]
$,
and directions involving the endpoint label $y=\log(x_0^{-1}x_1)$, such as
$
[y,\xi_0]
$
and
$
[y,\xi_1].
$
Such perturbations preserve endpoint momenta and modify only the interior of
the momentum path.

\begin{proposition}[Stability under small endpoint defect]
\label{prop:small-defect}
Assume $x_t^*$ remains in a compact set $K\subset G$ and
$E=x_1(x_1^*)^{-1}$ lies in a logarithm chart. Put
$u=\log(E)$ and $c_t=\Ad_{(x_t^*)^{-1}}u$. If
$\sup_t\norm{\xi_t^*}_m\le M$, then there is a constant $C_K$, depending only
on $K$, $M$, the metric, the bracket, and $\eta$, such that
$$
    \norm{\xi-\xi^*}_{C^0([0,1])}
    +
    \norm{\dot\xi-\dot\xi^*}_{C^0([0,1])}
    \le
    C_K\norm{u}_m.
$$
If, in addition, $(x_1,x_1^*)$ remains in a compact set on which
$(g,h)\mapsto \log(gh^{-1})$ is defined, then, after possibly shrinking the
chart,
$$
    \norm{\xi-\xi^*}_{C^0}
    +
    \norm{\dot\xi-\dot\xi^*}_{C^0}
    \le
    C_K d_m(x_1,x_1^*).
$$
\end{proposition}

\begin{proof}
Lemma~\ref{lem:corrected-momentum} gives
$\xi_t-\xi_t^*=\dot\eta(t)c_t$. Since $x_t^*\in K$ and the adjoint action is
continuous, there exists $A_K>0$ such that
$
\norm{\Ad_{(x_t^*)^{-1}}v}_m\le A_K\norm{v}_m
$
for all $t$ and $v\in\mathfrak{g}$. Hence
$
\norm{\xi_t-\xi_t^*}_m
\le \norm{\dot\eta}_{L^\infty}A_K\norm{u}_m
$.
For the derivative,
$
\dot\xi_t-\dot\xi_t^*=\ddot\eta(t)c_t-\dot\eta(t)[\xi_t^*,c_t]
$.
Finite dimensionality gives a bracket constant $C_{\mathrm{br}}$ with
$
\norm{[\alpha,\beta]}_m
\le C_{\mathrm{br}}\norm{\alpha}_m\norm{\beta}_m
$.
Together with $\sup_t\norm{\xi_t^*}_m\le M$, this proves the first estimate.
The second follows from the local Lipschitz continuity of
$(g,h)\mapsto\log(gh^{-1})$ on the stated compact chart. The compact-chart accounts for the fact that a left-invariant metric
need not be right-invariant.
\end{proof}

\begin{proposition}[Local Lipschitz dependence on endpoint data]
\label{prop:momentum-lipschitz}
Let
$
p=(x_0,\xi_0,x_1,\xi_1)
$
and
$
\widetilde p=(\widetilde x_0,\widetilde\xi_0,\widetilde x_1,\widetilde\xi_1)
$
be two endpoint data sets. Construct the corrected momentum bridges
$(q_t,\xi_t)$ and $(\widetilde q_t,\widetilde\xi_t)$ by
Lemma~\ref{lem:corrected-momentum}. Assume the corresponding reference paths
remain in a common compact set, the endpoint defects remain in a common
logarithm chart, and the endpoint momenta remain bounded. Then there is a
constant $C$, depending on the common compact chart, the metric, the bracket,
and the schedules $a,b,\eta$, such that
$$
\begin{aligned}
    &\sup_{t\in[0,1]}d_m(q_t,\widetilde q_t)
    +\norm{\xi-\widetilde\xi}_{C^0}
    +\norm{\dot\xi-\dot{\widetilde\xi}}_{C^0} \\
    &\qquad\le
    C\Bigl(
        d_m(x_0,\widetilde x_0)
        +d_m(x_1,\widetilde x_1)
        +\norm{\xi_0-\widetilde\xi_0}_m
        +\norm{\xi_1-\widetilde\xi_1}_m
    \Bigr).
\end{aligned}
$$
\end{proposition}

\begin{proof}
The reference equation for $x_t^*$ is a smooth finite-dimensional ODE with
parameters $(x_0,\xi_0,\xi_1)$. On compact sets, its solution depends locally
Lipschitzly on these parameters, uniformly for $t\in[0,1]$. The maps of
multiplication, inversion, and logarithm are smooth on the common compact
chart, hence
$
u=\log(x_1(x_1^*)^{-1})
$
is locally Lipschitz in the endpoint data. Since
$
q_t=\exp(\eta(t)u)x_t^*
$
and
$
\xi_t=\xi_t^*+\dot\eta(t)\Ad_{(x_t^*)^{-1}}u
$,
the stated estimates for $q_t$ and $\xi_t$ follow from smoothness of
$\exp$, multiplication, and $(x,u)\mapsto\Ad_{x^{-1}}u$ on
compact sets. The formula for $\dot\xi_t$ in
Lemma~\ref{lem:corrected-momentum} is built from the same smooth operations
and the continuous Lie bracket, so the same local Lipschitz bound applies to
$\dot\xi-\dot{\widetilde\xi}$.
\end{proof}

\subsection{Intrinsic endpoint constraints in momentum path space}
\label{app:intrinsic-momentum-constraints}

{\color{black}
The group-level correction depends on the simulated reference endpoint
$x_1^*$ through the defect $x_1(x_1^*)^{-1}$. An
intrinsic alternative is to impose the endpoint condition directly on the
momentum path $\xi$ through the endpoint map
$
\Phi_{x_0}(\xi)=\log(x_0^{-1}X_1^\xi)
$.
The appendix proves that the differential of this map is surjective after
restricting to perturbations preserving endpoint momenta. This gives controlled endpoint-preserving corrections
$h\in H^1([0,1],\mathfrak{g})$ satisfying $h(0)=h(1)=0$.
} 

The preceding correction fixes the terminal group element after a reference momentum
path has been simulated. The intrinsic formulation treats endpoint matching as a constraint on the
momentum path. The unknown is a zero-endpoint perturbation $h_t$ of the left-trivialized
velocity. Fix $x_0\in G$. For $\xi\in H^1([0,1],\mathfrak{g})$, let $X_t^\xi$ solve
$
\dot X_t^\xi=T_eL_{X_t^\xi}\xi_t
$
with $X_0^\xi=x_0$. Define
$$
    \mathcal E_{x_0}(\xi)=X_1^\xi,
    \qquad
    \Phi_{x_0}(\xi)
    =
    \log\bigl(x_0^{-1}\mathcal E_{x_0}(\xi)\bigr),
$$
where the logarithm is taken on the chosen chart. For a target endpoint
$x_1$, put $y=\log(x_0^{-1}x_1)$. The endpoint constraint is $\Phi_{x_0}(\xi)=y$. The continuous embedding $H^1([0,1],\mathfrak{g})\hookrightarrow C^0([0,1],\mathfrak{g})$ makes the endpoint constraints well-defined.
To keep endpoint momenta fixed, work in the affine Hilbert space
$$
    \mathcal A_{\xi_0,\xi_1}
    =
    \{\xi\in H^1([0,1],\mathfrak{g}):\xi(0)=\xi_0,\ \xi(1)=\xi_1\},
$$
whose tangent space is
$$
    \mathcal H_0
    =
    \{h\in H^1([0,1],\mathfrak{g}):h(0)=0,\ h(1)=0\}.
$$

\begin{assumption}[Endpoint chart and smooth dependence]
\label{ass:endpoint-chart}
There is an $H^1$-neighbourhood $\mathcal O$ of the reference path $\xi$ such
that, for every $\zeta\in\mathcal O$, the solution $X_t^\zeta$ exists on
$[0,1]$, remains in a fixed compact subset of $G$, and satisfies
$
x_0^{-1}X_1^\zeta\in\exp(U)
$.
Moreover, the endpoint map $\zeta\mapsto X_1^\zeta$ is $C^1$ from
$\mathcal O\subset H^1([0,1],\mathfrak{g})$ into $G$.
\end{assumption}

\begin{lemma}[Endpoint differential]
\label{lem:endpoint-differential}
Let $\xi\in\mathcal A_{\xi_0,\xi_1}$, and suppose
Assumption~\ref{ass:endpoint-chart} holds at $\xi$. For
$h\in\mathcal H_0$, let $V_t^h\in\mathfrak{g}$ solve
$$
    \dot V_t^h
    =
    h_t-\operatorname{ad}_{\xi_t}V_t^h,
    \qquad
    V_0^h=0.
$$
Then
$$
    D\Phi_{x_0}(\xi)[h]
    =
    J_\ell(\Phi_{x_0}(\xi))^{-1}V_1^h.
$$
Moreover, the restricted derivative
$
L:=D\Phi_{x_0}(\xi)|_{\mathcal H_0}:\mathcal H_0\to\mathfrak{g}
$
is surjective. Hence, with $\mathcal V=(\ker L)^\perp$ in $\mathcal H_0$, the
restriction $L|_{\mathcal V}:\mathcal V\to\mathfrak{g}$ is a bounded linear
isomorphism.
\end{lemma}

\begin{proof}
For the variation $\xi+\varepsilon h$, write the first variation of
$X_t^\xi$ as $\delta X_t=T_eL_{X_t^\xi}V_t^h$. Linearizing
$\dot X_t^\xi=T_eL_{X_t^\xi}\xi_t$ gives
$
\dot V_t^h=h_t-\operatorname{ad}_{\xi_t}V_t^h
$
with $V_0^h=0$. Since
$
\delta(x_0^{-1}X_1^\xi)=T_eL_{x_0^{-1}X_1^\xi}V_1^h
$
and
$
x_0^{-1}X_1^\xi=\exp(\Phi_{x_0}(\xi))
$,
the differential of the logarithm in left-trivialized coordinates is
$J_\ell(\Phi_{x_0}(\xi))^{-1}$.
To prove surjectivity, fix $r\in\mathfrak{g}$ and set
$v_1=J_\ell(\Phi_{x_0}(\xi))r$. Choose a smooth curve
$V:[0,1]\to\mathfrak{g}$ with $V(0)=0$, $V(1)=v_1$, $\dot V(0)=0$, and
$\dot V(1)=-\operatorname{ad}_{\xi_1}v_1$. Defining
$h_t=\dot V_t+\operatorname{ad}_{\xi_t}V_t$ gives $h(0)=h(1)=0$, so
$h\in\mathcal H_0$, and the solution of the variational equation is precisely
$V$. Thus $Lh=J_\ell(\Phi_{x_0}(\xi))^{-1}V_1=r$. Since $L$ is onto and
$\mathfrak{g}$ is finite-dimensional, $\ker L$ has a closed orthogonal
complement in $\mathcal H_0$, and the restriction of $L$ to this complement is
a bounded linear isomorphism.
\end{proof}

\begin{theorem}[Local intrinsic momentum correction]
\label{thm:intrinsic-correction}
Let $\xi^*\in\mathcal A_{\xi_0,\xi_1}$, and suppose
Assumption~\ref{ass:endpoint-chart} holds at $\xi^*$. Set
$e=y-\Phi_{x_0}(\xi^*)$. Let
$L=D\Phi_{x_0}(\xi^*)|_{\mathcal H_0}$ and
$\mathcal V=(\ker L)^\perp$. For $\norm{e}_m$ sufficiently small, there is a
unique $h\in\mathcal V$, near zero, such that
$$
    \Phi_{x_0}(\xi^*+h)=y.
$$
The corrected path $\xi=\xi^*+h$ preserves endpoint momenta,
$\xi(0)=\xi_0$ and $\xi(1)=\xi_1$, and satisfies
$$
    \norm{h}_{H^1}
    \le
    C\norm{e}_m
$$
for a local constant $C$.
\end{theorem}

\begin{proof}
Define $F:\mathcal V\to\mathfrak{g}$ by
$F(h)=\Phi_{x_0}(\xi^*+h)-y$. Then $F(0)=-e$, and
$DF(0)=D\Phi_{x_0}(\xi^*)|_{\mathcal V}$ is an isomorphism by
Lemma~\ref{lem:endpoint-differential}. The Banach-space inverse function theorem gives, for $\|e\|_m$ sufficiently
small, a unique $h\in\mathcal V$ near zero satisfying $F(h)=0$. Since $\mathcal V\subset\mathcal H_0$, one has
$h(0)=h(1)=0$, so adding $h$ does not alter endpoint momenta. After possibly shrinking the neighbourhood, the local inverse is Lipschitz,
which gives $\norm{h}_{H^1}\le C\norm{e}_m$.
\end{proof}

\begin{proposition}[Minimum-norm linearized correction]
\label{prop:min-norm-linearized}
Let $\xi^*\in\mathcal A_{\xi_0,\xi_1}$, and suppose
Assumption~\ref{ass:endpoint-chart} holds at $\xi^*$. Let
$
L=D\Phi_{x_0}(\xi^*)|_{\mathcal H_0}:\mathcal H_0\to\mathfrak{g}
$
and
$
e=y-\Phi_{x_0}(\xi^*)
$.
Among all $h\in\mathcal H_0$ solving $Lh=e$, there is a unique minimizer of
the $H^1$-norm. It is
$$
    h_{\mathrm{lin}}
    =
    L^*(LL^*)^{-1}e,
$$
where the adjoint is taken with respect to the $H^1$ inner product on
$\mathcal H_0$ and the metric inner product on $\mathfrak{g}$. In particular,
$\norm{h_{\mathrm{lin}}}_{H^1}\le C\norm{e}_m$.
\end{proposition}

\begin{proof}
By Lemma~\ref{lem:endpoint-differential}, $L$ is onto. Hence the affine set
$\{h\in\mathcal H_0:Lh=e\}$ is nonempty and closed. The squared $H^1$-norm is
strictly convex and coercive on this affine set, so it has a unique minimizer.
The Lagrange multiplier equations give $\lambda\in\mathfrak{g}$ such that
$h_{\mathrm{lin}}=L^*\lambda$ and $Lh_{\mathrm{lin}}=e$. Hence
$LL^*\lambda=e$. Since $L$ is onto, $LL^*:\mathfrak{g}\to\mathfrak{g}$ is
invertible, and therefore
$h_{\mathrm{lin}}=L^*(LL^*)^{-1}e$. The norm estimate follows from boundedness
of the finite-rank operator $L^*(LL^*)^{-1}$.
\end{proof}

\begin{remark}[Choice of correction gauge]
The endpoint map has infinite-dimensional domain and finite-dimensional range,
so the correction is non-unique until a gauge is fixed. The
preceding results fix this freedom either by restricting to
$\mathcal V=(\ker L)^\perp$ or by selecting the minimum-$H^1$-norm solution of
the linearized constraint.
\end{remark}

\subsection{Momentum consistency objective}
\label{app:momentum-consistency}

{\color{black}
The corrected momentum bridges supply trajectories $(x_t,\xi_t)$ and
accelerations $v_t=\dot\xi_t$ for the momentum consistency model
$
f_\theta=(f_\theta^x,f_\theta^\xi):G\times\mathfrak{g}\times[0,1]\to
G\times\mathfrak{g}.
$
For the product metric on $G\times\mathfrak{g}$, the continuous limit of the
discrete momentum consistency loss is
$
\mathbb E[\norm{\omega_t}_m^2+\norm{\dot\delta_t}_m^2]
$,
where $\omega_t$ is the left-trivialized derivative of the group component and
$\delta_t$ is the momentum component.
}
We now evaluate the consistency objective along the endpoint-corrected momentum
paths. The preceding sections produce admissible bridge dynamics
$\dot x_t=T_eL_{x_t}\xi_t$ and $\dot\xi_t=v_t$ with prescribed endpoint data.
The continuous objective is the squared norm of the derivative of
$f_\theta(x_t,\xi_t,t)$, with the group component expressed in left-trivialized
coordinates.
Let
$$
    f_\theta=(f_\theta^x,f_\theta^\xi):G\times\mathfrak{g}\times[0,1]\to
    G\times\mathfrak{g},
$$
where $f_\theta^x$ is group-valued and $f_\theta^\xi$ is algebra-valued, and write
$
y_t=f_\theta^x(x_t,\xi_t,t)
$,
$
\delta_t=f_\theta^\xi(x_t,\xi_t,t)
$,
and
$
\omega_t=T_{y_t}L_{y_t^{-1}}\dot y_t
$.
For the product metric on $G\times\mathfrak{g}$, assume the bridge
$t\mapsto(x_t,\xi_t)$ and the map
$t\mapsto f_\theta(x_t,\xi_t,t)$ are $C^1$, and that the rescaled local metric
expansion is uniformly integrable. Then the discrete momentum consistency loss
satisfies
$$
    \lim_{\Delta\to0}\Delta^{-2}L_\Delta^{\mathrm{mom}}
    =
    \mathbb E\left[
        \norm{\omega_t}_m^2+\norm{\dot\delta_t}_m^2
    \right].
$$
The group component follows from the diagonal expansion of the left-invariant
metric, and the momentum component is Euclidean in $\mathfrak{g}$. We use the parameterization
$
f_\theta^x(x_t,\xi_t,t)=x_t\exp(u_t)
$
with
$
u_t=r(t)h_\theta^x(x_t,\xi_t,t)
$,
and
$$
    f_\theta^\xi(x_t,\xi_t,t)
    =
    \xi_t+r(t)h_\theta^\xi(x_t,\xi_t,t),
    \qquad
    r(1)=0.
$$
If the bridge dynamics are
$
\dot x_t=T_eL_{x_t}\xi_t
$
and
$
\dot\xi_t=v_t
$,
then the chain rule gives
$$
\begin{aligned}
    \dot u_t
    &=
    \dot r(t)h_\theta^x(x_t,\xi_t,t) \\
    &\quad+
    r(t)\Bigl(
        \partial_t h_\theta^x
        +D_x^\ell h_\theta^x[\xi_t]
        +D_\xi h_\theta^x[v_t]
    \Bigr)(x_t,\xi_t,t),\\
    \dot\delta_t
    &=
    v_t+
    \dot r(t)h_\theta^\xi(x_t,\xi_t,t) \\
    &\quad+
    r(t)\Bigl(
        \partial_t h_\theta^\xi
        +D_x^\ell h_\theta^\xi[\xi_t]
        +D_\xi h_\theta^\xi[v_t]
    \Bigr)(x_t,\xi_t,t).
\end{aligned}
$$
By Lemma~\ref{lem:app-product-exp-derivative}, applied to
$f_\theta^x(x_t,\xi_t,t)=x_t\exp(u_t)$, the left-trivialized derivative of the group component is
$$
    \omega_t
    =
    \Ad_{\exp(-u_t)}\xi_t+
    J_\ell(u_t)[\dot u_t].
$$
The resulting continuous momentum consistency objective is
$$
    L_{\mathrm{cont}}^{\mathrm{mom}}
    =
    \mathbb E\left[
        \norm{\Ad_{\exp(-u_t)}\xi_t+
        J_\ell(u_t)[\dot u_t]}_m^2
        +
        \norm{\dot\delta_t}_m^2
    \right].
$$
For the corrected bridge of Lemma~\ref{lem:corrected-momentum}, the velocity is
$$
    v_t=\dot\xi_t
    =
    \dot\xi_t^*
    +
    \ddot\eta(t)\Ad_{(x_t^*)^{-1}}u
    -
    \dot\eta(t)[\xi_t^*,\Ad_{(x_t^*)^{-1}}u].
$$
Hence both the corrected affine bridge and its zero-endpoint perturbations
provide admissible trajectories for the continuous momentum consistency
objective. We describe the momentum consistency model in more detail in Appendix~\ref{app:motcm}.

\subsection{Construction of Non-collinear Paths}\label{app:non_collinear}
In this section we discuss the preconditioned non-collinear path used in \cref{sec: experiments}. We also introduce another potential non-collinear path that is guided by protein torsion energy.

\subsubsection{Preconditioned Bridge Paths}
In this section we discuss the preconditioned bridge paths in more detail. First we prove the following proposition.

\begin{proposition}\label{prop: preconditioned_paths_appendix}
Suppose $Y$ lies in a compact subset of the logarithm chart, and assume that for sufficiently small $\rho$, the corresponding $A_t^\rho(Y)$ and $R_t^\rho(Y)$ remain in compact sets on which the relevant Jacobians are well-defined. If $H=H^{\dagger_m}\succeq0$ and $\operatorname{tr}_m(H)>0$, then, on a sufficiently small chart, $\left.\frac{d}{d\rho}\mathcal H_\epsilon(\rho)\right|_{\rho=0}<0$. Consequently, for all sufficiently small $\rho>0$, $\mathcal H_\epsilon(\rho)<\mathcal H_\epsilon(0)$.
\end{proposition}

\begin{proof}
At $\rho=0$, $P_t^\rho=I$ and $A_t^\rho(y)=s(t)y$, which is the collinear bridge. For general $\rho$, define $R_t^\rho(y)=\exp(-A_t^\rho(y))\exp(y)$ and $D_t^\rho(y)=T_{R_t^\rho(y)}L_{R_t^\rho(y)^{-1}}D_yR_t^\rho(y)$. Since $A_t^\rho(y)=y-(1-s(t))P_t^\rho y$ with $P_t^\rho=I+\rho a(t)H$, we have $y-A_t^\rho(y)=(1-s(t))(I+\rho a(t)H)y$. In a sufficiently small logarithm chart, the product expansion gives $R_t^\rho(y)=\exp((1-s(t))(I+\rho a(t)H)y+O(\|y\|_m^2))$. Hence
\[
D_t^\rho(y)=(1-s(t))(I+\rho a(t)H)+O(\|y\|_m).
\]
We first compute the leading-order contribution:
\[
(D_t^\rho(y))^{-1}=\frac{1}{1-s(t)}(I+\rho a(t)H)^{-1}.
\]
Since $H=H^{\dagger_m}$, differentiating the squared Frobenius norm induced by $\langle\cdot,\cdot\rangle_m$ gives
\[
\left.\frac{d}{d\rho}\|(D_t^\rho(y))^{-1}\|_{F,m}^2\right|_{\rho=0}=-\frac{2a(t)}{(1-s(t))^2}\operatorname{tr}_m(H).
\]
Therefore,
\[
\left.\frac{d}{d\rho}\mathcal H_\epsilon(\rho)\right|_{\rho=0}=-2\operatorname{tr}_m(H)\int_0^{1-\epsilon}\frac{a(t)}{(1-s(t))^2}dt+\mathrm{Err}.
\]
The leading term is strictly negative because $a(t)>0$ on $(0,1)$, $1-s(t)>0$ on $[0,1-\epsilon]$, and $\operatorname{tr}_m(H)>0$. It remains to control the error term. By the compact-chart assumption, the product map $(u,v)\mapsto\exp(-u)\exp(v)$ and its left-trivialized differential are smooth and uniformly bounded on the chart containing $A_t^\rho(y)$ and $y$. After possibly shrinking the chart, the $O(\|y\|_m)$ contribution and its $\rho$-derivative are uniformly smaller than the absolute value of the negative leading term. Thus $\left.\frac{d}{d\rho}\mathcal H_\epsilon(\rho)\right|_{\rho=0}<0$ for the exact differential $D_t^\rho(y)$. By continuity of $\mathcal H_\epsilon(\rho)$ in $\rho$, the strict inequality implies $\mathcal H_\epsilon(\rho)<\mathcal H_\epsilon(0)$ for all sufficiently small $\rho>0$.
\end{proof}

\textbf{Bridge Construction.} Next we discuss how we construct the path in practice. Given training pairs $(x_0^i,x_1^i)$, define the empirical bridge labels $y_i=\log((x_0^i)^{-1}x_1^i)$. Let $\Sigma=\frac{1}{n}\sum_{i=1}^n y_iy_i^\top$ be the empirical covariance matrix in metric coordinates, and let $\Sigma_\delta=\Sigma+\delta I$ for a small $\delta>0$. We first consider the Euclidean surrogate problem
\[
\min_{C=C^\top\succ0}\operatorname{tr}(C^{-2})+\beta\operatorname{tr}(C\Sigma_\delta C).
\]
The first term is the leading-order residual conditioning cost, while the second term penalizes expanding the path energy under the label distribution. If $\Sigma_\delta=U\operatorname{diag}(\sigma_1,\ldots,\sigma_d)U^\top$, the minimizer is $C_\beta=\beta^{-1/4}\Sigma_\delta^{-1/4}$. Thus directions of small label variance are expanded more, since they are harder to recover from the remaining endpoint displacement. For stability, we use this matrix only to define a positive preconditioning direction. Let $C_0=\Sigma_\delta^{-1/4}$, and write $C_0=U\operatorname{diag}(c_1,\ldots,c_d)U^\top$. We set $H=C_0-\lambda_{\min}(C_0)I$, so $H\succeq0$. If $C_0$ is not a scalar multiple of the identity, then $H\neq0$ and $\operatorname{tr}_m(H)>0$. In experiments, the strength of the preconditioner is controlled by the scalar hyperparameter $\rho$, and we define $\widetilde C=I+\rho H$. Then we have $C_t=(1-a(t))I+a(t)\widetilde C=I+\rho a(t)H$. The P-TFM bridge used in practice is then
\[
A_t^{\mathrm P}(y)=y-(1-s(t))C_ty.
\]
Equivalently, $A_t^{\mathrm P}(y)=s(t)y-\rho(1-s(t))a(t)Hy$. It satisfies $A_0^{\mathrm P}(y)=0$ and $A_1^{\mathrm P}(y)=y$, so $x_t=x_0\exp(A_t^{\mathrm P}(y))$ is endpoint-constrained. Its conditional bridge field is $b_t^{\mathrm P}(y)=J_\ell(A_t^{\mathrm P}(y))[\partial_tA_t^{\mathrm P}(y)]$, with $\partial_tA_t^{\mathrm P}(y)=\dot s(t)C_ty-(1-s(t))\rho\dot a(t)Hy$.

Proposition~\ref{prop: preconditioned_paths_appendix} gives the local improvement of the residual map for small positive $\rho$. In practice, we choose $\rho$ as a hyperparameter or by grid search so that $A_t^{\mathrm P}(y_i)$ remains inside the chosen logarithm chart.

\subsubsection{Torsion-guided endpoint-exact bridges on \texorpdfstring{$SE(3)^N$}{}}
\label{app:torsion-guided-bridges}

{\color{black}
For protein backbones, internal coordinates provide local geometric information
while the state remains a product of residue frames. We define a protein-specific non-collinear bridge by deforming the endpoint
interpolation in the direction of the left-trivialized gradient of an
internal-coordinate energy. If $Y=\mathrm{Log}(X_0^{-1}X_1)$ and
$X_t^0=X_0\mathrm{Exp}(s(t)Y)$, define
$
\Gamma_t=\Gamma(X_t^0)
$
and
$
X_t^\varepsilon
=
X_0\mathrm{Exp}(s(t)Y)
\mathrm{Exp}(-\varepsilon q(t)\Gamma_t),
$
where $q(0)=q(1)=0$. For every $\varepsilon$ for which the expression is defined, the endpoint
constraint is exact; at each interior time, the first variation is the negative
Riemannian gradient direction of the chosen internal-coordinate energy.
} 

We now give the corresponding $SE(3)^N$ construction. Given
$Y=\mathrm{Log}(X_0^{-1}X_1)$, the reference curve
$X_t^0=X_0\mathrm{Exp}(s(t)Y)$ is deformed in the left-trivialized gradient
direction of $\mathcal E_{\mathrm{int}}$, with an endpoint-vanishing schedule.
Internal-coordinate information enters through the bridge deformation; the
state space and endpoint constraint remain group-valued. Let
$
    G_N:=SE(3)^N,
    \qquad
    \mathfrak{g}_N:=\mathfrak{se}(3)^N .
$
All exponentials, logarithms, adjoint actions, and left Jacobians are taken
componentwise on $G_N$. We write
$
\mathrm{Exp}:\mathfrak{g}_N\to G_N
$
for the product exponential and
$
\mathrm{Log}:G_N\supset\mathcal V\to\mathfrak{g}_N
$
for a fixed local logarithm chart. Let $m$ be the chosen left-invariant product
metric on $G_N$, with induced inner product
$\langle\cdot,\cdot\rangle_m$ on $\mathfrak{g}_N$.

\paragraph{Internal-coordinate energy.}
Let $\Pi:G_N\to\mathcal C$ be the smooth reconstruction map from residue
frames to the atomistic configuration space on the configurations used
below. The internal coordinates are smooth functions of
$\Pi(X)$; to lighten notation we write
$
\tau(X):=\tau_{\mathrm{atom}}(\Pi(X))
$,
$
\ell(X):=\ell_{\mathrm{atom}}(\Pi(X))
$,
and
$
\alpha(X):=\alpha_{\mathrm{atom}}(\Pi(X)).
$

\begin{assumption}[Nondegenerate internal-coordinate chart]
\label{ass:internal-chart}
There is an open set $\mathcal U\subset G_N$ of nondegenerate configurations
on which all bond vectors used below are nonzero, all relevant bond angles
avoid their singular values, and the selected torsion angles admit smooth
local representatives. All paths here are assumed to remain in $\mathcal U$.
\end{assumption}

On $\mathcal U$, let $\tau:\mathcal U\to\mathbb T^M$ denote a collection of
backbone and/or side-chain torsion angles. Let
$\ell:\mathcal U\to\mathbb R^B$ and
$\alpha:\mathcal U\to\mathbb R^A$ denote bond-length and bond-angle
coordinates included in the energy. For smooth periodic potentials $V_j\in C^\infty(\mathbb T)$,
reference values $\ell^\star,\alpha^\star$, and weights
$\lambda_\ell,\lambda_\alpha\ge0$,
$$
    \mathcal E_{\mathrm{int}}(X)
    =
    \frac{\lambda_\ell}{2}\|\ell(X)-\ell^\star\|^2
    +
    \frac{\lambda_\alpha}{2}\|\alpha(X)-\alpha^\star\|^2
    +
    \sum_{j=1}^{M}V_j(\tau_j(X)).
$$
The purely torsional case is obtained by taking
$\lambda_\ell=\lambda_\alpha=0$. Let
$\nabla^m\mathcal E_{\mathrm{int}}(X)\in T_XG_N$ be the Riemannian gradient
with respect to $m$, and define its left-trivialization by
$$
    \Gamma(X):=
    T_XL_{X^{-1}}\nabla^m\mathcal E_{\mathrm{int}}(X)
    \in\mathfrak{g}_N .
$$
Equivalently, for every $Z\in\mathfrak{g}_N$,
$
d\mathcal E_{\mathrm{int}}(X)[T_eL_XZ]
=
\langle\Gamma(X),Z\rangle_m
$.

\paragraph{Construction.}
Let $s,q\in C^2([0,1])$ satisfy $s(0)=0$, $s(1)=1$, $q(0)=q(1)=0$, and
$q(t)\ge0$. Given $X_0,X_1\in G_N$ with $X_0^{-1}X_1\in\mathcal V$, set
\begin{equation}
\label{eq:torsion-label}
    Y:=\mathrm{Log}(X_0^{-1}X_1),
    \qquad
    X_1=X_0\mathrm{Exp}(Y).
\end{equation}
The reference bridge is
\begin{equation}
\label{eq:torsion-reference-bridge}
    X_t^0:=X_0\mathrm{Exp}(S_t),
    \qquad
    S_t:=s(t)Y .
\end{equation}
Assume $X_t^0\in\mathcal U$ for all $t\in[0,1]$, and define
\begin{equation}
\label{eq:torsion-gradient}
    \Gamma_t(X_0,Y):=\Gamma(X_t^0)
    =
    \Gamma\!\left(X_0\mathrm{Exp}(s(t)Y)\right).
\end{equation}
For $\varepsilon\ge0$, put
\begin{equation}
\label{eq:torsion-correction}
    C_t^\varepsilon:=
    -\varepsilon q(t)\Gamma_t(X_0,Y),
\end{equation}
and define the torsion-guided bridge by
\begin{equation}
\label{eq:torsion-guided-bridge}
    X_t^\varepsilon(X_0,Y)
    :=
    X_0\mathrm{Exp}(S_t)\mathrm{Exp}(C_t^\varepsilon).
\end{equation}
Whenever $\mathrm{Exp}(S_t)\mathrm{Exp}(C_t^\varepsilon)$ lies in the chosen
product logarithm chart, define the corresponding algebra path
\begin{equation}
\label{eq:torsion-algebra-path}
    A_t^\varepsilon(X_0,Y)
    :=
    \mathrm{Log}\!\left(
        \mathrm{Exp}(S_t)\mathrm{Exp}(C_t^\varepsilon)
    \right),
    \qquad
    X_t^\varepsilon(X_0,Y)
    =
    X_0\mathrm{Exp}(A_t^\varepsilon(X_0,Y)).
\end{equation}
The formulas below are used on intervals on which
\eqref{eq:torsion-reference-bridge} remains in $\mathcal U$ and
\eqref{eq:torsion-algebra-path} is defined.

\begin{proposition}[Endpoint exactness and trivialized velocity]
\label{prop:torsion-endpoint-velocity}
Consider the bridge $X_t^\varepsilon$ and algebra path $A_t^\varepsilon$
defined by \eqref{eq:torsion-label}--\eqref{eq:torsion-algebra-path}. Then the following hold:

\emph{(i)} $X_0^\varepsilon=X_0$ and $X_1^\varepsilon=X_1$. Equivalently,
$A_0^\varepsilon(X_0,Y)=0$ and $A_1^\varepsilon(X_0,Y)=Y$.

\emph{(ii)} The left-trivialized velocity
$
v_t^\varepsilon(X_0,Y):=
T_{X_t^\varepsilon}L_{(X_t^\varepsilon)^{-1}}\dot X_t^\varepsilon
$
is
$$
    v_t^\varepsilon(X_0,Y)
    =
    \Ad_{\mathrm{Exp}(-C_t^\varepsilon)}
    \bigl(J_\ell(S_t)[\dot S_t]\bigr)
    +
    J_\ell(C_t^\varepsilon)[\dot C_t^\varepsilon],
$$
where
$$
    \dot C_t^\varepsilon
    =
    -\varepsilon \dot q(t)\Gamma_t(X_0,Y)
    -
    \varepsilon q(t)\dot\Gamma_t(X_0,Y),
    \qquad
    \dot\Gamma_t
    =
    D\Gamma(X_t^0)\bigl[T_eL_{X_t^0}J_\ell(S_t)[\dot S_t]\bigr].
$$

\emph{(iii)} Since $S_t=s(t)Y$, one has
$
J_\ell(S_t)[\dot S_t]=\dot s(t)Y
$.
Equivalently,
$
v_t^\varepsilon=J_\ell(A_t^\varepsilon)[\partial_tA_t^\varepsilon].
$
\end{proposition}

\begin{proof}
For \emph{(i)}, use
$S_t=s(t)Y$ and $C_t^\varepsilon=-\varepsilon q(t)\Gamma_t(X_0,Y)$. Since
$s(0)=q(0)=0$, one has $S_0=0$ and $C_0^\varepsilon=0$, hence
$
X_0^\varepsilon=X_0\mathrm{Exp}(0)\mathrm{Exp}(0)=X_0.
$
Since $s(1)=1$ and $q(1)=0$, one has $S_1=Y$ and
$C_1^\varepsilon=0$, hence
$
X_1^\varepsilon=X_0\mathrm{Exp}(Y)\mathrm{Exp}(0)=X_0\mathrm{Exp}(Y)=X_1
$
by \eqref{eq:torsion-label}. Moreover
$
\mathrm{Exp}(A_t^\varepsilon)
=
\mathrm{Exp}(S_t)\mathrm{Exp}(C_t^\varepsilon)
$
by \eqref{eq:torsion-algebra-path}. Therefore
$
\mathrm{Exp}(A_0^\varepsilon)=e
$
and
$
\mathrm{Exp}(A_1^\varepsilon)=\mathrm{Exp}(Y).
$
Since $A_t^\varepsilon$ is defined in the fixed logarithm chart, this gives
$A_0^\varepsilon=0$ and $A_1^\varepsilon=Y$.

For \emph{(ii)}, set
$
P_t:=\mathrm{Exp}(S_t)
$
and
$
Q_t:=\mathrm{Exp}(C_t^\varepsilon)
$.
Since $X_t^\varepsilon=X_0P_tQ_t$ and $X_0$ is constant, left multiplication
by $X_0$ does not affect the left-trivialized velocity; hence it suffices to
compute the left-trivialized velocity of $Z_t:=P_tQ_t$. Differentiating
$Z_t=P_tQ_t$ gives $\dot Z_t=\dot P_t Q_t+P_t\dot Q_t$. Thus
$$
\begin{aligned}
T_{Z_t}L_{Z_t^{-1}}\dot Z_t
&=
T_{P_tQ_t}L_{Q_t^{-1}P_t^{-1}}(\dot P_tQ_t)
+
T_{P_tQ_t}L_{Q_t^{-1}P_t^{-1}}(P_t\dot Q_t)\\
&=
\Ad_{Q_t^{-1}}\bigl(T_{P_t}L_{P_t^{-1}}\dot P_t\bigr)
+
T_{Q_t}L_{Q_t^{-1}}\dot Q_t.
\end{aligned}
$$
By the definition of the left Jacobian,
$
T_{P_t}L_{P_t^{-1}}\dot P_t=J_\ell(S_t)[\dot S_t]
$
and
$
T_{Q_t}L_{Q_t^{-1}}\dot Q_t=J_\ell(C_t^\varepsilon)[\dot C_t^\varepsilon].
$
Since $Q_t^{-1}=\mathrm{Exp}(-C_t^\varepsilon)$, this gives
$$
    v_t^\varepsilon
    =
    \Ad_{\mathrm{Exp}(-C_t^\varepsilon)}
    \bigl(J_\ell(S_t)[\dot S_t]\bigr)
    +
    J_\ell(C_t^\varepsilon)[\dot C_t^\varepsilon].
$$
It remains to differentiate $C_t^\varepsilon$. 
From
$
C_t^\varepsilon=-\varepsilon q(t)\Gamma_t(X_0,Y)
$
we get
$
\dot C_t^\varepsilon
=
-\varepsilon \dot q(t)\Gamma_t(X_0,Y)
-\varepsilon q(t)\dot\Gamma_t(X_0,Y).
$
Also, $X_t^0=X_0\mathrm{Exp}(S_t)$ has left-trivialized velocity
$J_\ell(S_t)[\dot S_t]$, so
$
\dot X_t^0=T_eL_{X_t^0}J_\ell(S_t)[\dot S_t].
$
Applying the chain rule to $\Gamma_t=\Gamma(X_t^0)$ gives
$
\dot\Gamma_t
=
D\Gamma(X_t^0)\bigl[T_eL_{X_t^0}J_\ell(S_t)[\dot S_t]\bigr].
$

For \emph{(iii)}, since $S_t=s(t)Y$ and $\dot S_t=\dot s(t)Y$, the two
vectors commute:
$
[S_t,\dot S_t]=0.
$
Every higher commutator
$
\operatorname{ad}_{S_t}^k(\dot S_t)
$
therefore vanishes for $k\ge1$. The power-series definition
$
J_\ell(S_t)=\frac{1-\exp(-\operatorname{ad}_{S_t})}{\operatorname{ad}_{S_t}}
$
then gives
$
J_\ell(S_t)[\dot S_t]=\dot S_t=\dot s(t)Y.
$
Since
$
X_t^\varepsilon=X_0\mathrm{Exp}(A_t^\varepsilon),
$
the definition of $J_\ell$ applied to the curve $A_t^\varepsilon$ gives
$
v_t^\varepsilon
=
T_{X_t^\varepsilon}L_{(X_t^\varepsilon)^{-1}}\dot X_t^\varepsilon
=
J_\ell(A_t^\varepsilon)[\partial_tA_t^\varepsilon].
$
\end{proof}

\begin{theorem}[First-order internal-energy descent]
\label{thm:first-order-descent}
Fix $t\in(0,1)$ and suppose $q(t)>0$ and
$\Gamma_t(X_0,Y)\neq0$. Then the following hold:

\emph{(i)} The first variation satisfies
$$
    \left.
    \frac{d}{d\varepsilon}
    \mathcal E_{\mathrm{int}}(X_t^\varepsilon(X_0,Y))
    \right|_{\varepsilon=0}
    =
    -q(t)\|\Gamma_t(X_0,Y)\|_m^2<0.
$$

\emph{(ii)} If, for some $H_t\ge0$ and all $0\le r\le\varepsilon$, the curve
$
\phi_t(r)=
\mathcal E_{\mathrm{int}}(X_t^0\mathrm{Exp}(-r q(t)\Gamma_t(X_0,Y)))
$
satisfies
$
|\phi_t''(r)|
\le
H_tq(t)^2\|\Gamma_t(X_0,Y)\|_m^2,
$
then
$$
    \mathcal E_{\mathrm{int}}(X_t^\varepsilon(X_0,Y))
    \le
    \mathcal E_{\mathrm{int}}(X_t^0)
    -
    \varepsilon q(t)\|\Gamma_t(X_0,Y)\|_m^2
    +
    \frac{H_t}{2}\varepsilon^2q(t)^2\|\Gamma_t(X_0,Y)\|_m^2.
$$
Consequently, if $H_t>0$, then every
$
0<\varepsilon<2/(H_tq(t))
$
for which the hypotheses hold gives
$
\mathcal E_{\mathrm{int}}(X_t^\varepsilon(X_0,Y))
<
\mathcal E_{\mathrm{int}}(X_t^0).
$
If $H_t=0$, the same strict inequality holds for every positive
$\varepsilon$ in the interval where the hypotheses hold.
\end{theorem}

\begin{proof}
We first prove \emph{(i)}. Fix $t$ and write
$\Gamma_t=\Gamma_t(X_0,Y)$. At this time,
$
X_t^\varepsilon=X_t^0\mathrm{Exp}(-\varepsilon q(t)\Gamma_t).
$
Therefore
$$
    \left.\frac{\partial}{\partial\varepsilon}X_t^\varepsilon
    \right|_{\varepsilon=0}
    =
    T_eL_{X_t^0}\bigl[-q(t)\Gamma_t\bigr].
$$
By definition of the left-trivialized Riemannian gradient, for every
$Z\in\mathfrak{g}_N$,
$
d\mathcal E_{\mathrm{int}}(X_t^0)[T_eL_{X_t^0}Z]
=
\langle\Gamma_t,Z\rangle_m.
$
Taking $Z=-q(t)\Gamma_t$ gives
$$
\begin{aligned}
    \left.
    \frac{d}{d\varepsilon}
    \mathcal E_{\mathrm{int}}(X_t^\varepsilon)
    \right|_{\varepsilon=0}
    &=
    d\mathcal E_{\mathrm{int}}(X_t^0)
    \bigl[T_eL_{X_t^0}(-q(t)\Gamma_t)\bigr]  \\
    &=
    \langle \Gamma_t,-q(t)\Gamma_t\rangle_m
    =
    -q(t)\|\Gamma_t\|_m^2.
\end{aligned}
$$
The strict inequality follows from $q(t)>0$ and $\Gamma_t\neq0$.

For \emph{(ii)}, the curve
$
\phi_t(r)=
\mathcal E_{\mathrm{int}}(X_t^0\mathrm{Exp}(-r q(t)\Gamma_t))
$
satisfies
$
\phi_t(0)=\mathcal E_{\mathrm{int}}(X_t^0)
$
and
$
\phi_t(\varepsilon)=\mathcal E_{\mathrm{int}}(X_t^\varepsilon).
$
Part \emph{(i)} gives
$
\phi_t'(0)=-q(t)\|\Gamma_t\|_m^2.
$
Taylor's theorem gives, for some $r_\varepsilon\in[0,\varepsilon]$,
$$
    \phi_t(\varepsilon)
    =
    \phi_t(0)+\varepsilon\phi_t'(0)
    +
    \frac{\varepsilon^2}{2}\phi_t''(r_\varepsilon).
$$
Using the assumed bound on $\phi_t''$ gives
$$
\begin{aligned}
    \mathcal E_{\mathrm{int}}(X_t^\varepsilon)
    &\le
    \mathcal E_{\mathrm{int}}(X_t^0)
    -
    \varepsilon q(t)\|\Gamma_t\|_m^2
    +
    \frac{\varepsilon^2}{2}H_tq(t)^2\|\Gamma_t\|_m^2  \\
    &=
    \mathcal E_{\mathrm{int}}(X_t^0)
    +
    \left(-\varepsilon q(t)
    +
    \frac{H_t}{2}\varepsilon^2q(t)^2\right)
    \|\Gamma_t\|_m^2.
\end{aligned}
$$
If $H_t>0$, the coefficient in parentheses is negative precisely for
$
0<\varepsilon<2/(H_tq(t)).
$
Since $\|\Gamma_t\|_m^2>0$, this proves strict descent in that range. If
$H_t=0$, the coefficient is $-\varepsilon q(t)<0$ for every
$\varepsilon>0$, so strict descent again follows on the interval where the
hypotheses hold.
\end{proof}

\paragraph{Linearized algebra path.}
A first-order implementation may avoid evaluating the full BCH map. The exact algebra
path
$
    A_t^\varepsilon(X_0,Y)
    =
    \operatorname{BCH}(s(t)Y,-\varepsilon q(t)\Gamma_t)
$
admits the first-order approximation
$$
    A_{t,\mathrm{lin}}^\varepsilon(X_0,Y)
    :=
    s(t)Y
    -
    \varepsilon q(t)J_\ell(s(t)Y)^{-1}\Gamma_t,
    \qquad
    \Gamma_t=\Gamma(X_0\mathrm{Exp}(s(t)Y)).
$$
The endpoint identities are preserved because $q(0)=q(1)=0$, and the
infinitesimal group deformation agrees with that of the exact product bridge:
$
    J_\ell(s(t)Y)
    [-q(t)J_\ell(s(t)Y)^{-1}\Gamma_t]
    =
    -q(t)\Gamma_t.
$
The corresponding flow-matching target is obtained from
$
    X_{t,\mathrm{lin}}^\varepsilon
    =
    X_0\mathrm{Exp}(A_{t,\mathrm{lin}}^\varepsilon)
$,
namely
$$
    v_{t,\mathrm{lin}}^\varepsilon
    =
    J_\ell(A_{t,\mathrm{lin}}^\varepsilon)
    [\partial_tA_{t,\mathrm{lin}}^\varepsilon],
$$
where
$$
\begin{aligned}
    \partial_tA_{t,\mathrm{lin}}^\varepsilon
    &=
    \dot s(t)Y
    -
    \varepsilon\dot q(t)J_\ell(s(t)Y)^{-1}\Gamma_t  \\
    &\quad
    -
    \varepsilon q(t)\partial_t\!\left(J_\ell(s(t)Y)^{-1}\right)\Gamma_t
    -
    \varepsilon q(t)J_\ell(s(t)Y)^{-1}\dot\Gamma_t,
\end{aligned}
$$
with
$
\dot\Gamma_t
=
D\Gamma(X_t^0)[T_eL_{X_t^0}J_\ell(s(t)Y)[\dot s(t)Y]]
$.

\begin{remark}[Conditioned bridge rule]
\label{rem:torsion-initial-dependence}
The deformation field used in the torsion-guided bridge is evaluated along the
anchored reference curve,
$
    X_t^0=X_0\mathrm{Exp}(s(t)Y),
    \qquad
    \Gamma_t(X_0,Y)=\Gamma(X_t^0).
$
Accordingly, the bridge rule is a map of $(X_0,Y,t)$:
$
    A_t^\varepsilon=A_t^\varepsilon(X_0,Y).
$
The endpoint predictor and sampling update use the same conditioning. Accordingly, the label predictor is taken in the conditioned form
$
    h_\theta(X,X_0,t),
$
and the endpoint map in Lemma~\ref{lem:torsion-conditioned-endpoint} is written
as $f_\theta(X,t;X_0)$. In the experiments, the initial/noise frame is supplied to the network together
with the current state and time.
\end{remark}

\begin{lemma}[Endpoint consistency of the conditioned map]
\label{lem:torsion-conditioned-endpoint}
Let
$
h_\theta:G_N\times G_N\times[0,1]\to\mathfrak{g}_N
$
be a label predictor conditioned on $X_0$, and define
$$
    f_\theta(X,t;X_0)
    =
    X\mathrm{Exp}\bigl(-A_t^\varepsilon(X_0,h_\theta(X,X_0,t))\bigr)
    \mathrm{Exp}\bigl(h_\theta(X,X_0,t)\bigr).
$$
If $X=X_t^\varepsilon(X_0,Y)$ and
$
h_\theta(X_t^\varepsilon(X_0,Y),X_0,t)=Y,
$
then
$
f_\theta(X_t^\varepsilon(X_0,Y),t;X_0)=X_1.
$
\end{lemma}

\begin{proof}
The bridge identity gives
$
X_t^\varepsilon(X_0,Y)=X_0\mathrm{Exp}(A_t^\varepsilon(X_0,Y)).
$
Substituting this identity and the condition
$
h_\theta(X_t^\varepsilon(X_0,Y),X_0,t)=Y
$
into the definition of $f_\theta$ yields
$$
\begin{aligned}
    f_\theta(X_t^\varepsilon(X_0,Y),t;X_0)
    &=
    X_0\mathrm{Exp}(A_t^\varepsilon(X_0,Y))
    \mathrm{Exp}(-A_t^\varepsilon(X_0,Y))
    \mathrm{Exp}(Y)  \\
    &=
    X_0\mathrm{Exp}(Y)
    =
    X_1,
\end{aligned}
$$
using $X_1=X_0\mathrm{Exp}(Y)$.
\end{proof}

\paragraph{Conditioned flow-matching target.}
The torsion-guided bridge determines a supervised velocity label
$
    v_t^\varepsilon(X_0,Y)
$
along each sampled pair $(X_0,X_1)$, with $Y=\mathrm{Log}(X_0^{-1}X_1)$. Since
the bridge rule depends on the anchored curve $X_0\mathrm{Exp}(s(t)Y)$, the
corresponding regression problem is conditioned on $X_0$. Thus the TFM loss is
taken over vector fields
$
    v_\theta:G_N\times G_N\times[0,1]\to\mathfrak{g}_N
$
of the form $v_\theta(X,X_0,t)$. The population minimizer is the corresponding conditional mean.

\begin{lemma}[Population field for conditioned TFM]
\label{lem:torsion-conditioned-fm}
Let $(X_0,X_1)$ be sampled from the endpoint coupling, set
$
Y=\mathrm{Log}(X_0^{-1}X_1)
$,
and let
$
X_t^\varepsilon=X_t^\varepsilon(X_0,Y)
$
be the torsion-guided bridge. For the loss
$$
    \mathcal L_{\mathrm{TFM}}^\varepsilon(\theta)
    =
    \mathbb E\left[
        \|v_\theta(X_t^\varepsilon,X_0,t)
        -
        v_t^\varepsilon(X_0,Y)\|_m^2
    \right],
$$
the population minimizer is, for almost every $(x,x_0,t)$,
$$
    v^\star(x,x_0,t)
    =
    \mathbb E\!\left[
        v_t^\varepsilon(X_0,Y)
        \mid
        X_t^\varepsilon=x,\ X_0=x_0
    \right].
$$
Equivalently, $v^\star(\cdot,x_0,t)$ is the left-trivialized velocity field of
the bridge law conditioned on $X_0=x_0$.
\end{lemma}

\begin{proof}
Let
$
\mathcal Z=(X_t^\varepsilon,X_0,t)
$
and
$
V=v_t^\varepsilon(X_0,Y).
$
The loss has the form
$
\mathbb E\|v_\theta(\mathcal Z)-V\|_m^2
$
in the finite-dimensional Hilbert space
$(\mathfrak{g}_N,\langle\cdot,\cdot\rangle_m)$. For any measurable vector field
$v$, decompose
$$
    V-v(\mathcal Z)
    =
    \bigl(V-\mathbb E[V\mid \mathcal Z]\bigr)
    +
    \bigl(\mathbb E[V\mid \mathcal Z]-v(\mathcal Z)\bigr).
$$
The two terms are orthogonal after taking conditional expectation, since
$
\mathbb E[V-\mathbb E[V\mid\mathcal Z]\mid\mathcal Z]=0.
$
Hence
$$
    \mathbb E\|V-v(\mathcal Z)\|_m^2
    =
    \mathbb E\|V-\mathbb E[V\mid\mathcal Z]\|_m^2 
    +
    \mathbb E\|\mathbb E[V\mid\mathcal Z]-v(\mathcal Z)\|_m^2 .
$$
The first term is independent of $v$, and the second is minimized uniquely
almost surely by
$
v(\mathcal Z)=\mathbb E[V\mid\mathcal Z].
$
Substituting $\mathcal Z=(X_t^\varepsilon,X_0,t)$ and $V=v_t^\varepsilon(X_0,Y)$ gives the formula for $v^\star$.

Fix $x_0$ and write
$
X_t=X_t^\varepsilon(X_0,Y)
$
and
$
V_t=v_t^\varepsilon(X_0,Y).
$
Let $\mu_t^{x_0}$ be the law of $X_t$ conditional on $X_0=x_0$. For every
smooth compactly supported test function $\varphi$ in the chosen chart, the
pathwise identity
$
\dot X_t=T_eL_{X_t}V_t
$
gives
$$
    \frac{d}{dt}\mathbb E[\varphi(X_t)\mid X_0=x_0]
    =
    \mathbb E\!\left[
        d\varphi(X_t)[T_eL_{X_t}V_t]
        \mid X_0=x_0
    \right].
$$
Since the map
$
Z\mapsto d\varphi(X_t)[T_eL_{X_t}Z]
$
is linear in $Z$, conditioning on $X_t$ yields
$$
\begin{aligned}
    &\mathbb E\!\left[
        d\varphi(X_t)[T_eL_{X_t}V_t]
        \mid X_0=x_0
    \right] \\
    &\qquad =
    \mathbb E\!\left[
        d\varphi(X_t)
        [T_eL_{X_t}\mathbb E[V_t\mid X_t,X_0=x_0]]
        \mid X_0=x_0
    \right].
\end{aligned}
$$
By the conditional-mean formula already proved,
$
\mathbb E[V_t\mid X_t=x,X_0=x_0]=v^\star(x,x_0,t).
$
Therefore
$$
    \frac{d}{dt}\int \varphi\,d\mu_t^{x_0}
    =
    \int
    d\varphi(x)[T_eL_xv^\star(x,x_0,t)]
    \,d\mu_t^{x_0}(x).
$$
This is the weak continuity equation for the bridge law conditioned on
$X_0=x_0$, with left-trivialized velocity field $v^\star(\cdot,x_0,t)$.
\end{proof}

\paragraph{Implementation of the torsion-guided bridge.}
The following routines specify the supervised TFM target and the anchored
sampler. Given a training pair $(X_0,X_1)$, the bridge state
$X_t^\varepsilon$ is sampled from the endpoint-exact torsion-guided path, and
the regression label is its left-trivialized velocity $v_t^\varepsilon$. The
same algebra path $A_t^\varepsilon$ is used in the conditioned endpoint map of
Lemma~\ref{lem:torsion-conditioned-endpoint}.

\begin{algorithm}[H]
\caption{Torsion-guided bridge target on $SE(3)^N$}
\label{alg:torsion-bridge-target}
\begin{algorithmic}[1]
\Require Endpoints $X_0,X_1\in G_N$; time $t\in(0,1)$; schedules $s,q$ and derivatives $\dot s,\dot q$; strength $\varepsilon\ge0$; product logarithm $\mathrm{Log}$; gradient oracle $\Gamma$; JVP oracle $D\Gamma(X)[\cdot]$. Assume all logarithms, exponentials, and internal-coordinate evaluations below lie in their corresponding charts.
\Ensure Bridge state $X_t^\varepsilon$, endpoint label $Y$, algebra path $A_t^\varepsilon$, and left-trivialized velocity $v_t^\varepsilon$.
\State $Y\gets \mathrm{Log}(X_0^{-1}X_1)$.
\State $S_t\gets s(t)Y$ and $\dot S_t\gets \dot s(t)Y$.
\State $X_t^0\gets X_0\mathrm{Exp}(S_t)$.
\State $\Gamma_t\gets \Gamma(X_t^0)$.
\State $C_t\gets -\varepsilon q(t)\Gamma_t$.
\State $\dot\Gamma_t\gets D\Gamma(X_t^0)\!\left[T_eL_{X_t^0}\bigl(J_\ell(S_t)[\dot S_t]\bigr)\right]$.
\State $\dot C_t\gets -\varepsilon\dot q(t)\Gamma_t-\varepsilon q(t)\dot\Gamma_t$.
\State $X_t^\varepsilon\gets X_0\mathrm{Exp}(S_t)\mathrm{Exp}(C_t)$.
\State $A_t^\varepsilon\gets \mathrm{Log}\!\left(\mathrm{Exp}(S_t)\mathrm{Exp}(C_t)\right)$.
\State $v_t^\varepsilon\gets \Ad_{\mathrm{Exp}(-C_t)}\!\left(J_\ell(S_t)[\dot S_t]\right)+J_\ell(C_t)[\dot C_t]$.
\State \Return $(X_t^\varepsilon,Y,A_t^\varepsilon,v_t^\varepsilon)$.
\end{algorithmic}
\end{algorithm}

The Jacobian-vector product in line 6 is the derivative of the left-trivialized
gradient field $\Gamma$ in the tangent direction
$
T_eL_{X_t^0}(J_\ell(S_t)[\dot S_t]).
$
Since $S_t=s(t)Y$ and $\dot S_t=\dot s(t)Y$, this direction may be written as
$
T_eL_{X_t^0}(\dot s(t)Y)
$.
For a rotation-only implementation, the same routine is applied with
$
(G_N,\mathfrak{g}_N,X,Y,\Gamma)
$
replaced by
$
(K_N,\mathfrak{k}_N,R,\Omega,\Gamma_R).
$

\paragraph{Conditioned endpoint map and sampling.}
For the consistency formulation, the label predictor is conditioned on the
initial frame,
$
h_\theta:G_N\times G_N\times[0,1]\to\mathfrak{g}_N,
$
and the endpoint map is
$$
    f_\theta(X,t;X_0)
    =
    X\mathrm{Exp}\!\left(-A_t^\varepsilon(X_0,h_\theta(X,X_0,t))\right)
    \mathrm{Exp}\!\left(h_\theta(X,X_0,t)\right).
$$
Sampling uses the same conditioned bridge rule. At each step the model predicts
a label $\widehat Y_k$ from the current state, the fixed initial/noise frame,
and the current time; the next state is evaluated on the bridge determined by that label.

\begin{algorithm}[H]
\caption{Few-step sampling with a torsion-guided conditioned bridge}
\label{alg:torsion-bridge-sampling}
\begin{algorithmic}[1]
\Require Initial/noise group element $X_0\in G_N$; trained label predictor $h_\theta$; grid $0=t_0<t_1<\cdots<t_K=1$; schedules $s,q$; strength $\varepsilon$; gradient oracle $\Gamma$; logarithm/exponential routines.
\Ensure Final sample $\widehat X_{t_K}$.
\State $\widehat X_{t_0}\gets X_0$.
\For{$k=0,\ldots,K-1$}
    \State $\widehat Y_k\gets h_\theta(\widehat X_{t_k},X_0,t_k)$.
    \State $\widehat S_{k+1}\gets s(t_{k+1})\widehat Y_k$.
    \State $\widehat X_{k+1}^0\gets X_0\mathrm{Exp}(\widehat S_{k+1})$.
    \State $\widehat\Gamma_{k+1}\gets \Gamma(\widehat X_{k+1}^0)$.
    \State $\widehat C_{k+1}\gets -\varepsilon q(t_{k+1})\widehat\Gamma_{k+1}$.
    \State $\widehat X_{t_{k+1}}\gets X_0\mathrm{Exp}(\widehat S_{k+1})\mathrm{Exp}(\widehat C_{k+1})$.
\EndFor
\State \Return $\widehat X_{t_K}$.
\end{algorithmic}
\end{algorithm}

Since $q(1)=0$, the last update gives
$
\widehat X_{t_K}=X_0\mathrm{Exp}(\widehat Y_{K-1})
$
when $t_K=1$. Thus the final state is determined by the last predicted
endpoint label. If the current iterate lies on the bridge defined by
$\widehat Y_k$, the anchored update can equivalently be written in relative
form as
$$
    \widehat X_{t_{k+1}}
    =
    \widehat X_{t_k}
    \mathrm{Exp}\!\left(-A_{t_k}^\varepsilon(X_0,\widehat Y_k)\right)
    \mathrm{Exp}\!\left(A_{t_{k+1}}^\varepsilon(X_0,\widehat Y_k)\right).
$$
The anchored form is the one used in Algorithm~\ref{alg:torsion-bridge-sampling}.

\begin{remark}[Scope of the construction]
The torsion-guided bridge has several features relevant for experiments or implementation. It is
endpoint exact because the deformation is multiplied by $q$ with
$q(0)=q(1)=0$; its left-trivialized velocity is explicit, giving the
flow-matching target in Algorithm~\ref{alg:torsion-bridge-target}; and, at each
fixed interior time, Theorem~\ref{thm:first-order-descent} identifies the
deformation as a first-order descent direction for the chosen
internal-coordinate energy. The statements are local on the chosen logarithm chart and on the
nondegenerate internal-coordinate chart.
\end{remark}

\paragraph{Rotation-only specialization.}
The construction specializes directly to the rotational component of a frame model. Let
$
    K_N:=SO(3)^N,
    \qquad
    \mathfrak{k}_N:=\mathfrak{so}(3)^N,
$
and let $R_0,R_1\in K_N$ satisfy $R_0^{-1}R_1\in\mathcal V_R$ for a fixed
product logarithm chart. Set
$
    \Omega:=\mathrm{Log}(R_0^{-1}R_1).
$
Assume that the internal-coordinate energy is a smooth function on an open
nondegenerate set $\mathcal U_R\subset K_N$, either directly or through a
smooth reconstruction map $\Pi_R:K_N\to\mathcal C$, and define its
left-trivialized gradient by
$
    \Gamma_R(R):=T_RL_{R^{-1}}\nabla^m\mathcal E_{\mathrm{int}}(R)
    \in\mathfrak{k}_N.
$
For the same schedules $s,q$, put
$
    S_t=s(t)\Omega,
    \quad
    R_t^0=R_0\mathrm{Exp}(S_t),
    \quad
    \Gamma_{R,t}=\Gamma_R(R_t^0),
    \quad
    C_t=-\varepsilon q(t)\Gamma_{R,t}.
$
Define the rotational torsion-guided bridge by
$$
    R_t^\varepsilon
    =
    R_0\mathrm{Exp}(S_t)\mathrm{Exp}(C_t).
$$
It is endpoint exact, $R_0^\varepsilon=R_0$ and $R_1^\varepsilon=R_1$, and its
left-trivialized velocity is
$$
    v_{R,t}^\varepsilon
    =
    \Ad_{\mathrm{Exp}(-C_t)}
    \bigl(J_\ell(S_t)[\dot S_t]\bigr)
    +
    J_\ell(C_t)[\dot C_t],
$$
with
$$
    \dot C_t
    =
    -\varepsilon\dot q(t)\Gamma_{R,t}
    -
    \varepsilon q(t)
    D\Gamma_R(R_t^0)
    [T_eL_{R_t^0}J_\ell(S_t)[\dot S_t]].
$$
At each fixed interior time for which $q(t)>0$ and $\Gamma_{R,t}\neq0$, the
same first-variation computation gives
$$
    \left.
    \frac{d}{d\varepsilon}
    \mathcal E_{\mathrm{int}}(R_t^\varepsilon)
    \right|_{\varepsilon=0}
    =
    -q(t)\|\Gamma_{R,t}\|_m^2.
$$
Thus the rotational version is obtained by replacing
$(G_N,\mathfrak{g}_N,X,Y,\Gamma)$ with
$(K_N,\mathfrak{k}_N,R,\Omega,\Gamma_R)$ throughout. The remaining modelling input is the choice of a smooth rotational
reconstruction map or a smooth rotational internal-coordinate energy.
\begin{corollary}[Rotation-only torsion-guided TFM]
\label{cor:rotation-only-torsion-tfm}
Let $R_t^\varepsilon=R_t^\varepsilon(R_0,\Omega)$ be the rotational bridge
defined above. For a conditioned model
$
    v_\theta^R:K_N\times K_N\times[0,1]\to\mathfrak{k}_N,
$
the population minimizer of
$$
    \mathcal L_{\mathrm{rot}}^\varepsilon(\theta)
    =
    \mathbb E\left[
        \|v_\theta^R(R_t^\varepsilon,R_0,t)
        -
        v_{R,t}^\varepsilon(R_0,\Omega)\|_m^2
    \right]
$$
is
$$
    (v_\theta^R)^\star(R,R_0,t)
    =
    \mathbb E\!\left[
        v_{R,t}^\varepsilon(R_0,\Omega)
        \mid
        R_t^\varepsilon=R,\ R_0
    \right].
$$
\end{corollary}

\begin{proof}
The proof is the conditioned least-squares projection in the Hilbert space
$(\mathfrak{k}_N,\langle\cdot,\cdot\rangle_m)$, exactly as in
Lemma~\ref{lem:torsion-conditioned-fm}, with
$(G_N,\mathfrak{g}_N,X,Y)$ replaced by
$(K_N,\mathfrak{k}_N,R,\Omega)$.
\end{proof}

\section{Experimental Details}\label{app: experiments} 
Next we discuss details regarding our experimental setup and datasets. All of our models were trained on NVIDIA RTX A6000 GPUs.
\subsection{Model Architecture Detail For $SO(3)$ and $Sp(4,\R)$ Experiments}
The model used in these experiments is the same as the one used by RCM~\cite{cheng2025riemannian}. Specifically, we use a simple magnitude-preserving multilayer perceptron following the EDM2 design. The input group element is flattened into its ambient matrix representation and concatenated with a time embedding, while the output is an algebra-valued vector field or endpoint label depending on the model. Time is encoded using magnitude-preserving Fourier features, and the network is built from magnitude-preserving fully-connected layers, SiLU activations, concatenations, sums, and residual blocks. We use an encoder-decoder MLP structure with skip connections between corresponding layers, similar to a small UNet, so that low-level information from the noisy group element is preserved while deeper layers incorporate the time embedding. 

\textbf{Hyperparameters.} Both experiments use the same hyperparameters. The MLP consists of four hidden blocks with widths $256$, $512$, $512$, and $256$, and the Fourier time embedding has dimension $256$. We train all models with learning rate 1e-3, including both TGM models and all baselines. For all datasets, we use batch size of $5000$ as we find that both TGM and the baselines generally benefit from larger batch sizes. Each model is trained for a total budget of $30$ million sampled training examples. For P-TFM, we use $\sigma=1e-4$ and $\rho=0.25$. 

As we find models to be unstable on $Sp(4,\R)$, we stabilize TGM models by clipping the norm of Lie algebra elements before applying the $\exp$ map and after applying the $\log$ map, so that the norms are bounded and do not explode.

\subsection{$Sp(4,\R)$ Dataset Details}
Here we discuss the exact datasets we use for $Sp(4,\R)$. We use the phase-space ordering $z=(q_1,q_2,p_1,p_2)$ and the symplectic form $J=\begin{pmatrix}0&I_2\\-I_2&0\end{pmatrix}$, so that $Sp(4,\R)=\{S\in GL(4,\R):S^\top J S=J\}$. We parameterize $\mathfrak{sp}(4,\R)$ by vectors $\xi\in\R^{10}$ through $\hat{\xi}=\begin{pmatrix}A&B\\C&-A^\top\end{pmatrix}$, where $A\in\R^{2\times 2}$ is arbitrary and $B,C\in\R^{2\times 2}$ are symmetric.

\textbf{Squeeze-braid dataset.} Let $u\sim \mathrm{Unif}[0,2\pi]$ and $c\sim \mathrm{Unif}\{0,\ldots,7\}$,  $\alpha_1(u)=0.9+0.25\cos(3u)+0.15\sin(5u)$ and $\alpha_2(u)=0.45+0.2\sin(4u)+0.12\cos(7u)$. The branch index $c$ determines whether the two squeeze strengths are swapped and also determines their signs. Specifically, let $s(c)=c\bmod 2$, $\epsilon_1(c)=1$ if $\lfloor c/2\rfloor$ is even and $-1$ otherwise, and $\epsilon_2(c)=1$ if $\lfloor c/4\rfloor$ is even and $-1$ otherwise. We set $\lambda_1=\epsilon_1(c)((1-s(c))\alpha_1+s(c)\alpha_2)$ and $\lambda_2=\epsilon_2(c)((1-s(c))\alpha_2+s(c)\alpha_1)$, and define $d(u,c)=(\lambda_1,0,0,\lambda_2,0,0,0,0,0,0)\in\R^{10}$. To define the left and right braiding terms, let $\kappa(a,b_{11},b_{12},b_{22})=(0,-a,a,0,b_{11},b_{12},b_{22},-b_{11},-b_{12},-b_{22})$. We then set
$L(u)=\kappa(1.7u,0.5\sin(2u),0.4\cos(3u),0.3\sin(5u))$ and $R(u)=\kappa(-2.3u,0.4\cos(4u),0.3\sin(3u),0.5\cos(u))$. The final sample is $S=\exp(\widehat{L(u)})\exp(\widehat{d(u,c)})\exp(\widehat{R(u)})\exp(\widehat{\sigma Z})$, where $Z\sim N(0,I_{10})$ and $\sigma=0.01$.

\textbf{Gaussian quantum dataset.} This dataset considers two-mode continuous-variable quantum systems. The dataset is constructed as a simple two-mode Gaussian circuit containing passive transformations and single-mode squeezing. For phases $\phi_1,\phi_2$ and angle $\theta$, let $U(\phi_1,\phi_2,\theta)=\mathrm{diag}(e^{i\phi_1},e^{i\phi_2})\begin{pmatrix}\cos\theta&-\sin\theta\\\sin\theta&\cos\theta\end{pmatrix}$ and its real symplectic representation $K(\phi_1,\phi_2,\theta)=\begin{pmatrix}\mathrm{Re}\,U&-\mathrm{Im}\,U\\\mathrm{Im}\,U&\mathrm{Re}\,U\end{pmatrix}$. For $r_1,r_2$, let $D(r_1,r_2)=\mathrm{diag}(e^{r_1},e^{r_2},e^{-r_1},e^{-r_2})$. We then sample $u\sim \mathrm{Unif}[0,2\pi]$ and $c\sim \mathrm{Unif}\{0,1,2\}$, and set $r_1=0.35+0.12\cos(2u+2\pi c/3)$, $r_2=-0.25+0.10\sin(3u+2\pi c/3)$, $\theta_L=\pi/4+0.18\sin(2u)+0.08c$, $\theta_R=0.35\cos(3u)+\pi c/6$, $\phi_{L,1}=u$, $\phi_{L,2}=2u+0.4\sin u$, $\phi_{R,1}=-u+0.3\cos(2u)$, and $\phi_{R,2}=0.5u$. The final sample is $S=K(\phi_{L,1},\phi_{L,2},\theta_L)D(r_1,r_2)K(\phi_{R,1},\phi_{R,2},\theta_R)\exp(\widehat{\sigma Z})$, where $Z\sim N(0,I_{10})$ and $\sigma=0.008$.

\textbf{Paraxial optics dataset.} In first-order paraxial optics, a ray with two transverse coordinates is represented by $(x,y,p_x,p_y)$, and free-space propagation, thin lenses, and rotations of the transverse axes are all symplectic transformations. Thus the dataset consists of physically valid ray-transfer matrices in $Sp(4,\R)$. For a rotation angle $a$, let $R(a)=\begin{pmatrix}\cos a&-\sin a\\\sin a&\cos a\end{pmatrix}$ and $Q(a)=\begin{pmatrix}R(a)&0\\0&R(a)\end{pmatrix}$. For length $\ell$, we have the drift matrix $T(\ell)=\begin{pmatrix}I_2&\ell I_2\\0&I_2\end{pmatrix}$. For a symmetric lens-power matrix $F$, define the thin-lens matrix $L(F)=\begin{pmatrix}I_2&0\\-F&I_2\end{pmatrix}$. We parameterize astigmatic lenses by $F(f_x,f_y,a)=R(a)\mathrm{diag}(f_x,f_y)R(a)^\top$. We sample $u\sim \mathrm{Unif}[0,2\pi]$ and $c\sim \mathrm{Unif}\{0,1,2,3\}$, and set $\ell_1=0.8+0.15\sin u$, $\ell_2=0.6+0.12\cos(2u)$, $f_{1x}=0.35+0.08\sin(3u+2\pi c/4)$, $f_{1y}=-0.25+0.06\cos(2u)$, $f_{2x}=-0.30+0.08\cos(4u)$, $f_{2y}=0.20+0.05\sin(u+2\pi c/4)$, $a_0=0.25\sin u$, $a_1=0.3\sin(2u)$, $a_2=0.4\cos u+\pi c/8$, and $\beta=\pi c/8$. The final sample is $S=Q(\beta)L(F(f_{2x},f_{2y},a_2))T(\ell_2)L(F(f_{1x},f_{1y},a_1))T(\ell_1)Q(a_0)\exp(\widehat{\sigma Z})$, where $Z\sim N(0,I_{10})$ and $\sigma=0.006$.

\subsubsection{Comparison of Discrete and Continuous TCM}\label{app:tcm_discrete_continuous}
We compare the performance of continuous and discrete variants of TCM on the $Sp(4,\R)$ datasets. The results are shown in \cref{tab:TCM_ablation}, where TCT and TCD denote the trivialized continuous consistency training and consistency distillation models respectively, and TDT and TDD denote trivialized discrete training and consistency distillation models respectively. Comparing training with training and distillation with distillation, the continuous trivialized consistency models consistently outperform the discrete models, demonstrating that discretization results in error accumulation for the trivialized consistency models and degrades performance.

\begin{table}[h]
\centering
\caption{MMD ($10^{-1}$) comparison of discrete and continuous TCM models on $Sp(4,\R)$ datasets, where lower is better.}
\label{tab:TCM_ablation}
\begin{tabular}{lcccc}
\toprule
Dataset & TCT & TCD & TDT & TDD \\
\midrule
Braid   & \textbf{2.03} & 2.14 & 2.16 & 2.57 \\
Quantum & \textbf{1.29} & 1.45 & 2.57 & 3.11 \\
Optics  & \textbf{1.58} & 2.19 & 1.99 & 2.53 \\
\bottomrule
\end{tabular}
\end{table}

\subsection{Experiments on Protein Backbone Generation Implementation Details}
We follow FrameFlow's setup and train the $\R^3$ factor and $SO(3)$ factor separately. We handle the translation factor in the exact same way as FrameFlow, where the translations are kept as Center of Mass (COM) vectors and interpolated toward the target distribution. For the rotation factor we apply P-TFM with $\sigma=1e-4$ and $\rho=1500$. The large value of $\rho$ is chosen as the signal from $C$ is small. We find that in general larger $\rho$ worked better for the model in this case. We use largely the same backbone as FrameFlow~\cite{yim2023frameflow}. The output for the rotation is unchanged. For rotation, we add a linear layer that projects the rigid outputs to a $3D$ vector, which predicts the bridge $y = \log(R_0^{-1}R_1)$. For sampling, following FrameFlow, we use a linear time scheduler on the translation factor and an exponential time scheduler on the rotation factor. All other hyperparameters are the same as FrameFlow. We train our model on $4$ GPUs for 12 hours to keep consistent with FrameFlow.

\subsection{Discussion of Naive Approach}
In this section we discuss why the naive approach of applying any Euclidean generative models on $\mathfrak{g}$ by treating $\log(\rho_0),\log(\rho_1)$ as Euclidean distributions is not ideal.

\begin{proposition}
Let $G=SO(2)$ and identify $SO(2)$ with angles modulo $2\pi$. Let $\log$ be the principal
logarithm with values in $(-\pi,\pi]$. For a $C^1$ path $\gamma_t \in SO(2)$, define
$\mathcal E(\gamma)=\int_0^1 \|(L_{\gamma_t^{-1}})_*\dot \gamma_t\|^2 dt$. Then for every
$\epsilon \in (0,\pi)$, there exist endpoints $x_0,x_1 \in SO(2)$ such that the naive log-linear
path $\gamma_t^{\mathrm{naive}}=\exp((1-t)\log(x_0)+t\log(x_1))$ has energy
$4(\pi-\epsilon)^2$, while the relative-log path
$\gamma_t^{\mathrm{rel}}=x_0\exp(t\log(x_0^{-1}x_1))$ has energy $4\epsilon^2$. Hence
$\mathcal E(\gamma^{\mathrm{naive}})/\mathcal E(\gamma^{\mathrm{rel}})
=((\pi-\epsilon)/\epsilon)^2$, which diverges as $\epsilon \to 0$.
\end{proposition}

\begin{proof}
Let $R_\theta$ denote rotation by angle $\theta$, and choose
$x_0=R_{-\pi+\epsilon}$ and $x_1=R_{\pi-\epsilon}$. Then
$\log(x_0)=-\pi+\epsilon$ and $\log(x_1)=\pi-\epsilon$. Thus the naive path moves with constant
algebra velocity $2(\pi-\epsilon)$, and therefore
$\mathcal E(\gamma^{\mathrm{naive}})=4(\pi-\epsilon)^2$. On the other hand,
$x_0^{-1}x_1=R_{2\pi-2\epsilon}=R_{-2\epsilon}$, so
$\log(x_0^{-1}x_1)=-2\epsilon$. The relative-log path therefore moves with constant algebra
velocity $-2\epsilon$, giving $\mathcal E(\gamma^{\mathrm{rel}})=4\epsilon^2$. Taking the ratio
proves the claim.

\end{proof}

The above proposition shows that even in the simple case of an  abelian compact Lie group $SO(2)$, the naive model can incur large energy in its generative paths. The issue is that absolute logarithmic
coordinates depend on a branch choice. Two endpoints can be close on the group while their principal
logarithms lie on opposite sides of the branch cut. In this case, a Euclidean model trained between
$\log(x_0)$ and $\log(x_1)$ learns the long displacement $2\pi-2\epsilon$, whereas the intrinsic
relative displacement is $-2\epsilon$. Thus the naive model incurs an arbitrarily larger squared
velocity target and path energy. TGM avoids this pathology by using relative endpoint labels
$y=\log(x_0^{-1}x_1)$ and endpoint-constrained bridges $x_t=x_0\exp(A_t(y))$, so the learned
velocity is expressed in the fixed Lie algebra while still respecting the group displacement.

\subsection{Proof of Concept for MoTCM}
\label{app:motcm}
We describe the momentum consistency model used in our proof-of-concept experiments. The construction follows the notation of Section 4.3. The state is
now a pair $(x,\xi)\in \G\times\g$, where $\xi$ is the left-trivialized velocity.
The model predicts a terminal pair rather than only a terminal group element.
The main difficulty compared with TCM is that the data provide a pose endpoint
$x_1$, but do not provide a canonical terminal momentum label $\xi_1$. For this
reason, our MoTCM uses a trained MoTFM teacher to define the terminal pair used for consistency distillation.

\paragraph{Endpoint map.}
Let
\[
    f_\theta=(f_\theta^x,f_\theta^\xi):\G\times\g\times[0,1]\to \G\times\g .
\]
We parameterize the endpoint map by two algebra-valued heads
\[
    h_\theta=(h_\theta^x,h_\theta^\xi):\G\times\g\times[0,1]\to \g\times\g
\]
and a scalar schedule $r$ with $r(1)=0$:
\[
    f_\theta^x(x,\xi,t)
    =
    x\exp(u_\theta(x,\xi,t)),
    \qquad
    u_\theta(x,\xi,t)=r(t)h_\theta^x(x,\xi,t),
\]
\[
    f_\theta^\xi(x,\xi,t)
    =
    \xi+r(t)h_\theta^\xi(x,\xi,t).
\]
Thus $f_\theta(x,\xi,1)=(x,\xi)$, matching the terminal boundary condition of
TCM on the product space $\G\times\g$.

\paragraph{Corrected momentum bridge.}
Given endpoint pairs
\[
    (x_0,\xi_0),\qquad (x_1,\xi_1)\in \G\times\g,
\]
choose $a,b\in C^1([0,1])$ with
$a(0)=1$, $a(1)=0$, $b(0)=0$, and $b(1)=1$, and set
\[
    \xi_t^\ast=a(t)\xi_0+b(t)\xi_1 .
\]
Let $x_t^\ast$ solve
\[
    \dot{x}_t^\ast=(L_{x_t^\ast})_\ast\xi_t^\ast,
    \qquad
    x_0^\ast=x_0 .
\]
Since $x_1^\ast$ need not equal $x_1$, assume
$E=x_1(x_1^\ast)^{-1}$ lies in the logarithm chart and set
\[
    u=\log(E).
\]
For $\eta\in C^2([0,1])$ satisfying
\[
    \eta(0)=0,\qquad \eta(1)=1,\qquad
    \dot{\eta}(0)=\dot{\eta}(1)=0,
\]
define
\[
    z_t=\exp(\eta(t)u),\qquad q_t=z_t x_t^\ast .
\]

\begin{proposition}
The corrected path $q_t=z_t x_t^\ast$ satisfies $q_0=x_0$ and $q_1=x_1$.
Its left-trivialized velocity is
\[
    \xi_t
    =
    \xi_t^\ast+\dot{\eta}(t)\Ad_{(x_t^\ast)^{-1}}u .
\]
In particular, $\xi(0)=\xi_0$ and $\xi(1)=\xi_1$.
\end{proposition}

\begin{proof}
The endpoint identities follow from
\[
    q_0=\exp(0)x_0^\ast=x_0,
    \qquad
    q_1=\exp(u)x_1^\ast=E x_1^\ast=x_1 .
\]
Differentiating $q_t=z_t x_t^\ast$ and left-trivializing by $q_t^{-1}$ gives
\[
    q_t^{-1}\dot{q}_t
    =
    (x_t^\ast)^{-1}z_t^{-1}\dot{z}_t x_t^\ast
    +(x_t^\ast)^{-1}\dot{x}_t^\ast .
\]
Since $z_t=\exp(\eta(t)u)$ remains in the one-dimensional subalgebra generated
by $u$,
\[
    z_t^{-1}\dot{z}_t=\dot{\eta}(t)u .
\]
Also $(x_t^\ast)^{-1}\dot{x}_t^\ast=\xi_t^\ast$. Hence
\[
    q_t^{-1}\dot{q}_t
    =
    \xi_t^\ast+\dot{\eta}(t)\Ad_{(x_t^\ast)^{-1}}u .
\]
The velocity endpoints follow from $\dot{\eta}(0)=\dot{\eta}(1)=0$ and the
endpoint conditions on $a$ and $b$.
\end{proof}

In the implementation the same formulas are evaluated on a grid ending at
$1-\delta$. The bridge is used only at nonterminal sampling times; on the last
step the sampler returns the predicted terminal pose.

\paragraph{Teacher terminal map.}
Let the trained MoTFM teacher define the left-trivialized second-order dynamics
\[
    \dot{x}_t=(L_{x_t})_\ast\xi_t,
    \qquad
    \dot{\xi}_t=F_T(x_t,\xi_t,t)-\lambda(t)\xi_t ,
\]
where $F_T$ is the teacher network output and $\lambda(t)$ is the damping used
in training. Let
\[
    \Phi_T^{1-\varepsilon\leftarrow t}(x_t,\xi_t)
\]
denote teacher integration from time $t$ to $1-\varepsilon$, and define the
teacher terminal map
\[
    Y_T(x_t,\xi_t,t)
    =
    \Phi_T^{1-\varepsilon\leftarrow t}(x_t,\xi_t)
    =
    (x_1^T,\xi_1^T).
\]
This map supplies the missing terminal momentum label.

\begin{proposition}
The exact teacher terminal map is constant along teacher characteristics. If
$(x_s,\xi_s)=\Phi_T^{s\leftarrow t}(x_t,\xi_t)$, then
\[
    Y_T(x_s,\xi_s,s)=Y_T(x_t,\xi_t,t).
\]
\end{proposition}

\begin{proof}
This is the semigroup property of the teacher flow:
\[
    \Phi_T^{1-\varepsilon\leftarrow s}
    \circ
    \Phi_T^{s\leftarrow t}
    =
    \Phi_T^{1-\varepsilon\leftarrow t}.
\]
Applying both sides to $(x_t,\xi_t)$ gives the result.
\end{proof}

Therefore the MoTCM student is trained to approximate the teacher terminal map
\[
    f_\theta(x_t,\xi_t,t)\approx Y_T(x_t,\xi_t,t),
\]
where the right-hand side is time-consistent along teacher trajectories. This is
the distillation form of the MoTCM objective used in the proof-of-concept
experiments.

\paragraph{Fixed teacher cache.}
To avoid computing a teacher rollout for every optimization step, we precompute
a fixed cache. Sample prior pairs
\[
    (x_0^i,\xi_0^i)\sim\mu_0,\qquad i=1,\ldots,M,
\]
and roll the teacher to the final grid point $t_K=1-\delta$. The cache stores
\[
    \{(x_{t_k}^{T,i},\xi_{t_k}^{T,i},t_k)\}_{k=0}^{K},
    \qquad
    (x_1^{T,i},\xi_1^{T,i})=(x_{t_K}^{T,i},\xi_{t_K}^{T,i}).
\]
Optionally, the terminal momentum label can be rescaled or perturbed:
\[
    \widetilde{\xi}_1^{T,i}
    =
    s_\xi\xi_1^{T,i}+\sigma_\xi\epsilon,
    \qquad
    \epsilon\sim N(0,I).
\]
In our baseline, $s_\xi=1$ and $\sigma_\xi=0$.

Each training batch samples a trajectory index $i$ and a nonterminal time index
$k<K$. The fixed-cache loss is
\[
    L_{\mathrm{fixed}}
    =
    w_x\norm{f_\theta^x(x_{t_k}^{T,i},\xi_{t_k}^{T,i},t_k)-x_1^{T,i}}_F^2
    +
    w_\xi\norm{f_\theta^\xi(x_{t_k}^{T,i},\xi_{t_k}^{T,i},t_k)
    -\widetilde{\xi}_1^{T,i}}_2^2 .
\]
In the current implementation, the pose term uses the Frobenius norm of the
matrix representation of $\G$.

\begin{figure}[t]
    \centering
    \begin{subfigure}[t]{0.48\linewidth}
        \centering
        \includegraphics[width=\linewidth]{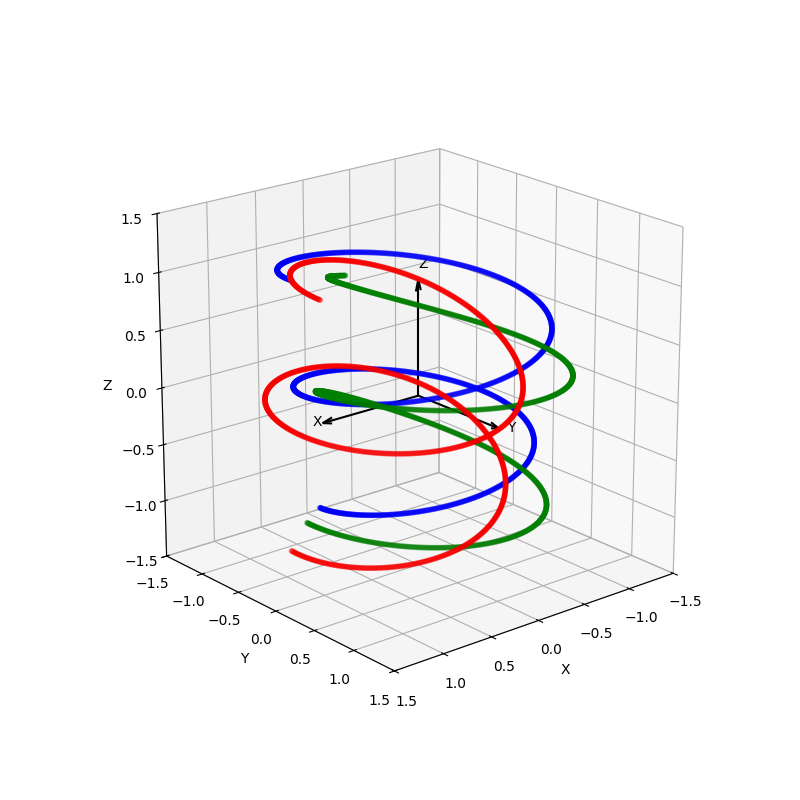}
        \caption{Ground-truth SE(3) spiral dataset.}
        \label{fig:se3_spiral_gt}
    \end{subfigure}
    \hfill
    \begin{subfigure}[t]{0.48\linewidth}
        \centering
        \includegraphics[width=\linewidth]{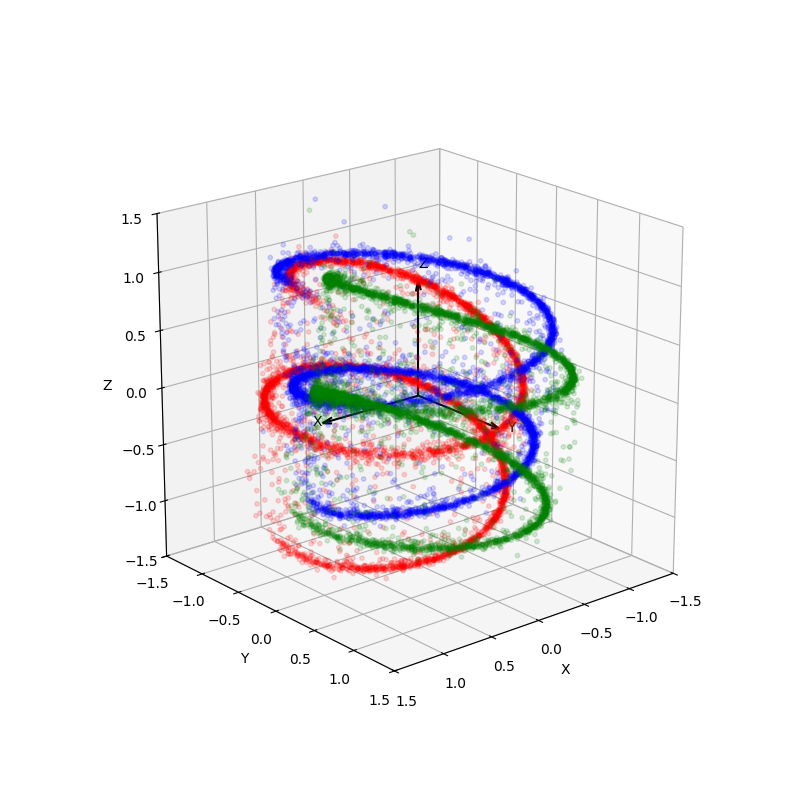}
        \caption{Samples generated by MoTCM.}
        \label{fig:se3_spiral_motcm}
    \end{subfigure}
    \caption{Visualization of the SE(3) spiral dataset and generated samples from the momentum trivialized consistency model. The dataset consists of structured spiral trajectories in the group, while MoTCM learns to generate samples that recover the main spiral modes and their spatial organization.}
    \label{fig:se3_spiral_motcm_compare}
\end{figure}

\paragraph{Bridge cache.}
The fixed teacher cache labels states on teacher trajectories from the prior. Few-step generation, however, repeatedly predicts a terminal pair and moves to
an intermediate state of the corrected bridge. We therefore add an on-policy
bridge cache. Periodically, using the current student, we sample prior pairs, run the same $N$-step sampler used for generation up to intermediate times, and
collect bridge states
\[
    (\bar{x}_{t_j},\bar{\xi}_{t_j},t_j),\qquad j=1,\ldots,N-1 .
\]
The teacher is then rolled from each collected state to $1-\varepsilon$ to
obtain labels $(\bar{x}_1^T,\bar{\xi}_1^T)$. The bridge-cache loss is
\[
    L_{\mathrm{bridge}}
    =
    w_x\norm{f_\theta^x(\bar{x}_{t_j},\bar{\xi}_{t_j},t_j)-\bar{x}_1^T}_F^2
    +
    w_\xi\norm{f_\theta^\xi(\bar{x}_{t_j},\bar{\xi}_{t_j},t_j)
    -\widetilde{\bar{\xi}}_1^T}_2^2 ,
\]
where $\widetilde{\bar{\xi}}_1^T$ uses the same optional momentum rescaling and
noise as the fixed teacher cache.

The final training objective for the bridge-cached proof-of-concept model is
\[
    L_{\mathrm{MoTCM}}
    =
    (1-w_b)L_{\mathrm{fixed}}+w_bL_{\mathrm{bridge}} .
\]
We keep the optional local continuous residual disabled in this proof-of-concept.
The reason is that the local equation
\[
    \frac{\dd}{\dd t}f_\theta(x_t,\xi_t,t)=0
\]
does not by itself choose the terminal pair. In MoTCM the missing terminal
momentum makes this anchor ambiguous, while the teacher terminal map gives a
concrete dynamically consistent target.

\paragraph{Sampling.}
Let
\[
    0=t_0<t_1<\cdots<t_N=1-\varepsilon
\]
be the sampling grid. Starting from $(x_{t_0},\xi_{t_0})=(x_0,\xi_0)\sim\mu_0$,
repeat:
\[
    (\widehat{x}_1,\widehat{\xi}_1)
    =
    f_\theta(x_{t_k},\xi_{t_k},t_k).
\]
If $k=N-1$, return $\widehat{x}_1$. Otherwise, rebuild the corrected momentum
bridge from a prior pair to $(\widehat{x}_1,\widehat{\xi}_1)$ and evaluate it
at $t_{k+1}$ to obtain $(x_{t_{k+1}},\xi_{t_{k+1}})$. In our baseline, we use
$N=3$ steps. We also use a prior refresh mixture between bridge updates; with
refresh parameter $\rho$, the momentum prior is updated as
\[
    \xi_0^{\mathrm{new}}
    =
    (1-\rho)\xi_0^{\mathrm{base}}+\rho\xi_0^{\mathrm{fresh}},
\]
with the analogous interpolation in algebra coordinates for the group prior.

\paragraph{Proof-of-concept setting.}
Our baseline uses $M=5000$ fixed teacher trajectories, a bridge cache built from
$5000$ prior samples, $w_b=0.5$, $200$ teacher integration steps, $w_x=1$,
$w_\xi=0.3$, $N=3$ sampling steps, and refresh mixture $\rho=0.5$. With
$N=3$, the bridge cache stores two intermediate-time rows per sampled prior. The proof of concept plot showing that MoTCM can learn distribution on $SE(3)$ is shown at \cref{fig:se3_spiral_motcm_compare}.

\section{Scope and Limitations}\label{app: scope}
\textbf{Chart Assumption.} We assume that the relative displacement $x_0^{-1}x_1$, and for the momentum models the endpoint correction $x_1(x_1^*)^{-1}$, lies in one logarithm chart. This does not require the endpoints or the marginal supports to lie in one chart. For instance, consider $\rho_0$ on $SO(3)$ with support on the entire group, and construct $x_1=x_0\exp(\delta)$ for sampled small noise $\delta$. Neither marginal support lies in a single bijective exponential chart, while every relative displacement equals $\exp(\delta)$ and lies in a small chart around the identity. Furthermore, the exponential map is surjective on compact connected Lie groups, which is the typical testing scenario in prior works such as benchmarking on $SO(3)$. On $Sp(4,\R)$, the exponential map is neither surjective nor injective, and TGM outperforms all baselines in our experiments, demonstrating that TGM remains practically effective in this setting.

\textbf{Disconnected Lie Groups.} We follow the convention of prior works~\cite{zhu2025trivialized} and assume that $G$ has a single connected component. An ODE trajectory is continuous and thus cannot leave the component in which it originates. Moreover, the exponential map sends $\mathfrak g$ into the identity component $G_e$, since $\exp$ is continuous and $\exp(0)=e$. Consequently, a bridge of the form $x_t=x_0\exp(A_t)$ remains in the component of $x_0$ and reaches $x_1$ only if $x_0^{-1}x_1\in G_e$. The continuous dynamics alone therefore cannot produce transitions between components. TGM could be extended to disconnected groups with an additional discrete model. Fix coset representatives $g_c$ for $c\in G/G_e$, write $x=g_ch$ with $h\in G_e$, and sample the component label $c$ before applying TGM to $h$ within the identity component. Under this construction, the continuous model governs transport within a component and the discrete model governs the selection of the component. For example, the Lorentz group $O(1,3)$ has four components, indexed by $\det(\Lambda)=\pm1$ and $\operatorname{sgn}(\Lambda^0{}_0)$, with $G_e$ equal to the proper orthochronous component.

\textbf{Limitations and Societal Impact.} Our method relies on a chosen logarithm chart and could face numerical instability, although we prove stability bounds for MoTFM. Stability measures such as norm clipping were employed during parts of the experiments. 
This work is primarily methodological and aims to improve generative modeling on geometrically constrained spaces. Potential positive impacts include better modeling tools for robotics, physical sciences, optics, quantum systems, and protein structure generation. At the same time, improved generative models for scientific objects could be misused if applied to sensitive domains without appropriate validation or expert oversight.

\newpage
\section*{NeurIPS Paper Checklist}

The checklist is designed to encourage best practices for responsible machine learning research, addressing issues of reproducibility, transparency, research ethics, and societal impact. Do not remove the checklist: {\bf The papers not including the checklist will be desk rejected.} The checklist should follow the references and follow the (optional) supplemental material.  The checklist does NOT count towards the page
limit. 

Please read the checklist guidelines carefully for information on how to answer these questions. For each question in the checklist:
\begin{itemize}
    \item You should answer \answerYes{}, \answerNo{}, or \answerNA{}.
    \item \answerNA{} means either that the question is Not Applicable for that particular paper or the relevant information is Not Available.
    \item Please provide a short (1–2 sentence) justification right after your answer (even for NA). 
\end{itemize}

{\bf The checklist answers are an integral part of your paper submission.} They are visible to the reviewers, area chairs, senior area chairs, and ethics reviewers. You will be asked to also include it (after eventual revisions) with the final version of your paper, and its final version will be published with the paper.

The reviewers of your paper will be asked to use the checklist as one of the factors in their evaluation. While "\answerYes{}" is generally preferable to "\answerNo{}", it is perfectly acceptable to answer "\answerNo{}" provided a proper justification is given (e.g., "error bars are not reported because it would be too computationally expensive" or "we were unable to find the license for the dataset we used"). In general, answering "\answerNo{}" or "\answerNA{}" is not grounds for rejection. While the questions are phrased in a binary way, we acknowledge that the true answer is often more nuanced, so please just use your best judgment and write a justification to elaborate. All supporting evidence can appear either in the main paper or the supplemental material, provided in appendix. If you answer \answerYes{} to a question, in the justification please point to the section(s) where related material for the question can be found.

\begin{enumerate}

\item {\bf Claims}
    \item[] Question: Do the main claims made in the abstract and introduction accurately reflect the paper's contributions and scope?
    \item[] Answer: \answerYes{}
    \item[] Justification: We carefully and clearly state our contributions in the abstract and introduction, which are then substantiated by our subsequent theoretical and empirical results.

\item {\bf Limitations}
    \item[] Question: Does the paper discuss the limitations of the work performed by the authors?
    \item[] Answer: \answerYes{}
    \item[] Justification: We discuss limitations in Appendix~\ref{app: scope}.

\item {\bf Theory assumptions and proofs}
    \item[] Question: For each theoretical result, does the paper provide the full set of assumptions and a complete (and correct) proof?
    \item[] Answer: \answerYes{}
    \item[] Justification: We provide full statements and comprehensive proofs in our main text and Appendix.

    \item {\bf Experimental result reproducibility}
    \item[] Question: Does the paper fully disclose all the information needed to reproduce the main experimental results of the paper to the extent that it affects the main claims and/or conclusions of the paper (regardless of whether the code and data are provided or not)?
    \item[] Answer: \answerYes{}
    \item[] Justification: We provide all details for the datasets we construct in the Appendix, along with references that point to other papers we used. We further provide all model details and hyperparameters for experiments.

\item {\bf Open access to data and code}
    \item[] Question: Does the paper provide open access to the data and code, with sufficient instructions to faithfully reproduce the main experimental results, as described in supplemental material?
    \item[] Answer: \answerYes{}
    \item[] Justification: For the datasets we construct, we provide detailed instructions in the Appendix on how to construct them. We also reference all data we used that are not created by us and give detailed algorithmic instructions. Finally, our code is available \href{https://github.com/heneil/Trivialized-Generative-Models-TGM}{\textcolor{orange}{\underline{here}}}.

\item {\bf Experimental setting/details}
    \item[] Question: Does the paper specify all the training and test details (e.g., data splits, hyperparameters, how they were chosen, type of optimizer, etc.) necessary to understand the results?
    \item[] Answer: \answerYes{}
    \item[] Justification: All experimental details, including model architecture, hyperparameter and dataset details are shown in Appendix~\ref{app: experiments}.

\item {\bf Experiment statistical significance}
    \item[] Question: Does the paper report error bars suitably and correctly defined or other appropriate information about the statistical significance of the experiments?
    \item[] Answer: \answerYes{}
    \item[] Justification: To reflect the significance of our results and minimize the randomness of generative models, we draw a large number of samples for each generative model and compute the evaluation metric. For the $SO(3)$ and $Sp(4,\R)$ experiments, we report the mean and standard deviation of MMD over 5 runs and of generation time over 10 iterations.

\item {\bf Experiments compute resources}
    \item[] Question: For each experiment, does the paper provide sufficient information on the computer resources (type of compute workers, memory, time of execution) needed to reproduce the experiments?
    \item[] Answer: \answerYes{}
    \item[] Justification: We discuss our compute setup in Appendix~\ref{app: experiments}, including which GPU and how many were used. We report runtimes for the $SO(3)$ and $Sp(4,\R)$ experiments in the main text.
    
\item {\bf Code of ethics}
    \item[] Question: Does the research conducted in the paper conform, in every respect, with the NeurIPS Code of Ethics \url{https://neurips.cc/public/EthicsGuidelines}?
    \item[] Answer: \answerYes{}
    \item[] Justification: We do not crowdsource or use patient data as we propose a general machine learning method. We comply completely with the Code of Ethics.

\item {\bf Broader impacts}
    \item[] Question: Does the paper discuss both potential positive societal impacts and negative societal impacts of the work performed?
    \item[] Answer: \answerYes{}
    \item[] Justification: We discuss societal impacts in Appendix~\ref{app: scope}.
    
\item {\bf Safeguards}
    \item[] Question: Does the paper describe safeguards that have been put in place for responsible release of data or models that have a high risk for misuse (e.g., pretrained language models, image generators, or scraped datasets)?
    \item[] Answer: \answerNA{}
    \item[] Justification: We do not release any data or model that can be used for malicious purposes. 

\item {\bf Licenses for existing assets}
    \item[] Question: Are the creators or original owners of assets (e.g., code, data, models), used in the paper, properly credited and are the license and terms of use explicitly mentioned and properly respected?
    \item[] Answer: \answerYes{}
    \item[] Justification: We properly cite all baselines, datasets, and other works we base on in both our main text and our appendix. 

\item {\bf New assets}
    \item[] Question: Are new assets introduced in the paper well documented and is the documentation provided alongside the assets?
    \item[] Answer: \answerNA{}
    \item[] Justification: We propose a general machine learning method, thus we do not release any new assets.

\item {\bf Crowdsourcing and research with human subjects}
    \item[] Question: For crowdsourcing experiments and research with human subjects, does the paper include the full text of instructions given to participants and screenshots, if applicable, as well as details about compensation (if any)? 
    \item[] Answer: \answerNA{}
    \item[] Justification: We do not conduct any crowdsourcing experiments or experiments with human subjects.

\item {\bf Institutional review board (IRB) approvals or equivalent for research with human subjects}
    \item[] Question: Does the paper describe potential risks incurred by study participants, whether such risks were disclosed to the subjects, and whether Institutional Review Board (IRB) approvals (or an equivalent approval/review based on the requirements of your country or institution) were obtained?
    \item[] Answer: \answerNA{}
    \item[] Justification: We did not work with any human subjects or conduct experiments with human subjects.

\item {\bf Declaration of LLM usage}
    \item[] Question: Does the paper describe the usage of LLMs if it is an important, original, or non-standard component of the core methods in this research? Note that if the LLM is used only for writing, editing, or formatting purposes and does not impact the core methodology, scientific rigorousness, or originality of the research, declaration is not required.
    \item[] Answer: \answerNA{}
    \item[] Justification: LLM is only used for formatting and editing the paper for grammar or word choices and formatting plots for better presentation. We comply with all LLM policies of the conference.

\end{enumerate}

\end{document}